\documentclass[letterpaper]{article}
\usepackage{aaai2027}
\usepackage[hyphens]{url}
\usepackage{graphicx}
\usepackage{natbib}
\usepackage{caption}
\usepackage{algorithm}
\usepackage{algorithmic}
\usepackage{subcaption}
\usepackage{newfloat}
\usepackage{listings}
\DeclareCaptionStyle{ruled}{labelfont=normalfont,labelsep=colon,strut=off}
\floatstyle{ruled}
\newfloat{listing}{tb}{lst}{}
\floatname{listing}{Listing}

\usepackage{booktabs}
\usepackage[table]{xcolor}
\usepackage{enumitem}

\usepackage{amsmath,amssymb}
\newtheorem{theorem}{Theorem}
\newtheorem{proposition}{Proposition}

\newtheorem{assumption}{Assumption}
\newtheorem{definition}{Definition}

\title{Scalable and Accurate Local Lipschitz Estimation of Residual Neural Networks}

\author{
    Yuezhu Xu,
    S Sivaranjani
}
\affiliations{
    Edwardson School of Industrial Engineering, Purdue University, West Lafayette, IN 47907, USA\\
    xu1732@purdue.edu, sseetha@purdue.edu
}

\begin{document}

\maketitle

\begin{abstract}
We consider the problem of estimating the local Lipschitz constant of residual neural networks, which constitute an important building block of modern learning models. The Lipschitz constant is a fundamental metric that characterizes the sensitivity and robustness of neural networks. Accurate Lipschitz constant estimates are widely employed in providing provable guarantees on robustness, safety, and performance.  However, efficiently and accurately estimating the Lipschitz constant for residual architectures remains challenging, as their branched structure complicates certified sensitivity analysis.  The skip and nonlinear branches depend on the same input perturbation, and estimating them separately discards their directional dependence and possible cancellation. This calls for Lipschitz estimation methods that explicitly incorporate the structural properties of residual networks.
In this work, we develop a scalable framework for certified and accurate local $\ell_2$-norm Lipschitz estimation of residual neural networks based on recent layer-wise certification for feedforward networks.
Our framework decomposes a residual-aware semidefinite condition into layer-wise computations that propagate the required information through the nonlinear branch and combine both branches at the terminal stage.
The resulting algorithm is scalable by design, with the number of stages growing linearly with network depth.
We propose \texttt{Acc}, \texttt{Fast}, and \texttt{CF} variants that provide different tightness-runtime tradeoffs, where \texttt{CF} entirely eliminates stage-wise semidefinite optimization and enables near-instantaneous estimation.
Experiments on moderate and large-scale randomly generated ResNNs demonstrate scalability, numerical robustness, and up to approximately $10^{11}$-fold improvement in tightness over the state-of-the-art feedforward approach ECLipsE-Gen-Local at comparable computational cost. The improvement comes from the residual-aware certificate together with the numerical safeguards in its implementation. Results on a ResNN trained on MNIST further show the utility of the proposed estimation for trained networks.

\end{abstract}

\begin{links}
        \link{Code (folder ResNN\_paper)}{https://github.com/YuezhuXu/ECLipsE}
\end{links}

\section{Introduction}
\label{sec:introduction}

Neural networks are widely used for prediction, perception, and decision making across many application domains \cite{lecun2015deep}. Beyond the standard feedforward neural network (FNN), residual neural networks (ResNNs) augment sequential nonlinear transformations with skip connections \cite{he2016deep}. These connections create shorter computational paths \cite{veit2016residual}, moderate signal propagation through depth \cite{yang2017mean}, and mitigate vanishing, exploding, and increasingly uncorrelated gradients \cite{balduzzi2017shattered}. These properties enable substantially deeper models and have made residual connections a standard component of modern learning architectures.

For models deployed in reliability-critical settings, guarantees must characterize worst-case behavior rather than average test performance. The Lipschitz constant provides a fundamental sensitivity measure by bounding the largest output deviation induced by an input perturbation. We focus on the $\ell_2$-norm Lipschitz constant because Euclidean perturbations are widely studied in adversarial robustness, certified classification, and robust training \cite{szegedy2013intriguing,goodfellow2014explaining,madry2017towards,carlini2017towards,moosavi2016deepfool,tsuzuku2018lipschitz,cohen2019certified,wong2018provable,raghunathan2018certified,gowal2018effectiveness,salman2019provably,fazlyab2023certified,huang2021training,wang2023direct,kuang2026lipschitz}. Lipschitz bounds also appear in neural-network generalization analysis \cite{bartlett2017spectrally,neyshabur2018pac}, formal verification \cite{katz2017reluplex,ehlers2017formal,gehr2018ai2,mirman2018differentiable,dvijotham2018dual,zhang2018efficient,singh2019abstract,bunel2018unified}, and reachability and safety analysis for learning-enabled systems \cite{ruan2018reachability,huang2017safety,xiang2018output,
huang2019reachnn,ivanov2019verisig,dreossi2019verifai,
tran2020nnv,everett2021efficient,xiang2021reachable,entesari2023automated,xu2025learning1, xu2025learning2}. Accurate local $\ell_2$ estimates are therefore important for providing informative robustness and safety guarantees.

Despite this utility, computing the exact Lipschitz constant is NP-hard even for two-layer networks \cite{virmaux2018lipschitz}. Practical methods therefore seek tight certified upper bounds at manageable runtime, since expensive estimators cannot support large models or repeated queries, while loose bounds may render the resulting guarantees vacuous. Products of layer norms and activation slope bounds are scalable but rapidly become conservative with depth. AutoLip, SeqLip, and FastLip improve analytic estimates \cite{virmaux2018lipschitz,weng2018towards}, while exact mixed-integer formulations remain limited to small networks \cite{jordan2020exactly}. LipSDP obtains tighter $\ell_2$ bounds through semidefinite programming \cite{fazlyab2019efficient}, and recent methods improve the tightness-runtime Pareto frontier through memory-efficient optimization, dynamic programming, and compositional decomposition \cite{wang2024on,pauli2024lipschitz,xu2024eclipse}. Local estimation further reduces conservatism by restricting the analysis to activation behaviors admissible over the input region of interest, using certified preactivation ranges, local Jacobian bounds, or compositional local slope refinement \cite{zhang2019recurjac,huang2021training,shi2022efficiently,jordan2020exactly,xu2026eclipsegenlocal}.

Most advances in local Lipschitz estimation concern sequential FNNs. While a smaller body of work addresses general or residual architectures, the resulting certificates remain global. AutoLip \cite{virmaux2018lipschitz} uses generic computation-graph composition, LipLT \cite{fazlyab2023certified} derives analytic residual bounds, GLipSDP \cite{pauli2024lipschitz} applies SDP-based dynamic programming, and LiResNet \cite{hu2023unlocking} redesigns residual blocks for efficient deterministic certification.
\citet{araujo2023unified} give an SDP condition for one-hidden-layer residual layers with global slope bounds to design 1-Lipschitz layers.
Richer SDP formulations can retain architectural dependence but remain computationally costly \cite{fazlyab2020safety}, while scalable analytic or architecture-specific bounds do not provide local residual-aware estimation for arbitrary pretrained ResNNs. The central difficulty is that the skip and nonlinear branches depend on the same input perturbation. Estimating them separately and applying the triangle inequality discards their directional dependence and possible cancellation. This calls for a method that retains both the branch dependence and local input information for accurate estimation while remaining scalable and efficient.

In this paper, building on the hidden-layer recursion and slope refinement of ECLipsE-Gen-Local \cite{xu2026eclipsegenlocal}, we develop a scalable framework for accurate and certified local $\ell_2$-norm Lipschitz estimation of ResNNs.
We derive a residual-aware condition that retains the dependence between the skip and nonlinear branches while incorporating local slope information. The resulting computation is decomposed into layer-wise stages whose number grows linearly with network depth. We provide accurate (\texttt{Acc}), fast (\texttt{Fast}), and closed-form (\texttt{CF}) variants for different tightness-runtime requirements. The \texttt{CF} variant eliminates stage-wise semidefinite optimization and provides a practical first choice for large-scale and online estimation. Our main contributions are summarized as follows:
\begin{itemize}
\item We develop a residual-aware terminal certificate that preserves branch dependence, eliminating branch-separation conservatism and yielding substantially tighter certified local $\ell_2$-Lipschitz bounds, which are never looser than the triangle-inequality estimate (Theorem~\ref{thm:enhanced-tightness}).

\item We develop compositional \texttt{Acc}, \texttt{Fast}, and \texttt{CF} algorithms that provide different tightness-runtime tradeoffs and are scalable by design, with the number of stages growing linearly with network depth. The hidden stages are inherited from ECLipsE-Gen-Local, and our closed-form terminal estimate makes \texttt{CF} fully SDP-free.

\item We introduce numerically robust implementations, namely normalization, relative interior margins, and terminal equilibration, and evaluate tightness, runtime, scalability, and robustness through extensive experiments. On random ResNNs, our method improves tightness by up to approximately $10^{11}$-fold over state-of-the-art methods at comparable computational cost and is numerically more stable, while the SDP-free \texttt{CF} variant provides near-instantaneous certified estimates. Results on a ResNN trained on MNIST further show the utility of the proposed estimation for trained networks.

\end{itemize}

\textbf{Notation.}
Let $\mathbb Z_N=\left\{1,\ldots,N\right\}$. The identity matrix and all-ones vector of dimension $n$ are denoted by
$I_n$ and $\boldsymbol{1}_n$, respectively, or simply $I$ and $\boldsymbol{1}$ when its dimension is clear. For symmetric matrices $P$ and $Q$, $P\succeq Q$ and $P\succ Q$ indicate that $P-Q$ is positive semidefinite and positive definite, respectively. Vector inequalities are interpreted elementwise. The set of positive semidefinite diagonal matrices is denoted by $\mathbb D_+$. For a vector $x$, $D_x$ denotes the diagonal matrix formed from $x$.
The spectral norm of a matrix $P$ is denoted by $\sigma_{\max}(P)$ or $\|P\|_2$.
The symbol $\odot$ denotes elementwise multiplication. The Euclidean ball centered at $c$ with radius $r$ is denoted by
$\mathcal B(c,r)=\left\{x:\|x-c\|_2\leq r\right\}$.

\section{Problem Setup and Background}
\label{sec:background}

\subsection{Problem Formulation}
\label{sec:problem-formulation}

We consider a residual neural mapping that combines a linear skip branch and a nonlinear feedforward branch:
\begin{equation}
\label{eq:resnn-formulation}
g(z)=Az+Bf(z),
\end{equation}
where $z\in\mathbb R^{d_0}$, $g(z)\in\mathbb R^{d_N}$,
$A\in\mathbb R^{d_N\times d_0}$, and
$B\in\mathbb R^{d_N\times d_N}$. Here, $d_i$ denotes the width of layer $i$. Note that the standard residual mapping $g(z)=z+f(z)$ can be recovered by setting $A=I$ and $B=I$.

The nonlinear branch $f$ is an $N$-layer feedforward neural network (FNN) with $N-1$ activated hidden layers and one affine output layer:
\begin{equation}
\label{eq:fnn-formulation}
\begin{aligned}
z^{(0)} &= z,\
v^{(i)} = W_i z^{(i-1)}+b_i,\\
z^{(i)}&=\phi\left(v^{(i)}\right),
\ i\in\mathbb Z_{N-1},\\
f(z) &= v^{(N)} =  W_Nz^{(N-1)}+b_N.
\end{aligned}
\end{equation}
For each $i\in\mathbb Z_N$, $W_i\in\mathbb R^{d_i\times d_{i-1}}$ and $b_i\in\mathbb R^{d_i}$. Moreover, $z^{(i)},v^{(i)}\in\mathbb R^{d_i}$ for $i\in\mathbb Z_{N-1}$. The activation function $\phi$ is applied elementwise.

We study the ResNN over the local input region
\begin{equation}
\label{eq:input-region}
\mathcal Z
=
\mathcal B(z_c,\delta_z)
=
\left\{
z\in\mathbb R^{d_0}:
\|z-z_c\|_2\leq\delta_z
\right\},
\end{equation}
where $z_c\in\mathbb R^{d_0}$ and $\delta_z>0$.

\begin{definition}[Local $\ell_2$-Lipschitz bound]
\label{def:local-lipschitz-bound}
Given a mapping $h:\mathbb R^{d_0}\rightarrow\mathbb R^{d_y}$, a scalar $\widehat L_h\geq0$ is a valid local $\ell_2$-Lipschitz bound over $\mathcal Z$ if
\begin{equation}
\label{eq:local-lipschitz-bound}
\|h(z_1)-h(z_2)\|_2
\leq
\widehat L_h\|z_1-z_2\|_2
\end{equation}
for all $z_1,z_2\in\mathcal Z$.
\end{definition}

\textbf{Problem}.
Our objective is to develop a scalable method for computing a certified local Lipschitz bound $\widehat L_g$ for the ResNNs in \eqref{eq:resnn-formulation}, while seeking tightness within this regime.

Throughout this paper, we focus on nontrivial residual architectures
satisfying $N\geq2$, $A\neq0$, $B\neq0$, and $W_i\neq0$ for all
$i\in\mathbb Z_N$.
Due to the space limit, the remaining trivial cases are discussed in Appendix A.1.

\subsection{Slope-Restricted Activations}
\label{sec:slope-restricted-activations}

The nonlinear activation is characterized using neuron-wise slope bounds over the relevant preactivation regions.

\begin{assumption}[Slope-restricted activation]
\label{assump:slope-restricted-activation}
For each hidden layer $i\in\mathbb Z_{N-1}$, let
$\boldsymbol\alpha_i\triangleq[\alpha_{i,j}]_{j=1}^{d_i}$ and
$\boldsymbol\beta_i\triangleq[\beta_{i,j}]_{j=1}^{d_i}$ satisfy
$\boldsymbol\alpha_i\leq\boldsymbol\beta_i$. For admissible
$v_1^{(i)}$ and $v_2^{(i)}$, define
$\Delta v^{(i)}\triangleq v_1^{(i)}-v_2^{(i)}$ and
$\Delta z^{(i)}\triangleq\phi(v_1^{(i)})-\phi(v_2^{(i)})$.
The activation $\phi$ is slope-restricted in
$[\boldsymbol\alpha_i,\boldsymbol\beta_i]$ if
\begin{equation}
\label{eq:slope-restriction}
\left(
\Delta z^{(i)}
-\boldsymbol\alpha_i\odot\Delta v^{(i)}
\right)
\odot
\left(
\Delta z^{(i)}
-\boldsymbol\beta_i\odot\Delta v^{(i)}
\right)
\leq0.
\end{equation}
\end{assumption}

Assumption~\ref{assump:slope-restricted-activation} is satisfied by commonly used activations such as ReLU, leaky ReLU, sigmoid, $\tanh$, and ELU. The vectors $\boldsymbol\alpha_i$ and $\boldsymbol\beta_i$ may be global slope bounds or tighter neuron-wise bounds derived over local preactivation intervals. For example, a leaky ReLU with negative slope $\eta\in(0,1)$ has global slope bounds $[\eta,1]$. If a certified preactivation interval lies entirely in the positive region, the local bounds will then be tightened to $\{1\}=[1,1]$.

For any $\Lambda_i\in\mathbb D_+$, the inequality (\ref{eq:slope-restriction}) implies
{\scriptsize
    \begin{equation}
\label{eq:activation-quadratic-constraint}
\begin{aligned}
&\begin{bmatrix}
\Delta v^{(i)}\\
\Delta z^{(i)}
\end{bmatrix}^{\top}
\begin{bmatrix}
D_{\boldsymbol\alpha_i}\Lambda_iD_{\boldsymbol\beta_i}
&
-\frac{1}{2}
\left(
D_{\boldsymbol\alpha_i}
+
D_{\boldsymbol\beta_i}
\right)\Lambda_i\\
-\frac{1}{2}
\Lambda_i
\left(
D_{\boldsymbol\alpha_i}
+
D_{\boldsymbol\beta_i}
\right)
&
\Lambda_i
\end{bmatrix}\
\begin{bmatrix}
\Delta v^{(i)}\\
\Delta z^{(i)}
\end{bmatrix}
\leq0.
\end{aligned}
\end{equation}
}
These quadratic constraints provide a tractable representation of the nonlinear layers and form the basis of SDP-based Lipschitz certificates.

\subsection{Compositional Lipschitz Certification for FNNs}
\label{sec:eclipse-preliminaries}

We begin by summarizing the ECLipsE-Gen-Local framework \cite{xu2026eclipsegenlocal}, which provides a scalable approach to compute accurate local Lipschitz bounds for FNNs.
Starting from $M_0=I_{d_0}$, let $\Lambda_i\in\mathbb D_+$ be a diagonal multiplier at hidden layer $i$. ECLipsE-Gen-Local recursively computes the following
\begin{equation}
\label{eq:eclipse-recursion}
\begin{aligned}
X_i
&=
M_{i-1}
+
W_i^\top
D_{\boldsymbol\alpha_i}
\Lambda_i
D_{\boldsymbol\beta_i}
W_i,\\
R_i
&=
\frac{1}{2}
W_i^\top
\left(
D_{\boldsymbol\alpha_i}
+
D_{\boldsymbol\beta_i}
\right)
\Lambda_i,\\
M_i
&=
\Lambda_i-R_i^\top X_i^{-1}R_i.
\end{aligned}
\end{equation}
If $X_i\succ0$ and $M_i\succ0$ for all $i\in\mathbb Z_{N-1}$, then
\begin{equation}
\label{eq:eclipse-fnn-lipschitz-bound}
\widehat L_f
=
\sqrt{
\sigma_{\max}
\left(
W_NM_{N-1}^{-1}W_N^\top
\right)
}
\end{equation}
is a valid $\ell_2$-Lipschitz bound for the FNN $f$. The matrix $M_i$ provides a compact representation of the certificate accumulated through the preceding layers.

ECLipsE-Gen-Local determines $\Lambda_i$ through a layer-wise SDP that uses the current certificate $M_{i-1}$ together with the immediate next-layer information $W_{i+1}^\top W_{i+1}$, with a full diagonal, scalar, or closed-form multiplier for different tradeoffs between computational efficiency and tightness. Local information enters through refined slope bounds $\boldsymbol\alpha_i$ and $\boldsymbol\beta_i$, obtained by using $M_{i-1}$ to bound the preactivation interval of each neuron around the nominal trajectory at $z_c$. With fixed global slope bounds, this recovers ECLipsE \cite{xu2024eclipse}.

Despite this effective propagation of local information, the certificate in \eqref{eq:eclipse-recursion} is designed for the sequential nonlinear mapping $f$. Applying it directly to the ResNN in \eqref{eq:resnn-formulation} gives the branch-separable estimate
\begin{equation}
\label{eq:separable-resnn-bound}
\widehat L_g^{\mathrm{sep}}
=
\sigma_{\max}(A)
+
\sigma_{\max}(B)\widehat L_f.
\end{equation}
Although valid, this estimate treats the skip and nonlinear branches independently. It discards the dependence between the original input difference $\Delta z^{(0)}$ and the hidden-state differences propagated through $f$. The resulting Lipschitz estimates are therefore inherently loose.

This limitation motivates the residual-aware compositional framework developed in
Section~\ref{sec:main-results},
which jointly accounts for the skip and the nonlinear forward branch.

\section{Main Results}
\label{sec:main-results}

The layer-wise recursion in
Section~\ref{sec:eclipse-preliminaries}
provides intermediate certificates for the nonlinear branch. Building on the layer-wise stage problems and slope-bound refinement from \cite{xu2026eclipsegenlocal}, we develop a new residual-aware decomposition for estimating the Lipschitz constant of ResNNs in (\ref{eq:resnn-formulation}). The main technical challenge is that the skip and nonlinear branches are driven by the same input, so certifying them separately discards their dependence and can introduce substantial conservatism. Our construction explicitly preserves this shared-input dependence through the accumulated nonlinear-branch certificates and couples it with the skip connection, yielding a tighter certified Lipschitz bound for the complete ResNN.

\subsection{Layer Level Recursion}
\label{sec:layer-wise-metric-recursion}

The hidden stages follow ECLipsE-Gen-Local, whose results used here are restated with proofs in Appendix A.4. For $i\in\mathbb Z_{N-2}$, the \texttt{Acc} variant selects multiplier $\Lambda_i$ through

\begin{equation}
\begin{aligned}
\sup\limits_{c_i,\Lambda_i}\quad
&c_i\\
\mathrm{s.t.}\quad
&
\begin{bmatrix}
X_i & -R_i\\
-R_i^\top & \Lambda_i-c_iW_{i+1}^\top W_{i+1}
\end{bmatrix}
\succ0,\\
&c_i>0,\quad \Lambda_i\in\mathbb{D}_+,
\end{aligned}
\label{eq:stage-problem-hidden}
\end{equation}
where $X_i$, $R_i$, and $M_i$ are given by
(\ref{eq:eclipse-recursion}).

The \texttt{Fast} variant restricts $\Lambda_i=\lambda_iI$ in (\ref{eq:stage-problem-hidden}). The \texttt{CF} variant further replaces $W_{i+1}^\top W_{i+1}$ by $I$ and, when $\alpha_{i,j}\beta_{i,j}\geq0$, adjusts the slope bounds to $(\overline\alpha_{i,j},\overline\beta_{i,j})=(0,\beta_{i,j})$ if $\alpha_{i,j}\geq0$ and $(\alpha_{i,j},0)$ if $\beta_{i,j}\leq0$. The adjusted intervals contain the original ones, so all admissible activation slopes remain covered. Let $\overline{\boldsymbol\gamma}_i=\overline{\boldsymbol\alpha}_i+\overline{\boldsymbol\beta}_i$ and
\begin{equation}
T_i\triangleq D_{\overline{\boldsymbol\gamma}_i}W_iM_{i-1}^{-1}W_i^\top D_{\overline{\boldsymbol\gamma}_i},\ \
\Lambda_i^{\mathrm{CF}}=\frac{2}{\sigma_{\max}(T_i)}I.
\label{eq:cf-hidden-solution}
\end{equation}
As shown in ECLipsE-Gen-Local \cite{xu2026eclipsegenlocal}, if $\sigma_{\max}(T_i)>0$, the supremum $c_i^{\mathrm{CF}}=1/\sigma_{\max}(T_i)$ of the resulting surrogate is approached by strictly feasible points with $\Lambda_i=\Lambda_i^{\mathrm{CF}}$. Since $X_i=M_{i-1}\succ0$ and $M_i\succ0$, (\ref{eq:stage-problem-hidden}) holds strictly at $\Lambda_i^{\mathrm{CF}}$ for small enough $c_i>0$. Hence, the \texttt{CF} variant still yields a certified Lipschitz estimate.

As in ECLipsE-Gen-Local, $\boldsymbol\alpha_i$ and $\boldsymbol\beta_i$ are refined as the neuron-wise infimum and supremum of the Clarke subdifferential of $\phi$ over the preactivation interval $\mathcal V_i$ certified by $M_{i-1}$. Due to the space limit, the reduced \texttt{Fast} problem, the closed-form multiplier, and the slope refinement are given in full in Appendix A.1, including Propositions A1 and A2 and their proofs.

Starting from $M_0=I$, we recursively refine the slope bounds and solve (\ref{eq:stage-problem-hidden}) or use (\ref{eq:cf-hidden-solution}). This gives $\{\boldsymbol\alpha_i,\boldsymbol\beta_i,\Lambda_i,M_i\}_{i=1}^{N-2}$. At the terminal stage, we develop residual-aware terminal certificate as follows to solve stage variable $\Lambda_{N-1}$ and the Lipschitz estimate $L_{\mathcal Z}$ jointly.

\subsection{Residual-Aware Terminal Certificate}
\label{sec:residual-aware-terminal-certificate}

The matrices introduced below connect the layer level recursion to the full residual mapping. In particular, $\Gamma_k$ propagates the dependence between the input difference and the hidden differences, while $\Omega_{N-1}$ aggregates the contributions from all preceding hidden layers, so that the skip contribution $A\Delta z^{(0)}$ and the nonlinear contribution $BW_N\Delta z^{(N-1)}$ are coupled within a single residual-aware certificate rather than being bounded separately.

\begin{theorem}[Residual-aware decomposition]
\label{thm:residual-aware-decomposition}
For ResNNs with $N\geq 3$, let
$\Lambda_i\in\mathbb D_+$, $i\in\mathbb Z_{N-2}$, be multipliers obtained
from the layer-level recursion, and let $(X_i,R_i,M_i)$ be given by
(\ref{eq:eclipse-recursion}). Set
$\Gamma_1\triangleq I_{d_0}$ and define
\begin{equation}
\Gamma_{k+1}
\triangleq
R_k^\top X_k^{-1}\Gamma_k,
\
\Omega_{N-1}
\triangleq
\sum_{k=1}^{N-2}
\Gamma_k^\top X_k^{-1}\Gamma_k,
\label{eq:gamma-omega-recursion}
\end{equation}
where $k=1,\ldots,N-2$ in the recursion for $\Gamma_{k+1}$.

For $\eta\geq 0$, define
\begin{equation}
T_{N-1}(\eta)
\triangleq
\eta I_{d_0}
+
(1-\eta)\Omega_{N-1},
\label{eq:prefix-scaling-matrix}
\end{equation}
and suppose that $T_{N-1}(\eta)\succ 0$. If there exist
$F>0$, $\eta\geq 0$, and
$\widehat\Lambda_{N-1}\in\mathbb D_+$ such that
\begin{equation}
\begin{bmatrix}
P_{N-1}(\eta)
&
G_{N-1}(\eta)
&
FBW_N
\\
G_{N-1}(\eta)^\top
&
H_{N-1}(\eta)
&
-J_{N-1}
\\
FW_N^\top B^\top
&
-J_{N-1}^\top
&
\widehat\Lambda_{N-1}
\end{bmatrix}
\succeq 0,
\label{eq:residual-terminal-certificate}
\end{equation}
where
\begin{equation}
\begin{aligned}
P_{N-1}(\eta)
&\triangleq
I
-
FA
T_{N-1}(\eta)^{-1}
\Omega_{N-1}
A^\top,
\\
G_{N-1}(\eta)
&\triangleq
F\eta A
T_{N-1}(\eta)^{-1}
\Gamma_{N-1}^\top,
\\
H_{N-1}(\eta)
&\triangleq
F\eta M_{N-2}
+
F\eta(1-\eta)
\Gamma_{N-1}
T_{N-1}(\eta)^{-1}
\Gamma_{N-1}^\top
\\
&\quad+
W_{N-1}^\top
D_{\boldsymbol\alpha_{N-1}}
\widehat\Lambda_{N-1}
D_{\boldsymbol\beta_{N-1}}
W_{N-1},
\\
J_{N-1}
&\triangleq
\frac{1}{2}
W_{N-1}^\top
\left(
D_{\boldsymbol\alpha_{N-1}}
+
D_{\boldsymbol\beta_{N-1}}
\right)
\widehat\Lambda_{N-1},
\end{aligned}
\end{equation}
then $L_{\mathcal Z}=1/\sqrt{F}$ is a certified local
$\ell_2$-Lipschitz upper bound for the ResNN in
(\ref{eq:resnn-formulation}) over
$\mathcal Z=\mathcal B(z_c,\delta_z)$.

For the one-hidden-layer case, i.e., $N=2$, the same conclusion holds if
\begin{equation}
\begin{bmatrix}
I & FA & FBW_2\\
FA^\top & H_1 & -J_1\\
FW_2^\top B^\top & -J_1^\top & \widehat\Lambda_1
\end{bmatrix}
\succeq 0,
\label{eq:direct-two-layer-terminal-certificate}
\end{equation}
where $H_1\triangleq FM_0+W_1^\top D_{\boldsymbol\alpha_1}\widehat\Lambda_1D_{\boldsymbol\beta_1}W_1$ and $J_1$ is $J_{N-1}$ with $N=2$.
\end{theorem}

\textit{Proof sketch.} As in ECLipsE-Gen-Local, we write the Lipschitz condition $F\|A\Delta z^{(0)}+BW_N\Delta z^{(N-1)}\|_2^2\leq\|\Delta z^{(0)}\|_2^2$ together with the slope constraints of all layers as one LMI in $(\Delta z^{(0)},\ldots,\Delta z^{(N-1)})$, with the hidden multipliers scaled by $\eta$ and the terminal multiplier written as $\widehat\Lambda_{N-1}/F$. A Schur complement moves the output into a separate block row $[I,\ FA,\ 0,\ldots,0,\ FBW_N]$. We then eliminate the blocks of $\Delta z^{(0)},\ldots,\Delta z^{(N-3)}$ one at a time by Schur complements. Unlike for an FNN, the skip term $FA$ couples the output row to the input block. Each elimination passes this coupling to the next block through $\Gamma_{k+1}=R_k^\top X_k^{-1}\Gamma_k$, and adds the eliminated block to $\Omega_{k+1}=\Omega_k+\Gamma_k^\top X_k^{-1}\Gamma_k$. The remaining three block rows give (\ref{eq:residual-terminal-certificate}).

Theorem~\ref{thm:residual-aware-decomposition} provides
residual-aware certificates for the \texttt{Acc} and \texttt{Fast} variants, with separate expressions for $N\geq3$ and $N=2$. At the terminal stage, we seek the largest $F$ subject to the corresponding residual-aware certificate, so that the resulting Lipschitz estimate $L_{\mathcal Z}=\sqrt{1/F}$ is minimized.
Although (\ref{eq:residual-terminal-certificate}) is not jointly convex in $(F,\eta,\widehat\Lambda_{N-1})$, keeping the input block from the proof of Theorem~\ref{thm:residual-aware-decomposition} and setting $\tau=\eta F$ gives the equivalent LMI
\begin{equation}
\begin{bmatrix}
I & FA & 0 & FBW_N\\
FA^\top & E_{00} & E_{01} & 0\\
0 & E_{01}^\top & E_{11} & -J_{N-1}\\
FW_N^\top B^\top & 0 & -J_{N-1}^\top & \widehat\Lambda_{N-1}
\end{bmatrix}
\succeq0,
\label{eq:terminal-affine-main}
\end{equation}
where, with $\Omega=\Omega_{N-1}$ and $\Gamma=\Gamma_{N-1}$, $E_{00}=(F-\tau)I+\tau\Omega^{-1}$, $E_{01}=-\tau\Omega^{-1}\Gamma^\top$, and $E_{11}=\tau(M_{N-2}+\Gamma\Omega^{-1}\Gamma^\top)+W_{N-1}^\top D_{\boldsymbol\alpha_{N-1}}\widehat\Lambda_{N-1}D_{\boldsymbol\beta_{N-1}}W_{N-1}$. This LMI is affine in $(F,\tau,\widehat\Lambda_{N-1})$. Since $E_{00}=F\Omega^{-1}T_{N-1}(\eta)$, its Schur complement with respect to $E_{00}$ recovers (\ref{eq:residual-terminal-certificate}). We therefore solve one SDP in CVX with SDPT3, with no search over $\eta$, and set $\eta=\tau/F$. For $N=2$, (\ref{eq:direct-two-layer-terminal-certificate}) is already affine in $(F,\widehat\Lambda_1)$.
To further reduce computational overhead, the \texttt{CF} variant replaces the optimization problem at every stage, including the terminal one, with explicit closed-form expressions, so the entire certificate propagation requires no semidefinite programs (SDPs) while still capturing the essential interaction between the skip and nonlinear branches.

\begin{proposition}[Closed-form terminal estimate]
\label{prop:closed-form-terminal-estimate}
Suppose that
$\alpha_{N-1,j}\beta_{N-1,j}\geq0$ for all
$j\in\mathbb Z_{d_{N-1}}$.
Adjust the terminal slope bounds and compute
$\overline\Lambda_{N-1}
=\overline\lambda_{N-1}I$
as in (\ref{eq:cf-hidden-solution}). \\
Let
$(\overline X_{N-1},
\overline R_{N-1},
\overline M_{N-1})$
be given by (\ref{eq:eclipse-recursion}) using the adjusted slopes and multiplier.\\
For $N\geq3$, define
$\overline\Gamma_N\triangleq
\overline R_{N-1}^\top
\overline X_{N-1}^{-1}\Gamma_{N-1}$,
$\overline\Omega_N\triangleq
\Omega_{N-1}
+\Gamma_{N-1}^\top
\overline X_{N-1}^{-1}\Gamma_{N-1}$, and
$Y_{N-1}\triangleq
BW_N+A\overline\Gamma_N^\top$.
For $N=2$, define
$Y_1\triangleq
BW_2+A\overline X_1^{-1}\overline R_1$.\\
Let
\begin{equation}
Q
\triangleq
\begin{cases}
A\overline\Omega_NA^\top
+Y_{N-1}\overline M_{N-1}^{-1}Y_{N-1}^\top,
&
N\geq3,\\
A\overline X_1^{-1}A^\top
+Y_1\overline M_1^{-1}Y_1^\top,
&
N=2.
\end{cases}
\label{eq:terminal-cf-gain}
\end{equation}
Then
$F=1/\sigma_{\max}(Q)$ and
$L_{\mathcal Z}=\sqrt{\sigma_{\max}(Q)}$
give the closed-form solution and certified Lipschitz estimate.
\end{proposition}

\begin{algorithm}[tb]
\caption{Residual-Aware Lipschitz Constant Estimation}
\label{alg:resnn-lipschitz-estimation}
\small
\textbf{Input}: ResNN parameters $\{W_k,b_k\}_{k=1}^{N}$, $A$, $B$, region $\mathcal B(z_c,\delta_z)$, activation $\phi$, and variant $\mathsf v\in\{\texttt{Acc},\texttt{Fast},\texttt{CF}\}$\\
\textbf{Output}: Local Lipschitz estimate $L_{\mathcal Z}$
\begin{algorithmic}[1]
\STATE Evaluate the nominal centers using (\ref{eq:fnn-formulation}) and set $M_0=I$, $\Gamma_1=I$, and $\Omega_1=0$
\FOR{$k=1,\ldots,N-2$}
    \STATE Refine $(\boldsymbol\alpha_k,\boldsymbol\beta_k)$ over $\mathcal V_k$
    \IF{$\mathsf v=\texttt{CF}$}
        \STATE Adjust the slopes, which requires $\boldsymbol\alpha_k\odot\boldsymbol\beta_k\geq0$, and compute $\Lambda_k$ using (\ref{eq:cf-hidden-solution}), with $\Lambda_k=I$ if $\sigma_{\max}(T_k)=0$
    \ELSIF{$\mathsf v=\texttt{Fast}$}
        \STATE Solve (\ref{eq:stage-problem-hidden}) with $\Lambda_k=\lambda_kI$ for $(c_k,\lambda_k)$
    \ELSE
        \STATE Solve (\ref{eq:stage-problem-hidden}) for $(c_k,\Lambda_k)$
    \ENDIF
    \STATE Compute $(X_k,R_k,M_k)$ using (\ref{eq:eclipse-recursion}), $\Gamma_{k+1}=R_k^\top X_k^{-1}\Gamma_k$, and $\Omega_{k+1}=\Omega_k+\Gamma_k^\top X_k^{-1}\Gamma_k$
\ENDFOR
\STATE Refine $(\boldsymbol\alpha_{N-1},\boldsymbol\beta_{N-1})$ over $\mathcal V_{N-1}$
\IF{$\mathsf v=\texttt{CF}$}
    \STATE Adjust the terminal slopes, compute $\overline\Lambda_{N-1}$ using (\ref{eq:cf-hidden-solution}), and compute $(\overline X_{N-1},\overline R_{N-1},\overline M_{N-1})$ using (\ref{eq:eclipse-recursion})
    \STATE Compute $Q$ using Proposition~\ref{prop:closed-form-terminal-estimate} and set $F^\star=1/\sigma_{\max}(Q)$
\ELSIF{$N\geq3$}
    \STATE Maximize $F$ over $(F,\tau,\widehat\Lambda_{N-1})$ subject to (\ref{eq:terminal-affine-main}), $F>0$, $\tau\geq0$, and
 $\widehat\Lambda_{N-1}\in\mathbb D_+$ for \texttt{Acc} or $\widehat\Lambda_{N-1}=\widehat\lambda_{N-1}I$ with $\widehat\lambda_{N-1}>0$ for \texttt{Fast}, and denote the resulting value by $F^\star$
\ELSE
    \STATE Maximize $F$ over $(F,\widehat\Lambda_1)$ subject to (\ref{eq:direct-two-layer-terminal-certificate}), $F>0$, and
 $\widehat\Lambda_1\in\mathbb D_+$ for \texttt{Acc} or $\widehat\Lambda_1=\widehat\lambda_1I$ with $\widehat\lambda_1>0$ for \texttt{Fast}, and denote the resulting value by $F^\star$
\ENDIF
\STATE Set $L_{\mathcal Z}=1/\sqrt{F^\star}$ and \textbf{return} $L_{\mathcal Z}$
\end{algorithmic}
\end{algorithm}

Together,
Theorem~\ref{thm:residual-aware-decomposition}, (\ref{eq:cf-hidden-solution}), and Proposition~\ref{prop:closed-form-terminal-estimate} give
the complete residual-aware certification procedure for the \texttt{Acc}, \texttt{Fast}, and \texttt{CF} variants, summarized in Algorithm~\ref{alg:resnn-lipschitz-estimation}.
Due to the page limit, we establish in Appendices A.1 and A.2 the well-posedness and feasibility of Algorithm~\ref{alg:resnn-lipschitz-estimation}, the validity of $L_{\mathcal Z}$, and the proofs of all theoretical statements. The enhanced tightness guarantee is stated below.

\begin{theorem}[Enhanced tightness]
\label{thm:enhanced-tightness}
For \texttt{Acc} and \texttt{Fast}, let $L_{\mathrm{nl}}$ be a certified local Lipschitz estimate of the nonlinear branch $Bf$ obtained with the same hidden-stage multipliers as Algorithm~\ref{alg:resnn-lipschitz-estimation} and a terminal multiplier of the same variant. Then $L_{\mathcal Z}\leq\sigma_{\max}(A)+L_{\mathrm{nl}}$.
\end{theorem}

\subsection{Robust Numerical
Implementation in Estimation}
\label{sec:numerical-robustness}

Although the stage problems are feasible in theory, their numerical solution
may be affected by ill-conditioning, overflow or underflow, and the finite
precision of SDP solvers.
We therefore use the safeguards summarized below, where affine-layer merging and the fallback rules follow ECLipsE-Gen-Local, while the normalization, relative interior margins, and terminal equilibration are new. Due to the space limit, their exact formulations are given in Appendix A.1 (Proposition A3) and Appendix B.2.

\begin{itemize}
    \item \textbf{Affine-layer merging}.
    Consecutive layers with fixed slopes are composed exactly, removing their
    associated stage problems.

    \item \textbf{Normalization and multiplier equilibration}.
    The hidden SDPs are normalized by $\|M_{i-1}\|_2$, while the terminal
    \texttt{Acc} multiplier is additionally equilibrated using
    neuron-wise local-gain factors.

    \item \textbf{Interior margins}.
    Small trace-relative margins are imposed on the hidden and terminal LMIs
    to keep the computed certificates away from numerical singularity.

    \item \textbf{Fallback rules}.
    If an \texttt{Acc} stage fails, the valid \texttt{Fast} and
    \texttt{CF} candidates are compared using $c_i$ at a hidden stage
    and $F$ at the terminal stage. If a \texttt{Fast} stage fails, the
    \texttt{CF} candidate is used when it is valid, which requires $\boldsymbol\alpha_i\odot\boldsymbol\beta_i\geq0$.
\end{itemize}

Note that as \texttt{CF} is evaluated in closed form, the fallback comparisons
introduce negligible computational overhead.

\section{Numerical Experiments}
\label{sec:numerical-experiments}
\begin{figure*}[!t]
\centering
\includegraphics[width=\textwidth]{\detokenize{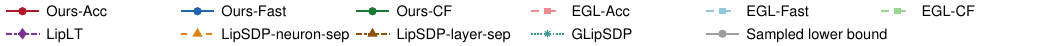}}\\[1pt]
\includegraphics[width=0.245\textwidth]{\detokenize{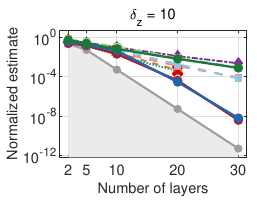}}\hfill
\includegraphics[width=0.245\textwidth]{\detokenize{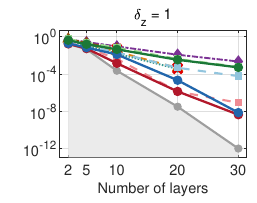}}\hfill
\includegraphics[width=0.245\textwidth]{\detokenize{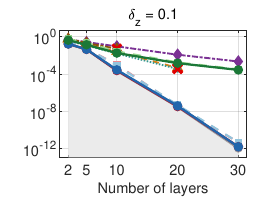}}\hfill
\includegraphics[width=0.245\textwidth]{\detokenize{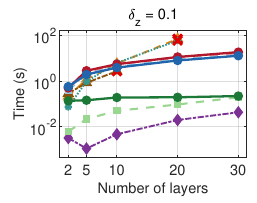}}%
\\[1pt]
\includegraphics[width=0.245\textwidth]{\detokenize{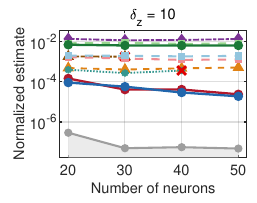}}\hfill
\includegraphics[width=0.245\textwidth]{\detokenize{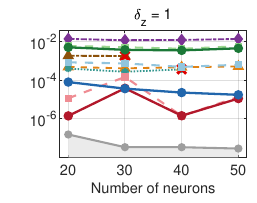}}\hfill
\includegraphics[width=0.245\textwidth]{\detokenize{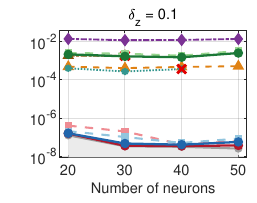}}\hfill
\includegraphics[width=0.245\textwidth]{\detokenize{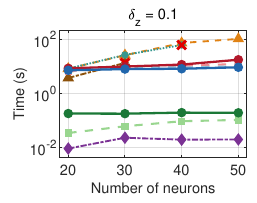}}%
\caption{Results for moderate ResNNs, with the hidden-layer width at $40$ (top row) and the number of layers at $20$ (bottom row). The first three columns show normalized Lipschitz estimates at $\delta_z=10$, $1$, and $0.1$, and the last column shows computation times at $\delta_z=0.1$ (all radii in Appendix C). Colors mark the variants, dark for \texttt{Ours} and light for EGL, and line styles mark the methods. All curves are certified upper bounds except the sampled lower bound, below which the region is shaded gray.}
\label{fig:AId_results}
\end{figure*}
To demonstrate the strength of our proposed methods, we estimate the local Lipschitz constant of the ResNNs in (\ref{eq:resnn-formulation}) over the Euclidean input region
$
\mathcal{B}(z_c,\delta_z)
\triangleq
\left\{
z\in\mathbb{R}^{d_0}
:
\|z-z_c\|_2\leq\delta_z
\right\},
$
where
for the random ResNNs
we choose $z_c=[-8.8, 12.7, -1.1, 20.3, 5.4]^\top$ and vary $\delta_z\in\{10,1,0.1\}$.
We compare to state-of-the-art $\ell_2$ Lipschitz estimation methods that include LipSDP \cite{fazlyab2019efficient}, GLipSDP \cite{pauli2024lipschitz},
LipLT \cite{fazlyab2023certified},
ECLipsE-Gen-Local, abbreviated as EGL \cite{xu2026eclipsegenlocal}, and the baseline trivial product-of-norms bound.
LipSDP, GLipSDP, and LipLT provide global estimates, while EGL and our algorithms provide local estimates using slope bounds refined over $\mathcal{B}(z_c,\delta_z)$. While our algorithms, GLipSDP, and LipLT directly account for the residual structure,
 LipSDP and EGL are applicable only to the FNN branch $f$. Therefore, their ResNN estimates are obtained from $
L_g^{\mathrm{sep}}
=
\|A\|_2+\|B\|_2L_f,$
which are denoted by LipSDP-sep and EGL-sep, respectively.
This comparison can directly evaluate the improvement obtained by using residual-aware certificates.
The LipLT implementation for ResNNs is described in Appendix B.3.
All reported results are normalized with respect to the trivial bound
$
L_g^{\mathrm{triv}}
=
\|A\|_2
+
\|B\|_2
\|W_N\|_2
\prod_{i=1}^{N-1}
\max\{|\alpha|,|\beta|\}\|W_i\|_2,
$
where $\alpha$ and $\beta$ are the global lower and upper slope bounds of the activation function, respectively.
As a lower bound on the true local Lipschitz constant, we report the largest exact Jacobian norm over $z_c$ and $10^5$ points each sampled in $\mathcal{B}(z_c,\delta_z)$ and on its boundary. All other estimates are certified upper bounds, and the runtimes include the terminal SDP.
The detailed procedure used to generate the random ResNNs in the following experiments, together with all raw data underlying the reported results, is provided in
Appendices B.1 and C
due to space limitations.

\subsection{Moderate Residual Neural Networks}
\label{sec:moderate-resnns}

We first consider moderately sized ResNNs with $A=I$ to include GLipSDP in the comparison. We randomly generate the nonlinear branch with the number of layers selected from $\{2,5,10,20,30\}$ and the uniform hidden-layer width selected from $\{20,30,40,50\}$. The input and output dimensions are both $5$, and the activation function is ELU. We conduct extensive experiments over all combinations of network size and region scale, and visualize the representative results with the hidden-layer width fixed at $40$ and the number of layers fixed at $20$, respectively.

We start with a focus on the local estimation results. In
Fig.~\ref{fig:AId_results},
for matched variants and $\delta_z$,
\texttt{Ours} is overall tighter than EGL, with
 the largest gain reaching $1.08\times10^5$, exceeding five orders of magnitude. This demonstrates that explicitly exploiting the residual structure effectively reduces conservatism and extends scalable Lipschitz  estimation beyond methods designed primarily for FNNs.
Moreover, the red (\texttt{Acc}), blue (\texttt{Fast}), and green (\texttt{CF}) curves reveal
a clear tightness-efficiency tradeoff. The \texttt{Acc} variant is generally the tightest, with \texttt{Ours-Acc} approaching the
sampled lower bound
\begin{figure*}[!t]
\centering
\includegraphics[width=\textwidth]{\detokenize{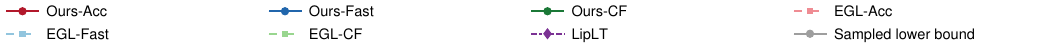}}\\[1pt]
\includegraphics[width=0.245\textwidth]{\detokenize{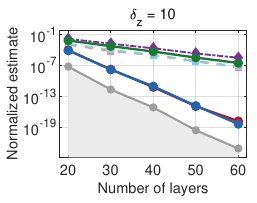}}\hfill
\includegraphics[width=0.245\textwidth]{\detokenize{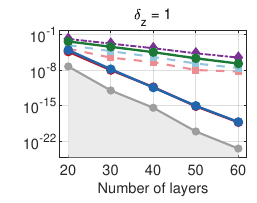}}\hfill
\includegraphics[width=0.245\textwidth]{\detokenize{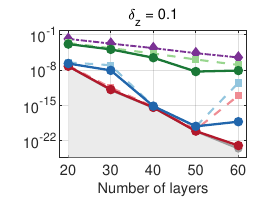}}\hfill
\includegraphics[width=0.245\textwidth]{\detokenize{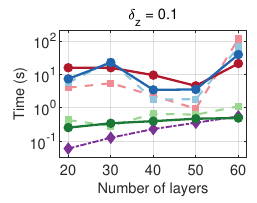}}%
\\[1pt]
\includegraphics[width=0.245\textwidth]{\detokenize{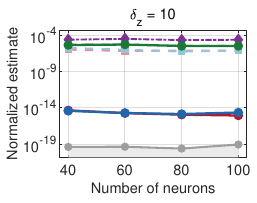}}\hfill
\includegraphics[width=0.245\textwidth]{\detokenize{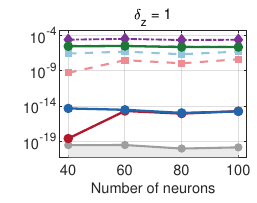}}\hfill
\includegraphics[width=0.245\textwidth]{\detokenize{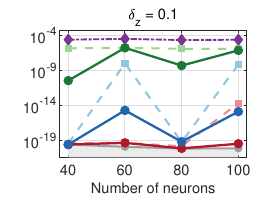}}\hfill
\includegraphics[width=0.245\textwidth]{\detokenize{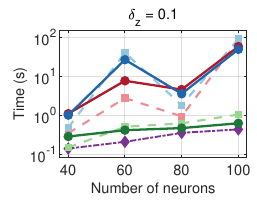}}%
\caption{Results for large ResNNs, with the hidden-layer width at $80$ (top row) and the depth at $50$ (bottom row). Columns, colors, line styles, and shading are as in Figure~\ref{fig:AId_results}.}
\label{fig:full_results}
\end{figure*}
with a median ratio of $1.06$ at $\delta_z=0.1$,
while \texttt{CF} remains nearly instantaneous and all local methods  tighten as $\delta_z$ decreases.
In contrast, LipSDP, GLipSDP, and LipLT provide global estimates and therefore cannot exploit smaller input regions, making them increasingly uncompetitive as $\delta_z$ shrinks. \texttt{Ours-Acc} is tighter than LipLT in all $60$ cases.
 Their rapidly growing matrix computations also lead to numerical failure as network depth and width increase, eventually producing \texttt{NaN} results, as marked by the red crosses. This loss of numerical reliability, together with the sharply increasing computational burden, makes these methods impractical for the substantially larger ResNNs considered next, which more closely reflect the scale of residual architectures used as building blocks in modern models.

\subsection{Large Residual Neural Networks}
\label{sec:large-resnns}
To further assess efficiency, scalability, and tightness at a larger scale, we consider a broader collection of randomly generated ResNNs with a fully random skip matrix $A$. We use LeakyReLU activations, depths in $\{20,30,40,50,60\}$, uniform hidden-layer widths in $\{40,60,80,100\}$, and input and output dimensions both equal to $5$.
LipSDP-sep and GLipSDP are excluded due to the limitations discussed
in Section~\ref{sec:moderate-resnns}.
 Among all $20$ architectures, we visualize representative results with width at $80$ and depth at $50$.

As shown in
Fig.~\ref{fig:full_results},
for matched variants and $\delta_z$, the solid curves (Ours)
generally lie below the corresponding dashed curves (EGL).
 In fact, \texttt{Ours} improves over \texttt{EGL} by a factor of up to $1.58\times10^{11}$, while at $\delta_z=0.1$, \texttt{Ours-Acc} remains within $1.5$ times the
sampled lower bound
for $16$ of the $20$ architectures.
At $\delta_z=10$, \texttt{Ours-Acc} gains at least $10^3$ times over EGL in $16$ of the $20$ architectures, so the largest gains are not isolated, and it is tighter than LipLT in all $60$ cases.
These accuracy gains are achieved without increasing the computational scale, with \texttt{Ours-CF} remaining nearly instantaneous.
 The small feasibility margin and scaling introduced in our stage optimization also substantially improve numerical robustness. Across the $120$ \texttt{Acc} and \texttt{Fast} runs, EGL averages $11.8$ layerwise fallbacks per run and triggers up to $40$ fallbacks in a single $60$-layer network, whereas \texttt{Ours} triggers fallback in only $3$ of the $120$ runs, once in each.
The effect is compound, since our estimates combine the joint certificate with the margins, scaling, and fallback rules added for robust estimation. The margins make the hidden stages slightly conservative, so at $\delta_z=0.1$, \texttt{Ours} is looser than EGL in $10$ \texttt{Fast} cases and one \texttt{Acc} case. Due to the space limit, the ablation that isolates the joint certificate and its relation to a skip-branch cancellation measure are given in Appendix B.5. There, \texttt{Ours} is tighter than EGL-match, which shares our hidden stages, in $115$ of the $120$ \texttt{Acc} and \texttt{Fast} cases, including all $11$ above.
Overall, \texttt{Ours} achieves overall tighter bounds and is numerically robust across all variants, within comparable computational budgets, with more pronounced advantages on larger networks.

\subsection{Trained Residual Neural Network on MNIST}
\label{sec:mnist-resnn}
We train a ResNN on MNIST \cite{lecun1998gradient} with $d_0=784$, five hidden layers of width $64$, LeakyReLU, and $d_N=10$, reaching $98.03\%$ test accuracy, and take the first test image as $z_c$. LipSDP-sep fails at this size, and GLipSDP does not apply since $A\neq I$. \texttt{Ours} is the tightest at every radius, up to $3.1$ times tighter than EGL for matched variants and $7.5$ times tighter than LipLT, with \texttt{Ours-CF} under $0.4$ seconds. Due to the space limit, the full results are reported in Appendix C.3.

\section{Conclusion}
This paper developed residual-aware local Lipschitz certificates that explicitly exploit the interaction between the skip and nonlinear branches of ResNNs. This removes the restriction of existing scalable estimation methods to primarily FNN architectures. The resulting algorithm offers \texttt{Acc}, \texttt{Fast}, and \texttt{CF} variants with complementary tightness-efficiency tradeoffs, scales to substantially larger networks than existing methods, and
manages to achieve overall tighter bounds within comparable computational budgets.
  In particular, our methods improve tightness by up to eleven orders of magnitude, while \texttt{CF} remains near-instantaneous. While multiple residual blocks can already be handled through direct composition,
a natural extension that passes a matrix certificate between blocks is outlined in Appendix A.3 due to the space limit, and
future work will develop tighter multi-block certificates and assess their potential application and impact in downstream task-oriented applications.

\paragraph{Generative AI Use.}
Generative AI tools were used to assist with language polishing, organization, manuscript layout, and code debugging during the preparation of this work. The authors independently reviewed and verified all technical claims, mathematical derivations, references, implementation details, experimental procedures, and reported results, and assume full responsibility for the manuscript.

{\small
\bibliography{aaai2027}
}

\appendix

\section{Theory}
\subsection{Proofs of the Theoretical Results}
\label{sec:proofs-main-results}
We first present the proofs of the theoretical results established in the main paper. For readability, we restate each result before its proof.\\
\textbf{Trivial cases.}
We focus on nontrivial residual architectures satisfying $N\geq2$,
$A\neq0$, $B\neq0$, and $W_i\neq0$ for all $i\in\mathbb Z_N$.
When $N=1$, the mapping is affine with constant
Jacobian $A+BW_1$, and its Lipschitz constant is directly given by
$\sigma_{\max}(A+BW_1)$. If $B=0$ or $W_i=0$ for some
$i\in\mathbb Z_N$, the nonlinear branch is independent of the input,
so the mapping has constant Jacobian $A$ and Lipschitz constant
$\sigma_{\max}(A)$. If $A=0$, the skip branch is absent and the problem
reduces to Lipschitz estimation of an FNN.

\textbf{\texttt{Fast} stage problem.}
For the \texttt{Fast} variant, reduce
$\Lambda_i=\lambda_iI$ and define
\begin{equation}
\begin{aligned}
X_i^{\mathrm F}(\lambda_i)
&\triangleq
M_{i-1}
+\lambda_i
W_i^\top
D_{\boldsymbol\alpha_i}
D_{\boldsymbol\beta_i}
W_i,\\
R_i^{\mathrm F}(\lambda_i)
&\triangleq
\frac{\lambda_i}{2}
W_i^\top
\left(
D_{\boldsymbol\alpha_i}
+
D_{\boldsymbol\beta_i}
\right).
\end{aligned}
\label{eq:fast-stage-matrices-supp}
\end{equation}
The resulting scalar multiplier problem is
\begin{equation}
\begin{aligned}
\sup_{c_i,\lambda_i}\quad
&c_i\\
\mathrm{s.t.}\quad
&
\begin{bmatrix}
X_i^{\mathrm F}(\lambda_i)
&
-R_i^{\mathrm F}(\lambda_i)\\
-R_i^{\mathrm F}(\lambda_i)^\top
&
\lambda_iI-c_iW_{i+1}^\top W_{i+1}
\end{bmatrix}
\succ0,\\
&c_i>0,\quad\lambda_i>0.
\end{aligned}
\label{eq:fast-stage-problem-supp}
\end{equation}
\textbf{Proposition A1.}
(\citealp{xu2026eclipsegenlocal})
Suppose that $M_{i-1}\succ0$ and
$\alpha_{i,j}\beta_{i,j}\geq0$ for all
$j\in\mathbb Z_{d_i}$. Consider the surrogate of
(10) obtained by restricting
$\Lambda_i=\lambda_i I$ and replacing
$W_{i+1}^\top W_{i+1}$ by $I$. Define the adjusted slope bounds
\begin{equation}
(\overline{\alpha}_{i,j},\overline{\beta}_{i,j})
\triangleq
\begin{cases}
(0,\beta_{i,j}),
&
0\leq\alpha_{i,j}\leq\beta_{i,j},\\
(\alpha_{i,j},0),
&
\alpha_{i,j}\leq\beta_{i,j}\leq0,
\end{cases}
\label{eq:cf-relaxed-slopes}
\end{equation}
and let
\begin{equation}
T_i
\triangleq
\left(
D_{\overline{\boldsymbol\alpha}_i}
+
D_{\overline{\boldsymbol\beta}_i}
\right)
W_iM_{i-1}^{-1}W_i^\top
\left(
D_{\overline{\boldsymbol\alpha}_i}
+
D_{\overline{\boldsymbol\beta}_i}
\right).
\label{eq:cf-matrix}
\end{equation}
If $\sigma_{\max}(T_i)>0$, then \begin{equation}
\Lambda_i^{\mathrm{CF}}
=
\lambda_i^{\mathrm{CF}}I
=
\frac{2}{\sigma_{\max}(T_i)}I,
\quad
c_i^{\mathrm{CF}}
=
\frac{1}{\sigma_{\max}(T_i)}
\label{eq:cf-hidden-solution-app}
\end{equation}
give the supremum of the resulting surrogate problem, which is approached by strictly feasible points with $\Lambda_i=\Lambda_i^{\mathrm{CF}}$.

\textbf{Proof.}
When $0\leq\alpha_{i,j}\leq\beta_{i,j}$, the adjusted interval
$[0,\beta_{i,j}]$ contains $[\alpha_{i,j},\beta_{i,j}]$. Similarly,
when $\alpha_{i,j}\leq\beta_{i,j}\leq0$, the adjusted interval
$[\alpha_{i,j},0]$ contains $[\alpha_{i,j},\beta_{i,j}]$. Hence, the
adjusted slope bounds remain valid.

Since one endpoint of every adjusted interval is zero,
$D_{\overline{\boldsymbol\alpha}_i}
D_{\overline{\boldsymbol\beta}_i}=0$.
Substituting the adjusted slopes and $\Lambda_i=\lambda_iI$ into (7)
gives $X_i=M_{i-1}$ and
\begin{equation*}
M_i
=
\lambda_iI-\frac{\lambda_i^2}{4}T_i.
\end{equation*}

After replacing $W_{i+1}^\top W_{i+1}$ by $I$, the surrogate
condition $M_i-c_iI\succeq0$ is equivalent to
\begin{equation*}
c_i
\leq
\lambda_i
-
\frac{\lambda_i^2}{4}\sigma_{\max}(T_i).
\end{equation*}
The right-hand side is a concave quadratic in $\lambda_i$, maximized at
$\lambda_i=2/\sigma_{\max}(T_i)$ with value
$c_i=1/\sigma_{\max}(T_i)$. Therefore,
\begin{equation*}
\Lambda_i^{\mathrm{CF}}
=
\frac{2}{\sigma_{\max}(T_i)}I,
\quad
c_i^{\mathrm{CF}}
=
\frac{1}{\sigma_{\max}(T_i)},
\end{equation*}
which give the supremum of the surrogate problem. For every $c_i<c_i^{\mathrm{CF}}$, the pair $(\Lambda_i^{\mathrm{CF}},c_i)$ is strictly feasible. At $c_i=c_i^{\mathrm{CF}}$,
$M_i-c_iI$ is singular along a top eigenvector of $T_i$, so the point lies on
the boundary of the feasible set of the strict surrogate condition.
Since $X_i=M_{i-1}\succ0$ and
$M_i=\frac{2}{\sigma_{\max}(T_i)}I-\frac{1}{\sigma_{\max}(T_i)^2}T_i
\succeq\frac{1}{\sigma_{\max}(T_i)}I\succ0$,
(10) holds strictly for small enough $c_i>0$, so $\Lambda_i^{\mathrm{CF}}$
yields a valid certificate. This proves the result.
\hfill$\square$

\textbf{Proposition A2.}
Given $M_{i-1}\succ0$, let
\begin{equation*}
v_c^{(i)}=W_i z_c^{(i-1)}+b_i,
\quad
r_i=\delta_z\sqrt{\operatorname{diag}
\left(W_iM_{i-1}^{-1}W_i^\top\right)}.
\end{equation*}
Then all preactivations at layer $i$ lie in
$\mathcal V_i=[v_c^{(i)}-r_i,v_c^{(i)}+r_i]$. Let
$\partial_{\mathrm C}\phi$ denote the Clarke generalized subdifferential. The neuron-wise bounds
{\small\begin{equation}
\alpha_{i,j}
\triangleq
\inf_{\substack{t\in\mathcal V_{i,j},\ s\in\partial_{\mathrm C}\phi(t)}}s,
\quad
\beta_{i,j}
\triangleq
\sup_{\substack{t\in\mathcal V_{i,j}, \ s\in\partial_{\mathrm C}\phi(t)}}s,
\quad j\in\mathbb Z_{d_i},
\label{eq:refined-slope-bounds}
\end{equation}}
give valid slope vectors
$\boldsymbol\alpha_i=[\alpha_{i,j}]_{j=1}^{d_i}$ and
$\boldsymbol\beta_i=[\beta_{i,j}]_{j=1}^{d_i}$.

\textbf{Proof.}
Proposition 4 of \cite{xu2026eclipsegenlocal} gives the coordinate-wise
Lipschitz estimate from the network input to the $j$th preactivation at
layer $i$ as
\begin{equation*}
L_j^{(0,i)}
=
\sqrt{
\left(
W_iM_{i-1}^{-1}W_i^\top
\right)_{j,j}
},
\end{equation*}
where $L_j^{(0,i)}$ denotes the certified local $\ell_2$-Lipschitz
upper bound from the network input $z$ to the $j$th preactivation
$v_j^{(i)}$ over $\mathcal Z$.
Applying Theorem~6 of \cite{xu2026eclipsegenlocal} to
$\mathcal Z=\mathcal B(z_c,\delta_z)$ then gives
\begin{equation*}
\left|
v_j^{(i)}-(v_c^{(i)})_j
\right|
\leq
\delta_z L_j^{(0,i)}
=
r_{i,j}.
\end{equation*}
Therefore, $v^{(i)}\in\mathcal V_i
=[v_c^{(i)}-r_i,v_c^{(i)}+r_i]$.

For each neuron $j$, the definitions in
(\ref{eq:refined-slope-bounds}) take the infimum and supremum of the
Clarke generalized derivatives of $\phi$ over the certified interval
$\mathcal V_{i,j}$. Hence, every admissible slope belongs to
$[\alpha_{i,j},\beta_{i,j}]$, proving that
$\boldsymbol\alpha_i$ and $\boldsymbol\beta_i$ are valid neuron-wise
slope bounds.
\hfill$\square$

\textbf{Theorem 1.}
For ResNNs with $N\geq 3$, let
$\Lambda_i\in\mathbb D_+$, $i\in\mathbb Z_{N-2}$, be multipliers obtained
from the layer-level recursion, and let $(X_i,R_i,M_i)$ be given by
(7). Set
$\Gamma_1\triangleq I_{d_0}$ and define
\begin{equation}
\Gamma_{k+1}
\triangleq
R_k^\top X_k^{-1}\Gamma_k,
\
\Omega_{N-1}
\triangleq
\sum_{k=1}^{N-2}
\Gamma_k^\top X_k^{-1}\Gamma_k,
\label{eq:gamma-omega-recursion-app}
\end{equation}
where $k=1,\ldots,N-2$ in the recursion for $\Gamma_{k+1}$.

For $\eta\geq 0$, define
\begin{equation}
T_{N-1}(\eta)
\triangleq
\eta I_{d_0}
+
(1-\eta)\Omega_{N-1},
\label{eq:prefix-scaling-matrix-app}
\end{equation}
and suppose that $T_{N-1}(\eta)\succ 0$. If there exist
$F>0$, $\eta\geq 0$, and
$\widehat\Lambda_{N-1}\in\mathbb D_+$ such that
\begin{equation}
\begin{bmatrix}
P_{N-1}(\eta)
&
G_{N-1}(\eta)
&
FBW_N
\\
G_{N-1}(\eta)^\top
&
H_{N-1}(\eta)
&
-J_{N-1}
\\
FW_N^\top B^\top
&
-J_{N-1}^\top
&
\widehat\Lambda_{N-1}
\end{bmatrix}
\succeq 0,
\label{eq:residual-terminal-certificate-app}
\end{equation}
where
\begin{equation}
\begin{aligned}
P_{N-1}(\eta)
&\triangleq
I
-
FA
T_{N-1}(\eta)^{-1}
\Omega_{N-1}
A^\top,
\\
G_{N-1}(\eta)
&\triangleq
F\eta A
T_{N-1}(\eta)^{-1}
\Gamma_{N-1}^\top,
\\
H_{N-1}(\eta)
&\triangleq
F\eta M_{N-2}
+
F\eta(1-\eta)
\Gamma_{N-1}
T_{N-1}(\eta)^{-1}
\Gamma_{N-1}^\top
\\
&\quad+
W_{N-1}^\top
D_{\boldsymbol\alpha_{N-1}}
\widehat\Lambda_{N-1}
D_{\boldsymbol\beta_{N-1}}
W_{N-1},
\\
J_{N-1}
&\triangleq
\frac{1}{2}
W_{N-1}^\top
\left(
D_{\boldsymbol\alpha_{N-1}}
+
D_{\boldsymbol\beta_{N-1}}
\right)
\widehat\Lambda_{N-1},
\end{aligned}
\end{equation}
then $L_{\mathcal Z}=1/\sqrt{F}$ is a certified local
$\ell_2$-Lipschitz upper bound for the ResNN in
(1) over
$\mathcal Z=\mathcal B(z_c,\delta_z)$.

For the one-hidden-layer case, i.e., $N=2$, if
\begin{equation}
\begin{bmatrix}
I
&
FA
&
FBW_2
\\
FA^\top
&
H_1
&
-J_1
\\
FW_2^\top B^\top
&
-J_1^\top
&
\widehat\Lambda_1
\end{bmatrix}
\succeq 0,
\
F>0,
\
\widehat\Lambda_1\in\mathbb D_+,
\label{eq:direct-two-layer-terminal-certificate-app}
\end{equation}
where
\begin{equation}
\begin{aligned}
H_1
&\triangleq
FM_0
+
W_1^\top
D_{\boldsymbol\alpha_1}
\widehat\Lambda_1
D_{\boldsymbol\beta_1}
W_1,
\\
J_1
&\triangleq
\frac{1}{2}
W_1^\top
\left(
D_{\boldsymbol\alpha_1}
+
D_{\boldsymbol\beta_1}
\right)
\widehat\Lambda_1,
\end{aligned}
\label{eq:proof-HJ-def}
\end{equation}
then $L_{\mathcal Z}=1/\sqrt{F}$ is a certified local
$\ell_2$-Lipschitz upper bound for the ResNN in
(1) over
$\mathcal Z=\mathcal B(z_c,\delta_z)$.

\textbf{Proof.}
First consider the case $N\geq3$. Following the heterogeneous-slope
large-LMI construction in Theorem~2 of
\cite{xu2026eclipsegenlocal}, replace $\Lambda_i$ by
$\eta\Lambda_i$ for $i\in\mathbb Z_{N-2}$ and replace the terminal
multiplier $\Lambda_{N-1}$ by
$\widehat\Lambda_{N-1}/F$. For the residual output map
$g(z)=Az+BW_Nz^{(N-1)}+Bb_N$, the resulting condition is
{
\renewcommand{\arraystretch}{1.05}
\begin{equation}
\mathcal K_N
\triangleq
\begin{bmatrix}
\widetilde P_1 & \widetilde R_2 & 0 & \cdots & \widetilde C\\
\widetilde R_2^\top & \widetilde P_2 & \widetilde R_3 & \ddots & 0\\
0 & \widetilde R_3^\top & \widetilde P_3 & \ddots & \vdots\\
\vdots & \ddots & \ddots & \widetilde P_{N-1} & \widetilde R_N\\
\widetilde C^\top & 0 & \cdots & \widetilde R_N^\top & \widetilde P_N
\end{bmatrix}
\succeq0,
\label{eq:complete-residual-certificate}
\end{equation}
}
where $\widetilde C=-FA^\top BW_N$ and
\begin{equation*}
\begin{aligned}
\widetilde P_1
&=
I+\eta W_1^\top D_{\boldsymbol\alpha_1}\Lambda_1
D_{\boldsymbol\beta_1}W_1-FA^\top A,
\\
\widetilde P_i
&=
\eta\Lambda_{i-1}
+\eta W_i^\top D_{\boldsymbol\alpha_i}\Lambda_i
D_{\boldsymbol\beta_i}W_i,
\quad 2\leq i\leq N-2,
\\
\widetilde P_{N-1}
&=
\eta\Lambda_{N-2}
+\frac{1}{F}W_{N-1}^\top D_{\boldsymbol\alpha_{N-1}}
\widehat\Lambda_{N-1}D_{\boldsymbol\beta_{N-1}}W_{N-1},
\\
\widetilde P_N
&=
\frac{1}{F}\widehat\Lambda_{N-1}
-FW_N^\top B^\top BW_N,
\\
\widetilde R_i
&=
-\eta R_{i-1},
\quad 2\leq i\leq N-1,
\quad
\widetilde R_N=-\frac{1}{F}J_{N-1}.
\end{aligned}
\end{equation*}

We first verify that
(\ref{eq:complete-residual-certificate}) is a valid Lipschitz
condition. Consider arbitrary $z_1,z_2\in\mathcal Z$ and let
$\Delta z^{(i)}=z_1^{(i)}-z_2^{(i)}$. Define
\begin{equation*}
\Delta z
=
\begin{bmatrix}
(\Delta z^{(0)})^\top & \cdots &
(\Delta z^{(N-1)})^\top
\end{bmatrix}^{\!\top}
\end{equation*}
and
{
\small
\begin{equation*}
\mathcal Y_i(\Lambda)
\triangleq
\begin{bmatrix}
W_i^\top D_{\boldsymbol\alpha_i}\Lambda
D_{\boldsymbol\beta_i}W_i
&
-\frac{1}{2}W_i^\top
(D_{\boldsymbol\alpha_i}+D_{\boldsymbol\beta_i})\Lambda
\\
-\frac{1}{2}\Lambda
(D_{\boldsymbol\alpha_i}+D_{\boldsymbol\beta_i})W_i
&
\Lambda
\end{bmatrix}.
\end{equation*}
}
Left and right multiplying
(\ref{eq:complete-residual-certificate}) by
$\Delta z^\top$ and $\Delta z$ gives
\begin{equation}
\begin{aligned}
0\leq{}&
\|\Delta z^{(0)}\|_2^2
+\eta\sum_{i=1}^{N-2}
\begin{bmatrix}
\Delta z^{(i-1)}\\
\Delta z^{(i)}
\end{bmatrix}^{\!\top}
\mathcal Y_i(\Lambda_i)
\begin{bmatrix}
\Delta z^{(i-1)}\\
\Delta z^{(i)}
\end{bmatrix}
\\
&+\frac{1}{F}
\begin{bmatrix}
\Delta z^{(N-2)}\\
\Delta z^{(N-1)}
\end{bmatrix}^{\!\top}
\mathcal Y_{N-1}(\widehat\Lambda_{N-1})
\begin{bmatrix}
\Delta z^{(N-2)}\\
\Delta z^{(N-1)}
\end{bmatrix}
\\
&-
F\left\|
A\Delta z^{(0)}+BW_N\Delta z^{(N-1)}
\right\|_2^2.
\end{aligned}
\label{eq:residual-large-lmi-quadratic-form}
\end{equation}
By the slope-restrictedness condition in Assumption~1, each quadratic
term involving $\mathcal Y_i$ is nonpositive. Therefore,
\begin{equation*}
F\left\|
A\Delta z^{(0)}+BW_N\Delta z^{(N-1)}
\right\|_2^2
\leq
\|\Delta z^{(0)}\|_2^2.
\end{equation*}
Since
$g(z_1)-g(z_2)
=A\Delta z^{(0)}+BW_N\Delta z^{(N-1)}$, it follows that
\begin{equation*}
\|g(z_1)-g(z_2)\|_2
\leq
\frac{1}{\sqrt F}\|z_1-z_2\|_2.
\end{equation*}
Hence, any $F>0$ satisfying
(\ref{eq:complete-residual-certificate}) gives the certified bound
$L_{\mathcal Z}=1/\sqrt F$.

It remains to reduce
(\ref{eq:complete-residual-certificate}) to the terminal condition in
the theorem. Define
\begin{equation*}
\mathcal E_N
\triangleq
\begin{bmatrix}
A & 0 & \cdots & 0 & BW_N
\end{bmatrix},
\quad
\mathcal S_N
\triangleq
\mathcal K_N+F\mathcal E_N^\top\mathcal E_N.
\end{equation*}
Since
$\mathcal K_N=\mathcal S_N-F\mathcal E_N^\top\mathcal E_N$,
the Schur complement gives
\begin{equation}
\mathcal K_N\succeq0
\quad\Longleftrightarrow\quad
\begin{bmatrix}
I & F\mathcal E_N\\
F\mathcal E_N^\top & F\mathcal S_N
\end{bmatrix}
\succeq0.
\label{eq:residual-reverse-schur}
\end{equation}

For compactness, we write
\begin{equation*}
\begin{aligned}
D_1
&\triangleq
F\left(\eta X_1+(1-\eta)I\right),
\\
D_i
&\triangleq
F\eta\left(
\Lambda_{i-1}
+W_i^\top D_{\boldsymbol\alpha_i}\Lambda_i
D_{\boldsymbol\beta_i}W_i
\right),
\quad 2\leq i\leq N-2,
\\
D_{N-1}
&\triangleq
F\eta\Lambda_{N-2}
+W_{N-1}^\top D_{\boldsymbol\alpha_{N-1}}
\widehat\Lambda_{N-1}
D_{\boldsymbol\beta_{N-1}}W_{N-1}.
\end{aligned}
\end{equation*}
Expanding (\ref{eq:residual-reverse-schur}) then gives
{
\scriptsize
\begin{equation}
\begin{bmatrix}
I & FA & 0 & \cdots & 0 & FBW_N\\
FA^\top & D_1 & -F\eta R_1 & \cdots & 0 & 0\\
0 & -F\eta R_1^\top & D_2 & \ddots & \vdots & \vdots\\
\vdots & \vdots & \ddots & \ddots & -F\eta R_{N-2} & 0\\
0 & 0 & \cdots & -F\eta R_{N-2}^\top & D_{N-1} & -J_{N-1}\\
FW_N^\top B^\top & 0 & \cdots & 0 & -J_{N-1}^\top
& \widehat\Lambda_{N-1}
\end{bmatrix}
\succeq0.
\label{eq:expanded-residual-reverse-schur}
\end{equation}
}

We first perform the reduction for $\eta>0$. For the intermediate
steps, let
\begin{equation*}
\Omega_k
\triangleq
\sum_{\ell=1}^{k-1}
\Gamma_\ell^\top X_\ell^{-1}\Gamma_\ell,
\quad
T_k(\eta)
\triangleq
\eta I+(1-\eta)\Omega_k,
\end{equation*}
where $\Omega_1=0$, $T_1(\eta)=\eta I$, and $\Gamma_1=I$.
After the first $k-1$ network blocks in
(\ref{eq:expanded-residual-reverse-schur}) have been eliminated, define
\begin{equation*}
\begin{aligned}
A_k
&\triangleq
I-FA T_k(\eta)^{-1}\Omega_kA^\top,
\\
C_k
&\triangleq
F\eta A T_k(\eta)^{-1}\Gamma_k^\top,
\\
D_k^{\mathrm r}
&\triangleq
F\eta\left(
X_k+(1-\eta)\Gamma_k
T_k(\eta)^{-1}\Gamma_k^\top
\right).
\end{aligned}
\end{equation*}
For $k=1$, these expressions give
$A_1=I$, $C_1=FA$, and
$D_1^{\mathrm r}=D_1$.

For $k=1,\ldots,N-3$, the principal submatrix involving the output
block, the $k$th remaining network block, and the subsequent network
block is
{\small
\begin{equation}
\begin{bmatrix}
A_k & C_k & 0\\
C_k^\top & D_k^{\mathrm r} & -F\eta R_k\\
0 & -F\eta R_k^\top
&
F\eta\left(
\Lambda_k+W_{k+1}^\top D_{\boldsymbol\alpha_{k+1}}
\Lambda_{k+1}D_{\boldsymbol\beta_{k+1}}W_{k+1}
\right)
\end{bmatrix}.
\label{eq:intermediate-reduced-block}
\end{equation}
}
The matrix inversion lemma gives
\begin{equation}
\begin{aligned}
(D_k^{\mathrm r})^{-1}
=
\frac{1}{F\eta}
\Big(
X_k^{-1}
-(1-\eta)X_k^{-1}\Gamma_k
T_{k+1}(\eta)^{-1}
\Gamma_k^\top X_k^{-1}
\Big).
\end{aligned}
\label{eq:prefix-pivot-inverse}
\end{equation}
Taking the Schur complement of the $(2,2)$ block
$D_k^{\mathrm r}$ in
(\ref{eq:intermediate-reduced-block}), using
(\ref{eq:prefix-pivot-inverse}) and
$\Gamma_{k+1}=R_k^\top X_k^{-1}\Gamma_k$, gives
\begin{equation}
\begin{aligned}
&\begin{bmatrix}
A_{k+1} & C_{k+1}\\
C_{k+1}^\top & D_{k+1}^{\mathrm r}
\end{bmatrix}\\
=&\begin{bmatrix}
    A_k & 0\\
0 &
F\eta\left(
\Lambda_k+W_{k+1}^\top D_{\boldsymbol\alpha_{k+1}}
\Lambda_{k+1}D_{\boldsymbol\beta_{k+1}}W_{k+1}
\right)
\end{bmatrix}\\
&-
\begin{bmatrix}
C_k\\
-F\eta R_k^\top
\end{bmatrix}
(D_k^{\mathrm r})^{-1}
\begin{bmatrix}
C_k^\top & -F\eta R_k
\end{bmatrix}
\end{aligned}
\label{eq:recursive-schur-identity}
\end{equation}
Thus, the same reduced structure is preserved after each Schur-complement step.

After eliminating the first $N-3$ network blocks,
(\ref{eq:expanded-residual-reverse-schur}) becomes
{
\begin{equation}
\begin{bmatrix}
A_{N-2} & C_{N-2} & 0 & FBW_N\\
C_{N-2}^\top & D_{N-2}^{\mathrm r}
& -F\eta R_{N-2} & 0\\
0 & -F\eta R_{N-2}^\top & D_{N-1} & -J_{N-1}\\
FW_N^\top B^\top & 0 & -J_{N-1}^\top
& \widehat\Lambda_{N-1}
\end{bmatrix}
\succeq0.
\label{eq:final-prefix-reduction}
\end{equation}
}
Taking the Schur complement of the $(2,2)$ block
$D_{N-2}^{\mathrm r}$ gives
{
\begin{equation*}
\begin{bmatrix}
P_{N-1}(\eta) & G_{N-1}(\eta) & FBW_N\\
G_{N-1}(\eta)^\top & H_{N-1}(\eta) & -J_{N-1}\\
FW_N^\top B^\top & -J_{N-1}^\top
& \widehat\Lambda_{N-1}
\end{bmatrix}
\succeq0.
\end{equation*}
}
Indeed, the three modified blocks are
\begin{equation*}
\begin{aligned}
&A_{N-2}
-C_{N-2}(D_{N-2}^{\mathrm r})^{-1}C_{N-2}^\top
=
P_{N-1}(\eta),
\\
&C_{N-2}(D_{N-2}^{\mathrm r})^{-1}
(F\eta R_{N-2})
=
G_{N-1}(\eta),
\\
&D_{N-1}
-(F\eta R_{N-2}^\top)
(D_{N-2}^{\mathrm r})^{-1}
(F\eta R_{N-2})
=
H_{N-1}(\eta),
\end{aligned}
\end{equation*}
where the identities follow from
(\ref{eq:prefix-pivot-inverse}),
$$\Gamma_{N-1}=R_{N-2}^\top X_{N-2}^{-1}\Gamma_{N-2},$$ and
$$M_{N-2}=\Lambda_{N-2}
-R_{N-2}^\top X_{N-2}^{-1}R_{N-2}.$$
This proves the equivalence between
(\ref{eq:complete-residual-certificate}) and
(\ref{eq:residual-terminal-certificate-app}) for $\eta>0$.

For $\eta=0$, the first $N-2$ hidden-layer quadratic terms in
(\ref{eq:complete-residual-certificate}) vanish. After removing the
corresponding zero blocks, the reverse Schur-complement condition is
{
\scriptsize
\begin{equation*}
\begin{bmatrix}
I & FA & 0 & FBW_N\\
FA^\top & FI & 0 & 0\\
0 & 0
&
W_{N-1}^\top D_{\boldsymbol\alpha_{N-1}}
\widehat\Lambda_{N-1}
D_{\boldsymbol\beta_{N-1}}W_{N-1}
&
-J_{N-1}
\\
FW_N^\top B^\top & 0 & -J_{N-1}^\top
& \widehat\Lambda_{N-1}
\end{bmatrix}
\succeq0.
\end{equation*}
}
Taking the Schur complement of the $(2,2)$ block $FI$ gives
{\small\begin{equation*}
\begin{bmatrix}
I-FAA^\top & 0 & FBW_N\\
0
&
W_{N-1}^\top D_{\boldsymbol\alpha_{N-1}}
\widehat\Lambda_{N-1}
D_{\boldsymbol\beta_{N-1}}W_{N-1}
&
-J_{N-1}
\\
FW_N^\top B^\top & -J_{N-1}^\top
& \widehat\Lambda_{N-1}
\end{bmatrix}
\succeq0.
\end{equation*}}
Since $T_{N-1}(0)=\Omega_{N-1}\succ0$,
$T_{N-1}^{-1}(0)\Omega_{N-1}=I$. Hence, the matrix above is exactly
(\ref{eq:residual-terminal-certificate-app}) evaluated at $\eta=0$.

Now consider $N=2$. Define
\begin{equation*}
\mathcal D_2
\triangleq
\begin{bmatrix}
H_1 & -J_1\\
-J_1^\top & \widehat\Lambda_1
\end{bmatrix},
\quad
\mathcal E_2
\triangleq
\begin{bmatrix}
A & BW_2
\end{bmatrix}.
\end{equation*}
The complete heterogeneous-slope condition can be written compactly as
\begin{equation}
\mathcal K_2
\triangleq
\frac{1}{F}\mathcal D_2
-
F\mathcal E_2^\top\mathcal E_2
\succeq0.
\label{eq:complete-two-layer-certificate}
\end{equation}
Indeed, its $(1,1)$, $(1,2)$, and $(2,2)$ blocks are
\begin{equation*}
\begin{aligned}
(\mathcal K_2)_{11}
&=
M_0+\frac{1}{F}W_1^\top D_{\boldsymbol\alpha_1}
\widehat\Lambda_1D_{\boldsymbol\beta_1}W_1
-FA^\top A,
\\
(\mathcal K_2)_{12}
&=
-\frac{1}{F}J_1-FA^\top BW_2,
\\
(\mathcal K_2)_{22}
&=
\frac{1}{F}\widehat\Lambda_1
-FW_2^\top B^\top BW_2.
\end{aligned}
\end{equation*}
Since $F>0$, the Schur complement gives
\begin{equation*}
\begin{aligned}
\mathcal K_2\succeq0
&\Longleftrightarrow
\mathcal D_2-F^2\mathcal E_2^\top\mathcal E_2\succeq0
\\
&\Longleftrightarrow
\begin{bmatrix}
I & F\mathcal E_2\\
F\mathcal E_2^\top & \mathcal D_2
\end{bmatrix}
\succeq0.
\end{aligned}
\end{equation*}
Expanding the last matrix yields
{
\small
\begin{equation*}
\begin{bmatrix}
I & FA & FBW_2\\
FA^\top & H_1 & -J_1\\
FW_2^\top B^\top & -J_1^\top & \widehat\Lambda_1
\end{bmatrix}
\succeq0,
\end{equation*}
}
which is exactly
(\ref{eq:direct-two-layer-terminal-certificate-app}).

Let
$\xi=[(\Delta z^{(0)})^\top\
(\Delta z^{(1)})^\top]^\top$.
Left and right multiplying
(\ref{eq:complete-two-layer-certificate}) by $\xi^\top$ and $\xi$
gives
\begin{equation*}
\begin{aligned}
0\leq{}&
\|\Delta z^{(0)}\|_2^2
+\frac{1}{F}\xi^\top
\mathcal Y_1(\widehat\Lambda_1)\xi
-
F\left\|
A\Delta z^{(0)}+BW_2\Delta z^{(1)}
\right\|_2^2.
\end{aligned}
\end{equation*}
By Assumption~1,
$\xi^\top\mathcal Y_1(\widehat\Lambda_1)\xi\leq0$. Therefore,
\begin{equation*}
\|g(z_1)-g(z_2)\|_2
\leq
\frac{1}{\sqrt F}\|z_1-z_2\|_2.
\end{equation*}
Therefore, the condition
\eqref{eq:direct-two-layer-terminal-certificate-app},
with $H_1$ and $J_1$ defined in
\eqref{eq:proof-HJ-def}, certifies
$L_{\mathcal Z}=1/\sqrt F$.
\hfill$\square$

\textbf{Single SDP for the terminal problem.}
For $N\geq3$, let $\tau=\eta F$, $\Omega=\Omega_{N-1}$, and
$\Gamma=\Gamma_{N-1}$. Keeping the input block of the proof above gives
\begin{equation}
\Psi_{N-1}
\triangleq
\begin{bmatrix}
I & FA & 0 & FBW_N\\
FA^\top & E_{00} & E_{01} & 0\\
0 & E_{01}^\top & E_{11} & -J_{N-1}\\
FW_N^\top B^\top & 0 & -J_{N-1}^\top & \widehat\Lambda_{N-1}
\end{bmatrix}
\succeq0,
\label{eq:terminal-affine-sdp}
\end{equation}
where $E_{00}=(F-\tau)I+\tau\Omega^{-1}$,
$E_{01}=-\tau\Omega^{-1}\Gamma^\top$, and
$E_{11}=\tau(M_{N-2}+\Gamma\Omega^{-1}\Gamma^\top)
+W_{N-1}^\top D_{\boldsymbol\alpha_{N-1}}\widehat\Lambda_{N-1}
D_{\boldsymbol\beta_{N-1}}W_{N-1}$. This is the affine form (17) used in
Algorithm~1 of the main paper. Since $\Gamma_1=I$ and $X_1\succ0$,
$\Omega\succ0$. The second diagonal block is
\begin{equation*}
E_{00}=(F-\tau)I+\tau\Omega^{-1}=F\Omega^{-1}T_{N-1}(\eta),
\end{equation*}
so $E_{00}\succ0$ if and only if $T_{N-1}(\eta)\succ0$, and
$E_{00}^{-1}=\frac{1}{F}\Omega T_{N-1}(\eta)^{-1}$, where $\Omega$ and
$T_{N-1}(\eta)$ commute. Taking the Schur complement of $E_{00}$ gives
\begin{equation*}
\begin{aligned}
I-F^2AE_{00}^{-1}A^\top
&=P_{N-1}(\eta),\\
-FAE_{00}^{-1}E_{01}
&=\tau AT_{N-1}(\eta)^{-1}\Gamma^\top=G_{N-1}(\eta),\\
E_{11}-E_{01}^\top E_{00}^{-1}E_{01}
&=H_{N-1}(\eta),
\end{aligned}
\end{equation*}
where the last identity uses
$\Omega^{-1}-\eta\Omega^{-1}T_{N-1}(\eta)^{-1}
=(1-\eta)T_{N-1}(\eta)^{-1}$. The blocks $FBW_N$, $-J_{N-1}$, and
$\widehat\Lambda_{N-1}$ are unchanged. Hence, for $F>0$ and
$T_{N-1}(\eta)\succ0$, (\ref{eq:terminal-affine-sdp}) is equivalent to
(\ref{eq:residual-terminal-certificate-app}), while (\ref{eq:terminal-affine-sdp}) is affine in
$(F,\tau,\widehat\Lambda_{N-1})$. The implementation solves this single
SDP and recovers $\eta=\tau/F$.

\textbf{Proposition 1.}
Suppose that
$\alpha_{N-1,j}\beta_{N-1,j}\geq0$ for all
$j\in\mathbb Z_{d_{N-1}}$. Adjust the terminal slope bounds according to
(\ref{eq:cf-relaxed-slopes}) and compute
$\overline\Lambda_{N-1}
=\overline\lambda_{N-1}I$
using Proposition A1. \\
Let
$(\overline X_{N-1},
\overline R_{N-1},
\overline M_{N-1})$
be given by (7) using the adjusted slopes and multiplier.\\
For $N\geq3$, define
$\overline\Gamma_N\triangleq
\overline R_{N-1}^\top
\overline X_{N-1}^{-1}\Gamma_{N-1}$,
$\overline\Omega_N\triangleq
\Omega_{N-1}
+\Gamma_{N-1}^\top
\overline X_{N-1}^{-1}\Gamma_{N-1}$, and
$Y_{N-1}\triangleq
BW_N+A\overline\Gamma_N^\top$.
For $N=2$, define
$Y_1\triangleq
BW_2+A\overline X_1^{-1}\overline R_1$.\\
Let
\begin{equation}
Q
\triangleq
\begin{cases}
A\overline\Omega_NA^\top
+Y_{N-1}\overline M_{N-1}^{-1}Y_{N-1}^\top,
&
N\geq3,\\
A\overline X_1^{-1}A^\top
+Y_1\overline M_1^{-1}Y_1^\top,
&
N=2.
\end{cases}
\label{eq:terminal-cf-gain-app}
\end{equation}
Then
$F=1/\sigma_{\max}(Q)$ and
$L_{\mathcal Z}=\sqrt{\sigma_{\max}(Q)}$
give the closed-form solution and certified Lipschitz estimate.

\textbf{Proof.}
The adjusted terminal slope intervals contain the original intervals and
therefore remain valid. Proposition~A1 further guarantees
$\overline X_{N-1}\succ0$ and
$\overline M_{N-1}\succ0$.

First consider $N\geq3$. Set $\eta=1$ and
$\widehat\Lambda_{N-1}=F\overline\Lambda_{N-1}$ in
(\ref{eq:residual-terminal-certificate-app}), using the adjusted terminal
slopes. Since $T_{N-1}(1)=I$, the definitions in Theorem~1 give
\begin{equation*}
\begin{aligned}
P_{N-1}(1)
&=I-FA\Omega_{N-1}A^\top,\\
G_{N-1}(1)
&=FA\Gamma_{N-1}^\top,\\
H_{N-1}(1)
&=F\overline X_{N-1},\\
J_{N-1}
&=F\overline R_{N-1}.
\end{aligned}
\end{equation*}
Accordingly, the terminal condition becomes
{
\begin{equation}
\begin{bmatrix}
I-FA\Omega_{N-1}A^\top
&
FA\Gamma_{N-1}^\top
&
FBW_N
\\
F\Gamma_{N-1}A^\top
&
F\overline X_{N-1}
&
-F\overline R_{N-1}
\\
FW_N^\top B^\top
&
-F\overline R_{N-1}^\top
&
F\overline\Lambda_{N-1}
\end{bmatrix}
\succeq0.
\label{eq:cf-terminal-expanded}
\end{equation}
}
Taking the Schur complement of
$F\overline X_{N-1}\succ0$ in
(\ref{eq:cf-terminal-expanded}) gives
\begin{equation*}
\begin{bmatrix}
I-FA\overline\Omega_NA^\top
&
FY_{N-1}
\\
FY_{N-1}^\top
&
F\overline M_{N-1}
\end{bmatrix}
\succeq0,
\end{equation*}
where
\begin{equation*}
\begin{aligned}
\overline\Omega_N
&=
\Omega_{N-1}
+\Gamma_{N-1}^\top
\overline X_{N-1}^{-1}
\Gamma_{N-1},\\
Y_{N-1}
&=
BW_N
+A\Gamma_{N-1}^\top
\overline X_{N-1}^{-1}
\overline R_{N-1}
=
BW_N+A\overline\Gamma_N^\top,\\
\overline M_{N-1}
&=
\overline\Lambda_{N-1}
-\overline R_{N-1}^\top
\overline X_{N-1}^{-1}
\overline R_{N-1}.
\end{aligned}
\end{equation*}
Since $F\overline M_{N-1}\succ0$, we take the Schur complement with respect to the
lower-right block to obtain the equivalent condition
\begin{equation}
\begin{aligned}
0
&\preceq
I-FA\overline\Omega_NA^\top
-(FY_{N-1})
(F\overline M_{N-1})^{-1}
(FY_{N-1}^\top)
\\
&=
I-F\left(
A\overline\Omega_NA^\top
+
Y_{N-1}\overline M_{N-1}^{-1}Y_{N-1}^\top
\right)
\\
&=
I-FQ,
\end{aligned}
\label{eq:cf-terminal-spectral}
\end{equation}
where the last equality follows from
(\ref{eq:terminal-cf-gain-app}).

For $N=2$, set
$\widehat\Lambda_1=F\overline\Lambda_1$ in
(\ref{eq:direct-two-layer-terminal-certificate-app}). Then
$H_1=F\overline X_1$ and $J_1=F\overline R_1$, so the condition becomes
\begin{equation*}
\begin{bmatrix}
I & FA & FBW_2\\
FA^\top & F\overline X_1 & -F\overline R_1\\
FW_2^\top B^\top & -F\overline R_1^\top
& F\overline\Lambda_1
\end{bmatrix}
\succeq0.
\end{equation*}
Taking the Schur complement of
$F\overline X_1\succ0$ gives
\begin{equation*}
\begin{bmatrix}
I-FA\overline X_1^{-1}A^\top
&
FY_1
\\
FY_1^\top
&
F\overline M_1
\end{bmatrix}
\succeq0,
\end{equation*}
where
\begin{equation*}
Y_1=BW_2+A\overline X_1^{-1}\overline R_1,
\qquad
\overline M_1
=
\overline\Lambda_1
-\overline R_1^\top\overline X_1^{-1}\overline R_1.
\end{equation*}
Then taking the Schur complement of
$F\overline M_1\succ0$ again yields
\begin{equation*}
0
\preceq
I-F\left(
A\overline X_1^{-1}A^\top
+
Y_1\overline M_1^{-1}Y_1^\top
\right)
=
I-FQ.
\end{equation*}

Thus, in both cases, the terminal condition is equivalent to
$I-FQ\succeq0$. Since $Q\succeq0$, this holds if and only if
\begin{equation*}
F\leq\frac{1}{\sigma_{\max}(Q)}.
\end{equation*}
Therefore, the largest feasible value is
$F=1/\sigma_{\max}(Q)$, and Theorem~1 gives the certified estimate
\begin{equation*}
L_{\mathcal Z}
=
\frac{1}{\sqrt F}
=
\sqrt{\sigma_{\max}(Q)}.
\end{equation*}
\hfill$\square$

\textbf{Proposition A3.}
Consider consecutive activated layers $i=p,\ldots,q$, where
$1\leq p\leq q\leq N-1$, whose refined slope bounds satisfy
$\boldsymbol\alpha_i=\boldsymbol\beta_i=\boldsymbol s_i$. Define
\begin{equation*}
\overline W_i\triangleq D_{\boldsymbol s_i}W_i,\quad
\overline b_i\triangleq
z_c^{(i)}-\overline W_i z_c^{(i-1)}.
\end{equation*}
Then
$z^{(i)}=\overline W_i z^{(i-1)}+\overline b_i$
over the certified region. Define
\begin{equation*}
\begin{aligned}
\widetilde W_{p:p}&\triangleq\overline W_p,
&
\widetilde b_{p:p}&\triangleq\overline b_p,\\
\widetilde W_{p:i}&\triangleq
\overline W_i\widetilde W_{p:i-1},
&
\widetilde b_{p:i}&\triangleq
\overline W_i\widetilde b_{p:i-1}+\overline b_i
\end{aligned}
\end{equation*}
for $i=p+1,\ldots,q$. Hence,
$z^{(q)}=\widetilde W_{p:q}z^{(p-1)}+\widetilde b_{p:q}$.
If $q\leq N-1$, these layers can be skipped by setting
\begin{equation*}
\widehat W_{q+1}\triangleq
W_{q+1}\widetilde W_{p:q},\quad
\widehat b_{q+1}\triangleq
W_{q+1}\widetilde b_{p:q}+b_{q+1}.
\end{equation*}
This reduction preserves the ResNN mapping over $\mathcal Z$.

\textbf{Proof.}
Since
$\boldsymbol\alpha_i=\boldsymbol\beta_i=\boldsymbol s_i$, the
activation has the exact slope $\boldsymbol s_i$ over the certified
preactivation region. Therefore, for every $z^{(i-1)}$ induced by an
input in $\mathcal Z$,
\begin{equation*}
\begin{aligned}
z^{(i)}-z_c^{(i)}
&=
D_{\boldsymbol s_i}
\left(v^{(i)}-v_c^{(i)}\right)\\
&=
D_{\boldsymbol s_i}W_i
\left(z^{(i-1)}-z_c^{(i-1)}\right).
\end{aligned}
\end{equation*}
Using
$\overline W_i=D_{\boldsymbol s_i}W_i$ and the definition of
$\overline b_i$ gives
\begin{equation*}
\begin{aligned}
z^{(i)}
&=
z_c^{(i)}
+\overline W_i
\left(z^{(i-1)}-z_c^{(i-1)}\right)\\
&=
\overline W_i z^{(i-1)}+\overline b_i.
\end{aligned}
\end{equation*}

We next show recursively that
\begin{equation*}
z^{(i)}
=
\widetilde W_{p:i}z^{(p-1)}
+
\widetilde b_{p:i},
\quad
i=p,\ldots,q.
\end{equation*}
The claim holds for $i=p$ by definition. Suppose that it holds for
$i-1$. Then
\begin{equation*}
\begin{aligned}
z^{(i)}
&=
\overline W_i z^{(i-1)}+\overline b_i\\
&=
\overline W_i
\left(
\widetilde W_{p:i-1}z^{(p-1)}
+
\widetilde b_{p:i-1}
\right)
+\overline b_i\\
&=
\widetilde W_{p:i}z^{(p-1)}
+
\widetilde b_{p:i},
\end{aligned}
\end{equation*}
where the last equality follows from the stated recursion by reduction. Hence,
\begin{equation*}
z^{(q)}
=
\widetilde W_{p:q}z^{(p-1)}
+
\widetilde b_{p:q}.
\end{equation*}

If $q\leq N-1$, the preactivation of the following layer satisfies
\begin{equation*}
\begin{aligned}
v^{(q+1)}
&=
W_{q+1}z^{(q)}+b_{q+1}\\
&=
W_{q+1}
\left(
\widetilde W_{p:q}z^{(p-1)}
+
\widetilde b_{p:q}
\right)
+b_{q+1}\\
&=
\widehat W_{q+1}z^{(p-1)}
+
\widehat b_{q+1}.
\end{aligned}
\end{equation*}
Thus, replacing layers $p,\ldots,q$ and the following affine map by
$(\widehat W_{q+1},\widehat b_{q+1})$ leaves
$v^{(q+1)}$ unchanged for every input in $\mathcal Z$. Consequently,
all subsequent layer outputs, the nonlinear branch output, and the
ResNN mapping remain unchanged over $\mathcal Z$.
\hfill$\square$

\subsection{Well-Posedness, Feasibility, Validity, and Enhanced-Tightness Guarantee}
\label{sec:stagewise-guarantees}

In this section, we establish the well-posedness and feasibility of the
proposed method, the validity of the resulting Lipschitz estimate, and
the enhanced-tightness guarantee for the residual-aware terminal
optimization. To highlight the benefit of jointly
handling the skip and nonlinear branches, we first show that the
residual-aware optimization recovers the corresponding
triangle-inequality estimate as a feasible point and can therefore only
improve upon it.

\textbf{Theorem 2.}
Let $L_{\mathrm{nl}}>0$ be a certified local Lipschitz estimate for the
nonlinear branch
\begin{equation*}
h(z)=BW_Nz^{(N-1)}+Bb_N
\end{equation*}
obtained using the same hidden-stage multipliers
$\{\Lambda_i\}_{i=1}^{N-2}$ as
Algorithm 1 and a terminal multiplier
$\Lambda_{N-1}^{\mathrm{nl}}\in\mathbb D_+$. For the \texttt{Fast}
variant, suppose that
$\Lambda_{N-1}^{\mathrm{nl}}
=\lambda_{N-1}^{\mathrm{nl}}I$ with
$\lambda_{N-1}^{\mathrm{nl}}>0$. Define
\begin{equation*}
a\triangleq\sigma_{\max}(A),\quad
L_{\mathrm{tri}}\triangleq a+L_{\mathrm{nl}},
\end{equation*}
and let $L_{\mathcal Z}^\star$ be the estimate obtained by maximizing
$F$ in the corresponding residual-aware terminal problem. Then
\begin{equation}
L_{\mathcal Z}^\star\leq L_{\mathrm{tri}}.
\label{eq:enhanced-tightness-guarantee}
\end{equation}

\textbf{Proof.}
Set
\begin{equation*}
F_{\mathrm{nl}}\triangleq\frac{1}{L_{\mathrm{nl}}^2},\quad
F_{\mathrm{tri}}\triangleq\frac{1}{(a+L_{\mathrm{nl}})^2},\quad
\eta_{\mathrm{tri}}\triangleq
\frac{L_{\mathrm{nl}}}{a+L_{\mathrm{nl}}},
\end{equation*}
and
\begin{equation*}
\widehat\Lambda_{N-1}^{\mathrm{tri}}
\triangleq
F_{\mathrm{tri}}\eta_{\mathrm{tri}}
\Lambda_{N-1}^{\mathrm{nl}}.
\end{equation*}

First consider $N\geq3$. Let $\mathcal K_N^{\mathrm{nl}}$ denote the
matrix $\mathcal K_N$ in
(\ref{eq:complete-residual-certificate}) evaluated at
\begin{equation*}
A=0,\quad
\eta=1,\quad
F=F_{\mathrm{nl}},\quad
\widehat\Lambda_{N-1}
=
F_{\mathrm{nl}}\Lambda_{N-1}^{\mathrm{nl}},
\end{equation*}
so that $\mathcal K_N^{\mathrm{nl}}\succeq0$. Let
$\mathcal K_N^{\mathrm{tri}}$ denote the same matrix evaluated at
\begin{equation*}
F=F_{\mathrm{tri}},\quad
\eta=\eta_{\mathrm{tri}},\quad
\widehat\Lambda_{N-1}
=
\widehat\Lambda_{N-1}^{\mathrm{tri}}.
\end{equation*}
Define
\begin{equation*}
\mathcal E_0
\triangleq
\begin{bmatrix}
I&0&\cdots&0
\end{bmatrix},\quad
\mathcal E_h
\triangleq
\begin{bmatrix}
0&\cdots&0&BW_N
\end{bmatrix},
\end{equation*}
and
\begin{equation*}
\mathcal E_g
\triangleq
\begin{bmatrix}
A&0&\cdots&0&BW_N
\end{bmatrix}.
\end{equation*}
Direct comparison of the corresponding matrix blocks gives
\begin{equation}
\mathcal K_N^{\mathrm{tri}}
=
\eta_{\mathrm{tri}}\mathcal K_N^{\mathrm{nl}}
+
\mathcal D_N,
\label{eq:triangle-certificate-decomposition}
\end{equation}
where
\begin{equation*}
\mathcal D_N
\triangleq
(1-\eta_{\mathrm{tri}})
\mathcal E_0^\top\mathcal E_0
+
\eta_{\mathrm{tri}}F_{\mathrm{nl}}
\mathcal E_h^\top\mathcal E_h
-
F_{\mathrm{tri}}
\mathcal E_g^\top\mathcal E_g.
\end{equation*}

For arbitrary vectors $x_i\in\mathbb R^{d_i}$,
$i=0,\ldots,N-1$, define
\begin{equation*}
\xi
\triangleq
\begin{bmatrix}
x_0^\top & \cdots & x_{N-1}^\top
\end{bmatrix}^{\!\top}.
\end{equation*}
Then $\mathcal E_0\xi=x_0$,
$\mathcal E_h\xi=BW_Nx_{N-1}$, and
$\mathcal E_g\xi=Ax_0+BW_Nx_{N-1}$.
Set $x=x_0$ and $u=BW_Nx_{N-1}$. Since
$\|Ax\|_2\leq a\|x\|_2$, the weighted Cauchy-Schwarz inequality gives
\begin{equation*}
\begin{aligned}
F_{\mathrm{tri}}\|Ax+u\|_2^2
&\leq
\frac{(a\|x\|_2+\|u\|_2)^2}
{(a+L_{\mathrm{nl}})^2}\\
&\leq
\frac{a}{a+L_{\mathrm{nl}}}\|x\|_2^2
+
\frac{1}{L_{\mathrm{nl}}(a+L_{\mathrm{nl}})}
\|u\|_2^2\\
&=
(1-\eta_{\mathrm{tri}})\|x\|_2^2
+
\eta_{\mathrm{tri}}F_{\mathrm{nl}}\|u\|_2^2.
\end{aligned}
\end{equation*}
Thus, $\xi^\top\mathcal D_N\xi\geq0$ for every $\xi$, and hence
$\mathcal D_N\succeq0$. Equation
(\ref{eq:triangle-certificate-decomposition}) then gives
$\mathcal K_N^{\mathrm{tri}}\succeq0$. Moreover,
$\eta_{\mathrm{tri}}>0$ implies
$T_{N-1}(\eta_{\mathrm{tri}})\succ0$. The reduction established in the
proof of Theorem~1 therefore shows that
$(F_{\mathrm{tri}},\eta_{\mathrm{tri}},
\widehat\Lambda_{N-1}^{\mathrm{tri}})$ is feasible for
(\ref{eq:residual-terminal-certificate-app}).

For $N=2$, let $\mathcal K_2^{\mathrm{nl}}$ denote the matrix in
(\ref{eq:complete-two-layer-certificate}) evaluated at
\begin{equation*}
A=0,\quad
F=F_{\mathrm{nl}},\quad
\widehat\Lambda_1
=
F_{\mathrm{nl}}\Lambda_1^{\mathrm{nl}},
\end{equation*}
and let $\mathcal K_2^{\mathrm{tri}}$ denote the same matrix evaluated
at
\begin{equation*}
F=F_{\mathrm{tri}},\quad
\widehat\Lambda_1
=
F_{\mathrm{tri}}\eta_{\mathrm{tri}}
\Lambda_1^{\mathrm{nl}}.
\end{equation*}
With
\begin{equation*}
\mathcal E_0=\begin{bmatrix}I&0\end{bmatrix},\quad
\mathcal E_h=\begin{bmatrix}0&BW_2\end{bmatrix},\quad
\mathcal E_g=\begin{bmatrix}A&BW_2\end{bmatrix},
\end{equation*}
direct comparison of the matrix blocks gives
\begin{equation*}
\mathcal K_2^{\mathrm{tri}}
=
\eta_{\mathrm{tri}}\mathcal K_2^{\mathrm{nl}}
+
(1-\eta_{\mathrm{tri}})
\mathcal E_0^\top\mathcal E_0
+
\eta_{\mathrm{tri}}F_{\mathrm{nl}}
\mathcal E_h^\top\mathcal E_h
-
F_{\mathrm{tri}}
\mathcal E_g^\top\mathcal E_g.
\end{equation*}
The same weighted inequality shows that the last three terms form a
positive semidefinite matrix. Hence,
$\mathcal K_2^{\mathrm{tri}}\succeq0$, and the reduction in the proof of
Theorem~1 shows that
$(F_{\mathrm{tri}},
F_{\mathrm{tri}}\eta_{\mathrm{tri}}\Lambda_1^{\mathrm{nl}})$ is
feasible for
(\ref{eq:direct-two-layer-terminal-certificate-app}).

Therefore, in both cases,
\begin{equation*}
F^\star
\geq
F_{\mathrm{tri}}
=
\frac{1}{L_{\mathrm{tri}}^2},
\end{equation*}
which gives
\begin{equation*}
L_{\mathcal Z}^\star
=
\frac{1}{\sqrt{F^\star}}
\leq
L_{\mathrm{tri}}.
\end{equation*}
\hfill$\square$

\textbf{Proposition 2.}
For every applicable variant, the hidden-layer recursion in
Algorithm 1 is well-defined and
produces $X_i\succ0$ and $M_i\succ0$ for all
$i\in\mathbb Z_{N-2}$.

\textbf{Proof.}
Starting from $M_0=I\succ0$, the stagewise feasibility result for the
heterogeneous-slope recursion established in
\cite{xu2026eclipsegenlocal} applies recursively to the hidden
\texttt{Acc} and \texttt{Fast} problems. At each stage, the matrix in
(10), or its reduced scalar variant in
(\ref{eq:fast-stage-problem-supp}), is positive definite. Its $(1,1)$ block matrix
therefore gives $X_i\succ0$, and the Schur complement of the $(1,1)$
block gives
\begin{equation*}
M_i-c_iW_{i+1}^\top W_{i+1}\succ0.
\end{equation*}
Since $c_i>0$, it follows that $M_i\succ0$. Thus, all inverses required
by the subsequent slope-refinement and recursion steps are well
defined. For \texttt{CF}, Proposition~A1 directly gives
$X_i\succ0$ and $M_i\succ0$ whenever its slope condition holds.
For fixed-slope layers satisfying
$\boldsymbol{\alpha}_i=\boldsymbol{\beta}_i$, the corresponding
affine activation layers are merged exactly according to Proposition A3.
\hfill$\square$

\textbf{Theorem 3.}
For every applicable variant,
Algorithm 1 is well-posed and returns
a certified local $\ell_2$-Lipschitz upper bound
$L_{\mathcal Z}$ over $\mathcal Z$.

\textbf{Proof.}
By
Proposition 2,
the hidden-layer recursion is well defined and
produces $X_i\succ0$ and $M_i\succ0$ at every hidden stage. In
particular, the feasibility argument for the \texttt{Acc} and
\texttt{Fast} stages follows from Theorem 7 of
\cite{xu2026eclipsegenlocal}, while Proposition A1 gives the
corresponding conclusion for \texttt{CF}. Given $M_{i-1}\succ0$,
Proposition A2 provides valid preactivation intervals and refined slope
bounds at layer $i$. Theorems 8 and 9 of
\cite{xu2026eclipsegenlocal} then establish recursively that these
intervals and slope bounds remain valid and that the same compositional
construction applied to the nonlinear branch yields a certified
estimate $L_{\mathrm{nl}}$ together with a valid terminal multiplier.

It remains to establish the feasibility of the residual-aware terminal
stage and the validity of the resulting ResNN estimate. For
\texttt{Acc} and \texttt{Fast},
Theorem 2
constructs a feasible
terminal point with $F=F_{\mathrm{tri}}>0$. Hence, the corresponding
terminal optimization is feasible and returns a positive value
$F^\star$. By Theorem 1, every feasible terminal solution satisfies
\begin{equation*}
\|g(z_1)-g(z_2)\|_2
\leq
\frac{1}{\sqrt{F^\star}}
\|z_1-z_2\|_2
\end{equation*}
for all $z_1,z_2\in\mathcal Z$. Therefore,
$L_{\mathcal Z}=1/\sqrt{F^\star}$ is a certified local
$\ell_2$-Lipschitz upper bound. For \texttt{CF}, Proposition 1 directly
establishes the validity of its closed-form terminal estimate.
Fixed-slope layers are merged according to Proposition A3 without
changing the ResNN mapping over $\mathcal Z$. Consequently, Algorithm 1
is well-posed and returns a certified local $\ell_2$-Lipschitz estimate for every applicable variant.
\hfill$\square$

\subsection{Extension to Multiple Residual Blocks}
\label{sec:multi-block}
Multiple residual blocks can already be handled through direct
composition. A natural extension is to end each block with a matrix
certificate on its output instead of the scalar $F$ and pass it to the
next block, fitted to that block's first layer as in ECLipsE's
layer-by-layer forward passing. For example, block $1$ can keep a matrix
certificate $\mathcal M^{(1)}$ on its output and pass it to block $2$ by
maximizing $c$ subject to $\mathcal M^{(1)}\succeq cW_1^{(2)\top}W_1^{(2)}$.
This carries the whole block's certificate forward rather than a single
constant as in multiplying per-block bounds, and we leave it to future
work.

\subsection{Background Results from ECLipsE-Gen-Local}
\label{sec:egl-background}
For a fully traceable certificate chain, we restate here, in the notation
of \cite{xu2026eclipsegenlocal}, the results used in the proofs above,
namely Proposition~4 and Theorems~2 and 6--9, together with their proofs.
Numbers with the prefix E refer to the equations, results, and
Algorithm~1 of \cite{xu2026eclipsegenlocal}.

\textbf{Theorem E2} (Theorem 2 of \cite{xu2026eclipsegenlocal}, Heterogeneous Slope Bounds)\textbf{.}
For the FNN (E1) satisfying Assumption E1, we denote the lower and upper slope bounds for the activation functions on the $l^{th}$ neuron in the $i^{th}$ layer to be $\alpha^i_{l}$ and  $\beta^i_{l}$, respectively, with $l\in\mathbb{Z}_{d_i}$, $i\in \mathbb{Z}_N$. Let $\boldsymbol{\alpha}^i=\left[\alpha^i_1,\alpha^i_2, \cdots,\alpha^i_{d_i}\right]^T$ and $\boldsymbol{\beta}^i=\left[\beta^i_1,\beta^i_2, \cdots,\beta^i_{d_i}\right]^T$, $i\in \mathbb{Z}_{N-1}$.
  If there exists $F>0$ and non-negative diagonal matrices $\Lambda_i \in\mathbb{D}_{+}$, $i\in \mathbb{Z}_{N-1}$  such that
\begin{equation}\label{egl:ineq:LipSDPneurongeneralheterogeneousslopebounds}
    \begin{bmatrix}
        \mathcal{P}_1 & \mathcal{R}_2 & \cdots & 0 \\
        \mathcal{R}_2^T & \mathcal{P}_2 & \ddots & \vdots \\
        \vdots & \ddots & \ddots & \mathcal{R}_N \\
        0 & \cdots & \mathcal{R}_N^T & \mathcal{P}_N
    \end{bmatrix} > 0,
\end{equation}
where, for $i = 1, \ldots, N$,
{\small
\begin{equation} \label{egl:eqn:LipSDPneurongeneralheterogeneousslopebounds}
\begin{aligned}
\mathcal{P}_1 &= I + W_1^T D_{\boldsymbol{\alpha}^1} \Lambda_1 D_{\boldsymbol{\beta}^1} W_1,\\
\mathcal{P}_i &= \Lambda_{i-1} + W_{i}^T D_{\boldsymbol{\alpha}^{i}} \Lambda_{i} D_{\boldsymbol{\beta}^{i}} W_{i}, \quad 2 \leq i < N,\\
\mathcal{P}_N &= \Lambda_{N-1} - F W_{N}^T W_{N},\\
\mathcal{R}_i & = -\frac{1}{2} W_{i-1}^T (D_{\boldsymbol{\alpha}^{i-1}} + D_{\boldsymbol{\beta}^{i-1}}) \Lambda_{i-1}, \quad i=2, \ldots, N,
\end{aligned}
\end{equation}
}then
\[
\left\|z_2^{(l)}-z_1^{(l)}\right\|_2\leq \sqrt{1/F}\left\|z_2^{(0)}-z_1^{(0)}\right\|_2.
\]
This serves as a sufficient condition for the Lipschitz constant $\textbf{L}$ to be upper bounded by $\sqrt{1/F}$.

\textbf{Proof.}
Let $z_1^{(i)}$, $z_2^{(i)}$ be the outputs of layer $\textit{L}_i$ for two arbitrary inputs, and define $\Delta z^{(i)} = z_1^{(i)} - z_2^{(i)}$, $\Delta v^{(i)} = v_1^{(i)} - v_2^{(i)}$ for all $i \in \{0\}\cup\mathbb{Z}_N$. Consider the stacked vector $\Delta \mathbf{z} = [\Delta z^{(0)^T}, \ldots, \Delta z^{(N-1)^T}]^T$. Left and right multiplying the matrix in (\ref{egl:ineq:LipSDPneurongeneralheterogeneousslopebounds}) by $\Delta \mathbf{z}^T$ and $\Delta \mathbf{z}$ and utilizing the fact that $\Delta z^{(N)}= W_N\Delta z^{(N-1)}$, we obtain
\begin{equation} \label{egl:ineq:expandoflargeLMIinproof}
\begin{aligned}
&(\Delta z^{(0)})^T \Delta z^{(0)}
+ \sum_{i=1}^{N-1}
\begin{bmatrix}
\Delta z^{(i-1)} \\ \Delta z^{(i)}
\end{bmatrix}^T
Y_i
\begin{bmatrix}
\Delta z^{(i-1)} \\ \Delta z^{(i)}
\end{bmatrix}\\
&\quad- F (\Delta z^{(N)})^T (\Delta z^{(N)}) > 0,
\end{aligned}
\end{equation}
where
{\small
\[
Y_i \triangleq \begin{bmatrix}
W_i^TD_{\boldsymbol{\alpha}^i} \Lambda_i D_{\boldsymbol{\beta}^i}W_i & -\frac{1}{2}W_i^T(D_{\boldsymbol{\alpha}^i}+D_{\boldsymbol{\beta}^i}) \Lambda_i\\-\frac{1}{2} \Lambda_i (D_{\boldsymbol{\alpha}^i}+D_{\boldsymbol{\beta}^i}) W_i & \Lambda_i
\end{bmatrix}.
\]
}

By the slope-restrictedness condition in Assumption E1, for $i\in\mathbb{Z}_{N-1}$, we have
$
    \boldsymbol{\alpha}^i\Delta v^{(i)}\leq \Delta z^{(i)}\leq \boldsymbol{\beta}^i\Delta v^{(i)}.
$

Equivalently, for any $\Lambda_i\in\mathbb{D}_+$,
{\small
\[
\begin{aligned}
&\begin{bmatrix}
\Delta v^{(i)} \\ \Delta z^{(i)}
\end{bmatrix}^T
\begin{bmatrix}
D_{\boldsymbol{\alpha}^i} \Lambda_i D_{\boldsymbol{\beta}^i} & -\frac{1}{2}(D_{\boldsymbol{\alpha}^i}+D_{\boldsymbol{\beta}^i}) \Lambda_i \\
 -\frac{1}{2} \Lambda_i(D_{\boldsymbol{\alpha}^i}+D_{\boldsymbol{\beta}^i}) & \Lambda_i
\end{bmatrix}\\
&\quad\cdot
\begin{bmatrix}
\Delta v^{(i)} \\ \Delta z^{(i)}
\end{bmatrix} \leq 0.
\end{aligned}
\]
}
Since $\Delta v^{(i)} = W_i \Delta z^{(i-1)}$, this yields
\[
\begin{bmatrix}
\Delta z^{(i-1)} \\ \Delta z^{(i)}
\end{bmatrix}^T
Y_i
\begin{bmatrix}
\Delta z^{(i-1)} \\ \Delta z^{(i)}
\end{bmatrix} \leq 0.
\]
Thus, every summand in (\ref{egl:ineq:expandoflargeLMIinproof}) involving $Y_i$ is non-positive. Therefore,
\[
(\Delta z^{(0)})^T \Delta z^{(0)} - F (\Delta z^{(N)})^T (\Delta z^{(N)}) \geq 0,
\]
which further gives
\[
\|\Delta z^{(N)}\|_2 \leq \sqrt{1/F} \|\Delta z^{(0)}\|_2,
\]
implying that the Lipschitz constant is at most $\sqrt{1/F}$.  \hfill$\square$

\textbf{Proposition E4} (Proposition 4 of \cite{xu2026eclipsegenlocal})\textbf{.}
For any $i \in \mathbb{Z}_{N-1}$, let $W_i \in \mathbb{R}^{d_i \times d_{i-1}}$ and $M_{i-1} \in \mathbb{R}^{d_{i-1} \times d_{i-1}}$ be symmetric positive definite. Then, the $l$-th diagonal entry of the matrix $W_i (M_{i-1})^{-1} W_i^T$ yields:
\begin{equation}
\begin{aligned}
&\left( W_i (M_{i-1})^{-1} W_i^T \right)_{(l,l)}\\
&\quad= \sigma_{\max}\left( \left[(W_i)_{\left(l, \bullet\right)}\right]^T(W_i)_{\left(l, \bullet\right)}(M_{i-1})^{-1} \right),
\end{aligned}
\end{equation}

\textbf{Proof.}
Observe that for any row index $l$, the $l$-th diagonal entry of $W_i (M_{i-1})^{-1} W_i^T$ is
\begin{equation}\label{egl:eqn:l,lentryexpression}
\begin{aligned}
    \left( W_i (M_{i-1})^{-1} W_i^T \right)_{(l,l)} = (W_i)_{(l,\bullet)} (M_{i-1})^{-1} (W_i)_{(l,\bullet)}^T.
\end{aligned}
\end{equation}
By Lemma~E1, if $M_{i-1}>0$, then $A A^T (M_{i-1})^{-1}$ and $A (M_{i-1})^{-1} A^T$ share the same nonzero eigenvalues for any matrix $A$. Applying this to the row vector $(W_i)_{(l,\bullet)}$, we see that
$ (W_i)_{(l,\bullet)}^T (W_i)_{(l,\bullet)} (M_{i-1})^{-1}$
and
$(W_i)_{(l,\bullet)} (M_{i-1})^{-1} (W_i)_{(l,\bullet)}^T$
share the same nonzero eigenvalues.
Therefore,
\[
\begin{aligned}
&\sigma_{\max}\left((W_i)_{(l,\bullet)}^T (W_i)_{(l,\bullet)} (M_{i-1})^{-1}\right)\\
&\quad= \sigma_{\max}\left((W_i)_{(l,\bullet)} (M_{i-1})^{-1} (W_i)_{(l,\bullet)}^T\right)\\
&\quad=(W_i)_{(l,\bullet)} (M_{i-1})^{-1} (W_i)_{(l,\bullet)}^T.
\end{aligned}
\]
The last equality holds as $(W_i)_{(l,\bullet)} (M_{i-1})^{-1} (W_i)_{(l,\bullet)}^T$ is a scalar.
Combining with (\ref{egl:eqn:l,lentryexpression}) completes the proof. \hfill$\square$

\textbf{Theorem E6} (Theorem 6 of \cite{xu2026eclipsegenlocal}, First-order Method via Mean Value Theorem)\textbf{.}
We consider any $z\in\mathcal{Z}\triangleq \mathcal{B}(z_c, \delta_z)$, where $\delta_z>0$.
Let $g: \mathbb{R}^{d_0} \to \mathbb{R}$ be a locally Lipschitz continuous function over $\mathcal{Z}$ with Lipschitz constant $\textbf{L} > 0$. Then for all $z \in \mathcal{Z}$,
\begin{equation}
    |g(z) - g(z_c)| \leq  \textbf{L} \|\delta z\|_2.
\end{equation}
In other words, we have the range for $g(z)$, $z\in \mathcal{Z}$, as
\begin{equation} \label{egl:ineq:rangeforvalueononeneuron}
  g(z_c) -  \textbf{L} \|\delta z\|_2 \leq g(z) \leq g(z_c) +  \textbf{L} \|\delta z\|_2
\end{equation}

\textbf{Proof.}
Let $z \in \mathcal{Z} = \mathcal{B}(z_c, \delta_z)$, and define $\delta z = z - z_c$.
By Clarke's Mean Value Theorem, for any $z, z_c \in \mathcal{Z}$, there exists $X = z_c + t(z-z_c) \in \mathcal{Z}$ for some $t \in [0,1]$, and $v \in \partial g(X)$, such that
\[
g(z) - g(z_c) = v^T (z - z_c),
\]
where $\partial g(X)$ denotes the Clarke subdifferential of $g$ at $X$, defined as
\[
\begin{aligned}
\partial g(X) := \texttt{co}\Big\{ &\lim_{k \to \infty} \nabla g(z_k) :\\
&z_k \to X, \; g \text{ differentiable at } z_k \Big\},
\end{aligned}
\]
with $\texttt{co}$ denoting the convex hull.

Since $g$ is locally Lipschitz with constant $\textbf{L}$ over $\mathcal{Z}$, for any $v \in \partial g(X)$ and any $X \in \mathcal{Z}$,
\[
|g(z) - g(z_c)| \leq \textbf{L} \|\delta z\|_2.
\]
Therefore,
\[
g(z_c) - \textbf{L} \|\delta z\|_2 \leq g(z) \leq g(z_c) + \textbf{L} \|\delta z\|_2,
\]
which is exactly (\ref{egl:ineq:rangeforvalueononeneuron}). \hfill$\square$

\textbf{Theorem E7} (Theorem 7 of \cite{xu2026eclipsegenlocal})\textbf{.}
Let $\boldsymbol{\alpha}^i, \boldsymbol{\beta}^i$ be the refined slope bounds at each stage $i \in \mathbb{Z}_{N-1}$ in Algorithm~E1. If $\boldsymbol{\alpha}^i \odot \boldsymbol{\beta}^i \geq 0$ for all $i \in \mathbb{Z}_{N-1}$, then at every stage $i$, the optimization problems (E13) and (E14) are always feasible,
and the closed-form solution (E15) is always well-defined and positive.
Thus, the corresponding $\Lambda_i$ can be properly determined at each stage, regardless of the algorithmic variant chosen.

\textbf{Proof.}
Under the mild assumption $\boldsymbol{\alpha}^i \odot \boldsymbol{\beta}^i \geq 0$ for all $i \in \mathbb{Z}_{N-1}$ and using the fact that $M_0=I>0$, it suffices to show by induction that at layer $\textit{L}_i$, $i\in\mathbb{Z}_{N-1}$, the following claims hold:
\begin{enumerate}[label=(\roman*), nosep, leftmargin=*]
    \item Given $M_{i-1}>0$, the feasible set of the SDP constraints in (E13) and (E14) is always nonempty  and the closed-form solution (E15) is always well-defined and positive.
    \item  Optimization problems (E13), (E14), and equation (E15) can each yield a solution $\Lambda_i$ such that $M_i>0$.
\end{enumerate}

Since (E14) is a special case of (E13) with $\Lambda_i=\lambda_i I$, it suffices to prove feasibility and $M_i>0$ for (E14); the same conclusions for (E13) then follow directly, and no separate proof is required.

Regarding (E14), we prove that at stage $i\in\mathbb{Z}_{N-1}$, there exists a $\lambda_i\geq0$ and $c_i>0$, such that
{\small
\begin{equation} \label{egl:ineq:smallLMIswithM,stricter}
\begin{aligned}
    S_i\triangleq  \begin{bmatrix}
    \lambda_i I-c_iW_{i+1}^TW_{i+1} & \frac{1}{2}\lambda_i(D_{\boldsymbol{\alpha}^i}+D_{\boldsymbol{\beta}^i})W_i\\
    \frac{1}{2}\lambda_iW_i^T(D_{\boldsymbol{\alpha}^i}+D_{\boldsymbol{\beta}^i}) & \tilde{M}_{i-1}
\end{bmatrix}&>0,\\
\tilde{M}_i &> 0,
\end{aligned}
\end{equation}
}
where
\[
\begin{aligned}
\tilde{M}_{i}\triangleq{}&\lambda_{i}I
- \frac{1}{4}\lambda_{i}^2(D_{\boldsymbol{\alpha}^{i}} + D_{\boldsymbol{\beta}^{i}}) W_{i} (X_{i-1})^{-1}\\
&\cdot W_{i}^T (D_{\boldsymbol{\alpha}^{i}} + D_{\boldsymbol{\beta}^{i}}),
\end{aligned}
\]
$i \in\mathbb{Z}_N$, and $\tilde{M}_0=I$.

Given $\tilde{M}_{i-1} > 0$, by the Schur complement, $S_i > 0$ is equivalent to
\[
\begin{aligned}
T_i \triangleq{}& \lambda_i I - c_i W_{i+1}^T W_{i+1}\\
&- \frac{1}{4} \lambda_i^2 (D_{\boldsymbol{\alpha}^i} + D_{\boldsymbol{\beta}^i}) W_i \tilde{M}_{i-1}^{-1} W_i^T (D_{\boldsymbol{\alpha}^i} + D_{\boldsymbol{\beta}^i}) > 0.
\end{aligned}
\]
Let
\begin{equation} \label{egl:eqn:sigmai,etai}
\begin{aligned}
    \sigma_i &= \sigma_{\max}\big( (D_{\boldsymbol{\alpha}^i} + D_{\boldsymbol{\beta}^i}) W_i \tilde{M}_{i-1}^{-1}\\
    &\qquad\cdot W_i^T (D_{\boldsymbol{\alpha}^i} + D_{\boldsymbol{\beta}^i}) \big)>0,\\
    \eta_i &= \sigma_{\max}(W_{i+1}^T W_{i+1})>0.
\end{aligned}
\end{equation}
Choose $\lambda_i = \frac{2}{\sigma_i}> 0$ and $c_i = \frac{0.9}{\sigma_i \eta_i}>0$. Then,
\begin{align*}
T_i \geq~ & \frac{2}{\sigma_i} I - \frac{0.9}{\sigma_i \eta_i} W_{i+1}^T W_{i+1} - \frac{1}{4} \frac{4}{\sigma_i^2} \sigma_i I \\
=~ & \frac{2}{\sigma_i} I - \frac{0.9}{\sigma_i \eta_i} W_{i+1}^T W_{i+1} - \frac{1}{\sigma_i} I \\
\geq~ & \frac{1}{\sigma_i} I - \frac{0.9}{\sigma_i} I > 0,
\end{align*}
where the last inequality uses $W_{i+1}^T W_{i+1} \leq \eta_i I$.
Finally, $\tilde{M}_i = T_i + c_i W_{i+1}^T W_{i+1} \geq T_i > 0$.

With (\ref{egl:ineq:smallLMIswithM,stricter}) being feasible for $i\in\mathbb{Z}_{N-1}$, the LMI in (E14) is naturally
satisfied with $\lambda_i\geq 0$ and $c_i>0$ because for $i\in\mathbb{Z}_{N-2}$,
{\small
\begin{equation*}
\begin{aligned}
    &\begin{bmatrix}
    \lambda_i I-c_iW_{i+1}^TW_{i+1} & \frac{1}{2}\lambda_i(D_{\boldsymbol{\alpha}^i}+D_{\boldsymbol{\beta}^i})W_i\\
    \frac{1}{2}\lambda_iW_i^T(D_{\boldsymbol{\alpha}^i}+D_{\boldsymbol{\beta}^i}) & \tilde{X}_{i-1}\end{bmatrix}\\
    &\quad=S_i+\begin{bmatrix}
   0 & 0\\
    0 & \lambda_{i+1}W_{i+1}^T
D_{\boldsymbol{\alpha}^{i+1}}D_{\boldsymbol{\beta}^{i+1}}W_{i+1} \end{bmatrix}\geq S_i>0,
\end{aligned}
\end{equation*}
}
and for $i=N-1$,
{\small
\begin{equation*}
    \begin{bmatrix}
    \lambda_i I-c_iW_{i+1}^TW_{i+1} & \frac{1}{2}\lambda_i(D_{\boldsymbol{\alpha}^i}+D_{\boldsymbol{\beta}^i})W_i\\
    \frac{1}{2}\lambda_iW_i^T(D_{\boldsymbol{\alpha}^i}+D_{\boldsymbol{\beta}^i}) & \tilde{X}_{i-1}\end{bmatrix}= S_i>0.
\end{equation*}
}

Then we proceed to show that claims (i) and (ii) hold for the closed-form solution (E15). Given that $M_{i-1}>0$ at stage $i$, (E15) is well-defined and positive. So it suffices to show that using $\lambda_i$ as in ($E15$) always guarantees $M_{i}>0$, $i\in\{0\}\cup\mathbb{Z}_{N-1}.$

At stage $i$, recall that
{\small
\begin{equation*}
    \begin{aligned}
        M_i &= \lambda_i I - \frac{1}{4} \lambda_i^2 (D_{\boldsymbol{\alpha}^{i,\mathrm{adj}}} + D_{\boldsymbol{\beta}^{i,\mathrm{adj}}}) W_i X_{i-1}^{-1}\\
        &\qquad\cdot W_i^T (D_{\boldsymbol{\alpha}^{i,\mathrm{adj}}} + D_{\boldsymbol{\beta}^{i,\mathrm{adj}}})\\
        & = \lambda_i I - \frac{1}{4} \lambda_i^2 (D_{\boldsymbol{\alpha}^{i,\mathrm{adj}}} + D_{\boldsymbol{\beta}^{i,\mathrm{adj}}}) W_i M_{i-1}^{-1}\\
        &\qquad\cdot W_i^T (D_{\boldsymbol{\alpha}^{i,\mathrm{adj}}} + D_{\boldsymbol{\beta}^{i,\mathrm{adj}}})
    \end{aligned}
\end{equation*}
}
The second equality holds because $D_{\boldsymbol{\alpha}^{i,\mathrm{adj}}} \bigodot D_{\boldsymbol{\beta}^{i,\mathrm{adj}}}=0$.

Let
\[
\begin{aligned}
\label{egl:eqn:sigmaiadjust}
    \bar{\sigma}_i = \sigma_{\max}\big( &(D_{\boldsymbol{\alpha}^{i,\mathrm{adj}}} + D_{\boldsymbol{\beta}^{i,\mathrm{adj}}}) W_i M_{i-1}^{-1}\\
    &\cdot W_i^T (D_{\boldsymbol{\alpha}^{i,\mathrm{adj}}} + D_{\boldsymbol{\beta}^{i,\mathrm{adj}}}) \big)>0.
\end{aligned}
\]
For the closed-form solution ($E15$), $\lambda_i=\frac{2}{\bar\sigma_i}>0$. By definition of $\bar{\sigma_i}$, we have
\[
\begin{aligned}
&(D_{\boldsymbol{\alpha}^{i,\mathrm{adj}}} + D_{\boldsymbol{\beta}^{i,\mathrm{adj}}}) W_i M_{i-1}^{-1} W_i^T (D_{\boldsymbol{\alpha}^{i,\mathrm{adj}}} + D_{\boldsymbol{\beta}^{i,\mathrm{adj}}})\\
&\quad\leq \bar{\sigma}_i I.
\end{aligned}
\]
Therefore, $M_i\geq \frac{2}{\bar{\sigma}_i}I-\frac{1}{\bar{\sigma}_i}I=\frac{1}{\bar{\sigma}_i} I>0.$
 \hfill$\square$

\textbf{Theorem E8} (Theorem 8 of \cite{xu2026eclipsegenlocal})\textbf{.}
Let $\mathcal{Z} = \mathcal{B}(z_c, \delta_z)$ be the input region.  For any layer $\textit{L}_i, i \in \mathbb{Z}_{N-1}$, if $ \textbf{L}^{(i)}_{\bullet, l}$ is valid in the sense that (E6) holds for $l\in\mathbb{Z}_{d_{i-1}}$, then the range  $\mathcal{V}^i$ and the corresponding refined slope bounds $\boldsymbol{\alpha}^i, \boldsymbol{\beta}^i$ produced by Algorithm~E1 are valid, that is, for $\forall z \in \mathcal{Z}$
\[
\begin{aligned}
&v^{(i)} \in \mathcal{V}^i, \qquad \boldsymbol{\alpha}^i \leq \inf \, \left\{\partial \sigma\left(v^{(i)}\right)\right\},\\
&\boldsymbol{\beta}^i \geq \sup \, \left\{\partial \sigma\left(v^{(i)}\right)\right\}
\end{aligned}
\]

\textbf{Proof.}
Let $\mathcal{Z} = \mathcal{B}(z_c, \|\delta_z\|_2)$ be the input region. Consider any layer $\textit{L}_i, i \in \mathbb{Z}_{N-1}$. Given the validity of the Lipschitz constant $\textbf{L}^{(i)}_{\bullet, l}$ for each $l \in \mathbb{Z}_{d_{i-1}}$, i.e., for any $z_1, z_2 \in \mathcal{Z}$, the map from $z$ to the $l$-th component of $z^{(i)}$ satisfies
\[
|z^{(i)}_l(z_1) - z^{(i)}_l(z_2)| \leq \textbf{L}^{(i)}_{\bullet, l} \|z_1 - z_2\|_2.
\]
In particular, taking $z_2 = z_c$ and arbitrary $z_1 \in \mathcal{Z}$, and using the fact that $\|z_1 - z_c\|_2 \leq \|\delta_z\|_2$, we have
\[
|z^{(i)}_l(z) - z^{(i)}_l(z_c)| \leq \textbf{L}^{(i)}_{\bullet, l} \|\delta_z\|_2, \qquad \forall z \in \mathcal{Z}.
\]
Therefore, for each $l$ and $\forall z \in \mathcal{Z}$,
\[
\begin{aligned}
z^{(i)}_l(z) \in \Big[&z^{(i)}_l(z_c) - \textbf{L}^{(i)}_{\bullet, l} \|\delta_z\|_2,\\
&z^{(i)}_l(z_c) + \textbf{L}^{(i)}_{\bullet, l} \|\delta_z\|_2\Big].
\end{aligned}
\]
Thus, the region $\mathcal{V}^i$ defined in Algorithm~E1 is a valid enclosure for all $v^{(i)}$ over $\mathcal{Z}$. Next, by construction in Algorithm~E1, the refined slope bounds are given by
\[
\alpha^i_l = \inf_{v \in \mathcal{V}^i_l} \inf \partial \sigma(v), \qquad
\beta^i_l = \sup_{v \in \mathcal{V}^i_l} \sup \partial \sigma(v).
\]
Since $v^{(i)}_l(z) \in \mathcal{V}^i_l$ for all $z \in \mathcal{Z}$, it follows that, $\forall z \in \mathcal{Z}$,
\[
\alpha^i_l \leq \inf \partial \sigma(v^{(i)}_l(z)), \qquad
\beta^i_l \geq \sup \partial \sigma(v^{(i)}_l(z)).
\]
Thus, the refined slope bounds $\boldsymbol{\alpha}^i, \boldsymbol{\beta}^i$ are valid for all $z \in \mathcal{Z}$, as claimed.
\hfill$\square$

\textbf{Theorem E9} (Theorem 9 of \cite{xu2026eclipsegenlocal})\textbf{.}
Let $\mathcal{Z} = \mathcal{B}(z_c, \delta_z)$ be the input region. For any layer $\textit{L}_i, i \in \mathbb{Z}_{N-1}$ and any neuron $l \in \mathbb{Z}_{d_i}$, the Lipschitz estimate $ \textbf{L}^{(0,i)}_{\bullet, l}$ produced by Algorithm~E1 satisfies (E7). In other words, $\forall z_1, z_2 \in \mathcal{Z}$,
\begin{equation}
    \left| \left(f^{(i)}(z_1)\right)_l - \left(f^{(i)}(z_2)\right)_l \right| \leq  \textbf{L}^{(0,i)}_{\bullet, l} \|z_1 - z_2\|_2.
\end{equation}
Moreover, the final local Lipschitz constant $ \textbf{L}$ estimated by Algorithm~E1 satisfies (\ref{egl:ineq:LipSDPneurongeneralheterogeneousslopebounds}) with $ \textbf{L}=\sqrt{1/F}$, ensuring the strictness of the Lipschitz upper bound $ \textbf{L}$.

\textbf{Proof.}
Let $z_1^{(i)}$, $z_2^{(i)}$ be the layer outputs for two arbitrary inputs, and define $\Delta z^{(i)} = z_1^{(i)} - z_2^{(i)}$, $\Delta v^{(i)} = v_1^{(i)} - v_2^{(i)}$ for all $i \in \{0\}\cup\mathbb{Z}_N$. We claim and prove by induction on the layer index $i$:
\begin{enumerate}[label=(\roman*), nosep, leftmargin=*]
    \item $\sqrt{\sigma_{max}\left(\left[(W_i)_{(l, \bullet)}\right]^T(W_i)_{(l, \bullet)}(M_{i-1})^{-1}\right)}$ are valid Lipschitz constants for $\forall l\in \mathbb{Z}_{d_i}$ as defined in (E6),
    \item $X_{i-1}=M_{i-1}+W_{i}^T
D_{\boldsymbol{\alpha}^{i}}\Lambda_{i}D_{\boldsymbol{\beta}^{i}}W_{i}>0$, and
    \item $M_{i}=\Lambda_{i}
- \frac{1}{4}\Lambda_{i}(D_{\boldsymbol{\alpha}^{i}} + D_{\boldsymbol{\beta}^{i}}) W_{i} (X_{i-1})^{-1}$\\
$\cdot W_{i}^T (D_{\boldsymbol{\alpha}^{i}} + D_{\boldsymbol{\beta}^{i}}) \Lambda_{i}>0$.
\end{enumerate}

For the first layer ($i=1$), we have
\[
\Delta v^{(1)} = W_1 \Delta z^{(0)}.
\]
For any neuron $l \in \mathbb{Z}_{d_1}$, the $l$-th entry is
\[
\left(\Delta v^{(1)}\right)_l = (W_1)_{(l, \bullet)} \Delta z^{(0)}.
\]
By the Cauchy-Schwarz inequality,
\[
\begin{aligned}
\left|\left(\Delta v^{(1)}\right)_l\right| &\leq \|(W_1)_{(l, \bullet)}\|_2 \, \|\Delta z^{(0)}\|_2\\
&=\sqrt{\sigma_{max}\left(\left[(W_1)_{(l, \bullet)}\right]^T(W_1)_{(l, \bullet)}\right)}\|\Delta z^{(0)}\|_2.
\end{aligned}
\]
Since $M_0 = I$, the bound can be written equivalently as
\[\textbf{L}_{\bullet, l}^{(0,1)}=\sqrt{\sigma_{max}\left(\left[(W_1)_{(l, \bullet)}\right]^T(W_1)_{(l, \bullet)}(M_0)^{-1}\right)}
\]
From ECLipsE-Gen-Acc in (E13) at $i=1$, $\Lambda_1$ satisfies
{\small
\begin{equation*}
\begin{aligned}
    &\begin{bmatrix}
    \Lambda_1-c_1W_{2}^TW_{2} & \frac{1}{2}\Lambda_1(D_{\boldsymbol{\alpha}^1}+D_{\boldsymbol{\beta}^1})W_1\\
    \frac{1}{2}W_1^T(D_{\boldsymbol{\alpha}^1}+D_{\boldsymbol{\beta}^1})\Lambda_1 & X_{0}
\end{bmatrix}>0,\\
&\Lambda_1\in\mathbb{D}_+,\; c_1>0.
\end{aligned}
\end{equation*}
}
By Schur complement, this is equivalent to $X_0>0$ and
\begin{equation*}
\begin{aligned}
    &\Lambda_{1}-c_1W_2^TW_2
- \frac{1}{4}\Lambda_{1}(D_{\boldsymbol{\alpha}^{1}} + D_{\boldsymbol{\beta}^{1}}) W_{1} (X_{0})^{-1}\\
&\quad\cdot W_{1}^T (D_{\boldsymbol{\alpha}^{1}} + D_{\boldsymbol{\beta}^{1}}) \Lambda_{1}>0.
\end{aligned}
\end{equation*}
Therefore, $(X_0)^{-1}$ is well-defined and with  $c_1>0$,
\begin{equation*}
\begin{aligned}
    M_1&=\Big(\Lambda_{1}-c_1W_2^TW_2\\
&\qquad- \frac{1}{4}\Lambda_{1}(D_{\boldsymbol{\alpha}^{1}} + D_{\boldsymbol{\beta}^{1}}) W_{1} (X_{0})^{-1}\\
&\qquad\cdot W_{1}^T (D_{\boldsymbol{\alpha}^{1}} + D_{\boldsymbol{\beta}^{1}}) \Lambda_{1}\Big)+c_1W_2^TW_2\\
&>c_1W_2^TW_2\geq0.
\end{aligned}
\end{equation*}

Now by induction, assume that at layer $\textit{L}_i$, $i\in\mathbb{Z}_{N-1}$, we have $X_{k} > 0,\ \forall k\in \mathbb{Z}_{i-2}$, and $M_{j} > 0,\ \forall j\in \mathbb{Z}_{i-1}.$

By Theorem E8, $\boldsymbol{\alpha}^j, \boldsymbol{\beta}^j$, $\forall j\in \mathbb{Z}_{i-1}$, are valid slope bounds. To show the validity of $\textbf{L}_{\bullet, l}^{(0,i)}$, by Theorem~E3, it suffices to prove that there exists $\tilde{\Lambda}_j$, $j\in \mathbb{Z}_{i-1}$ such that
\[
\begin{bmatrix}
    \mathcal{P}_{1} & \mathcal{R}_{2} & \cdots & 0 \\
    \mathcal{R}_{2}^T & \mathcal{P}_{2} & \ddots & \vdots \\
    \vdots & \ddots & \ddots & \mathcal{R}_i \\
    0 & \cdots & \mathcal{R}_i^T & \mathcal{P}_i
\end{bmatrix}>0
\]
where
{\small
\[
\begin{aligned}
    \mathcal{P}_{1} &= \tilde{\Lambda}_{0} + W_1^T D_{\boldsymbol{\alpha}^1} \tilde{\Lambda}_1 D_{\boldsymbol{\beta}^1} W_1,\\
    \mathcal{P}_{m} &= \tilde{\Lambda}_{m-1} + W_m^T D_{\boldsymbol{\alpha}^m} \tilde{\Lambda}_m D_{\boldsymbol{\beta}^m} W_m, \quad 2 \leq m < i,\\
    \mathcal{P}_{i} &= \tilde{\Lambda}_{i-1} - \tilde{F} \left[(W_{i})_{(l,\bullet)}\right]^T (W_{i})_{(l,\bullet)},\\
    \mathcal{R}_m &= - \dfrac{1}{2} W_{m-1}^T (D_{\boldsymbol{\alpha}^{m-1}} + D_{\boldsymbol{\beta}^{m-1}}) \tilde{\Lambda}_{m-1}, \quad 2 \leq m \leq i-1,\\
    \mathcal{R}_i &= - \dfrac{1}{2} W_{i-1}^T \left(D_{\boldsymbol{\alpha}^{i-1}} + D_{\boldsymbol{\beta}^{i-1}}\right)_{(l,l)}(\tilde{\Lambda}_{i-1})_{(l,l)},
\end{aligned}
\]
}
with
\begin{equation} \label{egl:eqn:Fexpressioninproof}
    \tilde{F} = \frac{1}{\sigma_{\max}\left( \left[(W_i)_{(l, \bullet)}\right]^T (W_i)_{(l, \bullet)} (M_{i-1})^{-1}\right) }.
\end{equation}

According to Theorem E4, it is equivalent to show that
\begin{equation*}
\begin{aligned}
     &\tilde{X}_k>0, \quad \forall k\in \mathbb{Z}_{i-2},\\
     &\tilde{X}_{i-1}-\tilde{F}(W_i)_{(l, \bullet)}^T (W_i)_{(l, \bullet)} >0,
\end{aligned}
  \end{equation*}
   where
   {\small
    \begin{align*}
        \tilde{X}_0 &= I + W_1^TD_{\boldsymbol{\alpha}^1}\tilde{\Lambda}_{i}D_{\boldsymbol{\beta}^1}W_1,\\
        \tilde{X}_k &= \tilde{\Lambda}_k-\frac{1}{4}\tilde{\Lambda}_{k}(D_{\boldsymbol{\alpha}^k}+D_{\boldsymbol{\beta}^k})W_k(X_{k-1})^{-1}\\
        &\quad\cdot W_k^T(D_{\boldsymbol{\alpha}^k}+D_{\boldsymbol{\beta}^k})\tilde{\Lambda}_{k}\\
        &\quad + W_{i+1}^T
D_{\boldsymbol{\alpha}^{i+1}}\tilde{\Lambda}_{i+1}D_{\boldsymbol{\beta}^{i+1}}W_{i+1}, \quad k\in \mathbb{Z}_{i-2},\\
        \tilde{X}_{i-1} &= \tilde{\Lambda}_{i-1}-\frac{1}{4}\tilde{\Lambda}_{i-1}(D_{\boldsymbol{\alpha}^{i-1}}+D_{\boldsymbol{\beta}^{i-1}})\\
        &\quad\cdot W_{i-1}(X_{i-2})^{-1}\\
        &\quad\cdot W_{i-1}^T(D_{\boldsymbol{\alpha}^{i-1}}+D_{\boldsymbol{\beta}^{i-1}})\tilde{\Lambda}_{i-1}.
     \end{align*}
     }

Let $\tilde{\Lambda}_j$, $j\in \mathbb{Z}_{i-1}$, be decided according to Algorithm E1 from the previous layer, that is, $\tilde{\Lambda}_j=\Lambda_j$, $j\in \mathbb{Z}_{i-1}$.
Then $\tilde{X}_k=X_k$, $k\in\mathbb{Z}_{i-2}$ and $\tilde{X}_{i-1}=M_{i-1}$.  Then the following statements hold:
\begin{enumerate}[label=(\alph*), nosep, leftmargin=*]
    \item (\ref{egl:eqn:Fexpressioninproof}) is well-defined because by induction, $M_{i-1}>0$,
    \item by induction, $\tilde{X}_k=X_k>0$, $k\in\mathbb{Z}_{i-2}$, and
    \item with $\tilde{F}$ from (\ref{egl:eqn:Fexpressioninproof}), $\tilde{X}_{i-1}-\tilde{F}(W_i)_{(l, \bullet)}^T (W_i)_{(l, \bullet)} = M_{i-1}-\tilde{F}(W_i)_{(l, \bullet)}^T (W_i)_{(l, \bullet)} >0$.
\end{enumerate}

Therefore, $\sqrt{\sigma_{max}\left(\left[(W_i)_{(l, \bullet)}\right]^T(W_i)_{(l, \bullet)}(M_{i-1})^{-1}\right)}$ are valid Lipschitz constants for $\forall l\in \mathbb{Z}_{d_i}$ as in (E6).

Similarly,
the ECLipsE-Gen series of algorithms gives $\Lambda_i$ that satisfy
{\small
\begin{equation*}
\begin{aligned}
    &\begin{bmatrix}
    \Lambda_i-c_iW_{i+1}^TW_{i+1} & \frac{1}{2}\Lambda_i(D_{\boldsymbol{\alpha}^i}+D_{\boldsymbol{\beta}^i})W_i\\
    \frac{1}{2}W_i^T(D_{\boldsymbol{\alpha}^i}+D_{\boldsymbol{\beta}^i})\Lambda_i & X_{i-1}
\end{bmatrix}>0,\\
&\Lambda_i\in\mathbb{D}_+,\; c_i>0.
\end{aligned}
\end{equation*}
}
By Schur complement, this is equivalent to $X_{i-1}>0$ and
\begin{equation*}
\begin{aligned}
    &\Lambda_{i}-c_iW_{i+1}^TW_{i+1}
- \frac{1}{4}\Lambda_{i}(D_{\boldsymbol{\alpha}^{i}} + D_{\boldsymbol{\beta}^{i}}) W_{i} (X_{i-1})^{-1}\\
&\quad\cdot W_{i}^T (D_{\boldsymbol{\alpha}^{i}} + D_{\boldsymbol{\beta}^{i}}) \Lambda_{i}>0.
\end{aligned}
\end{equation*}
Therefore, $(X_{i-1})^{-1}$ is well-defined and with  $c_i>0$,
\begin{equation*}
\begin{aligned}
    M_i&=\Big(\Lambda_{i}-c_iW_{i+1}^TW_{i+1}\\
&\qquad- \frac{1}{4}\Lambda_{i}(D_{\boldsymbol{\alpha}^{i}} + D_{\boldsymbol{\beta}^{i}}) W_{i} (X_{i-1})^{-1}\\
&\qquad\cdot W_{i}^T (D_{\boldsymbol{\alpha}^{i}} + D_{\boldsymbol{\beta}^{i}}) \Lambda_{i}\Big)+c_iW_{i+1}^TW_{i+1}\\
&>c_iW_{i+1}^TW_{i+1}\geq0.
\end{aligned}
\end{equation*}
This completes the proof of claims (i)-(iii). Proceeding, by Proposition~E4 and Lemma~E2, $\textbf{L}_{\bullet, l}^{(0,i)}$ produced by Algorithm E1 is a strict upper bound for the local Lipschitz constant of the $l$-th neuron on layer $\textit{L}_i$, $l\in \mathbb{Z}_{d_i}, i\in\mathbb{Z}_{N-1}$.

For the final local Lipschitz constant $ \textbf{L}$ estimated by Algorithm~E1,  the proof follows identically to the neuron-wise case above, except that the final matrix inequality involves $W_N$ instead of $(W_N)_{(l,\bullet)}$. With $F = 1/\sigma_{\max}\left(W_N (M_{N-1})^{-1} W_N^T\right)$, we obtain $\mathbf{L} = \sqrt{1/F}$ to be a valid Lipschitz constant (strict upper bound) for the entire network.
\hfill$\square$

\section{Additional Experimental Details}
\label{sec:additional_experimental_details}

\subsection{Random ResNN Generation}
\label{sec:random_resnn_generation}

Numerical failures for large random ResNNs are commonly caused by finite
solver precision, underflow, overflow, and large differences between the
scales of the network parameters. To reduce these effects, we control the
variance of the weight initialization, balance the skip and forward nonlinear neural branches, and reject instances with collapsed or
nonfinite center Jacobians. These controls reduce ill-conditioning caused by
extreme parameter scales without imposing artificial alignment between the
two residual branches.

All weight matrices are generated with independent Gaussian orientations.
The activated-layer weights are variance-scaled according to their input
dimensions, while the output-layer weights use standard fan-in scaling.
Specifically, the activated-layer entries have variance $1.1^2/d_{i-1}$ and the
output-layer entries have variance $1/d_{N-1}$. The hidden-layer biases are
sampled independently from $\mathcal N(2,1)$, and the output-layer biases
are sampled from $\mathcal N(0,1)$.

For the full-skip experiments, we first generate independent Gaussian
matrices $A_0$ and $B_0$, whose entries have variances $1/d_0$ and
$1/d_N$, respectively. Let $J_f(z_c)$ denote the neural-branch
Jacobian at the prescribed center, and sample a target ratio $r$
log-uniformly over $[0.2,5]$. We then set
\begin{equation*}
s_A=
\sqrt{\frac{\|B_0J_f(z_c)\|_2}
{r\|A_0\|_2}},
\qquad
A=s_AA_0,
\qquad
B=s_A^{-1}B_0.
\end{equation*}
Consequently,
\begin{equation*}
\frac{\|BJ_f(z_c)\|_2}{\|A\|_2}=r.
\end{equation*}
This balances the local skip and neural-branch contributions to avoid extreme scales while
preserving their independently sampled orientations.

For the identity-skip experiments, $d_N=d_0=5$ and $A=I$.
We independently generate $B_0$ with entries of variance $1/d_N$ and set
\begin{equation*}
B
=
r\frac{\|A\|_2}{\|B_0J_f(z_c)\|_2}B_0,
\end{equation*}
where $r$ is again sampled log-uniformly over $[0.2,5]$. Hence,
$\|BJ_f(z_c)\|_2/\|A\|_2=r$, while the orientation of $B$ remains
independent of the neural branch.

For each network, we also record the standard product-of-norms residual
bound
\begin{equation}
L_{\mathrm{triv}}
=
\|A\|_2
+
\|B\|_2
\ell_\phi^{N-1}
\prod_{i=1}^{N}\|W_i\|_2,
\label{eq:random-trivial-bound}
\end{equation}
where $\ell_\phi$ is the global slope bound of the activation function.
This bound is used as a common baseline for comparing the certified bounds.
An instance is regenerated if $J_f(z_c)$, $\|B_0J_f(z_c)\|_2$, or the
neural-branch product-of-norms bound is nonfinite, or if
$\|B_0J_f(z_c)\|_2=0$. Each architecture is generated using a distinct deterministic
random seed.

\subsection{Numerical Implementation Details}
\paragraph{Numerical scaling and interior margins.}
We first introduce the equivalent numerical scalings used in the SDP
implementation. At each hidden stage, let
\begin{equation*}
s_i\triangleq\|M_{i-1}\|_2,\
\overline M_{i-1}\triangleq\frac{M_{i-1}}{s_i},\
\overline\Lambda_i\triangleq\frac{\Lambda_i}{s_i},\
\overline c_i\triangleq\frac{c_i}{s_i}.
\end{equation*}
For both the \texttt{Acc} and \texttt{Fast} variants, a
trace-relative interior margin is imposed on the lower-right block of the
normalized hidden LMI in (10) by replacing
$\overline\Lambda_i-\overline c_iW_{i+1}^\top W_{i+1}$ with
$\overline\Lambda_i-\overline c_iW_{i+1}^\top W_{i+1}
-\tau_{\mathrm h}\operatorname{tr}(\overline\Lambda_i)I/d_i$, where
$\tau_{\mathrm h}>0$ is a small relative interior margin.
At the terminal \texttt{Acc} stage, we apply a scalar normalization and
an additional fixed neuron-wise diagonal equilibration as follows.
\begin{equation}
\begin{aligned}
s_{N-1}&\triangleq\|M_{N-2}\|_2,\
\overline M_{N-2}\triangleq M_{N-2}/s_{N-1},\\
\widehat\Lambda_{N-1}
&\triangleq s_{N-1}Q_{N-1}\Theta_{N-1},\
\Theta_{N-1}\in\mathbb D_+.
\end{aligned}
\label{eq:terminal-neuron-scaling-supp}
\end{equation}
Here, $Q_{N-1}\in\mathbb D_{++}$ is a fixed diagonal matrix that equilibrates the neuron-wise scales,  whose construction is
given below.
For
\texttt{Fast}, $Q_{N-1}=I$ and
$\Theta_{N-1}=\overline\lambda_{N-1}I$.

Let $\Psi_{N-1}$ denote the terminal matrix in
(\ref{eq:terminal-affine-sdp}), with the equilibrated multiplier
substituted as above. The terminal \texttt{Acc} and \texttt{Fast}
problems impose
\begin{equation}
\Psi_{N-1}
-
\tau_{\mathrm t}
\frac{\operatorname{tr}(\Psi_{N-1})}
{\dim(\Psi_{N-1})}I
\succeq0,
\label{eq:terminal-interior-margin-supp}
\end{equation}
where $\tau_{\mathrm t}>0$ is a small trace-relative interior margin.
The normalization and multiplier reparameterization preserve feasibility,
while the interior margins reduce numerical sensitivity near singular
solutions.
\label{app:numerical-implementation}

At each hidden SDP stage, we impose the
trace-relative interior margin
\begin{equation}
\tau_{\mathrm h}
\frac{\operatorname{tr}(\overline\Lambda_i)}{d_i}I,
\qquad
\tau_{\mathrm h}=10^{-8},
\end{equation}
on the lower-right block of the normalized hidden LMI. At the terminal SDP
stage, the
scaled certificate satisfies
\begin{equation}
\Psi_{N-1}
-
\tau_{\mathrm t}
\frac{\operatorname{tr}(\Psi_{N-1})}
{\dim(\Psi_{N-1})}I
\succeq0,
\qquad
\tau_{\mathrm t}=10^{-8}.
\end{equation}

At each hidden stage, the matrix required in subsequent factorizations is
accepted only if
\begin{equation}
\lambda_{\min}(M_i)>0.
\end{equation}
If this condition fails, we apply the fallback rules specified in the main
text. Since \texttt{CF} is always available as a feasible fallback under its mild applicability conditions, the procedure is guaranteed to return a
valid result.

To account for floating-point errors in our implementation, we regard
a numerical condition
$S\succeq0$ as satisfied when
$\lambda_{\min}(S)\geq-10^{-10}\max\{\|S\|_2,1\}$, whereas a strict condition
$S\succ0$ is verified directly by requiring $\lambda_{\min}(S)>0$.

A neuron is treated as having a fixed slope when
$|\beta_{i,j}-\alpha_{i,j}|<10^{-20}$. If this condition holds for every
$j\in\mathbb Z_{d_i}$, layer $i$ is treated as affine over its certified
region and merged with the subsequent affine mapping.

\paragraph{Terminal neuron-wise equilibration.}
The fixed matrix $Q_{N-1}\in\mathbb D_{++}$ is constructed from the
row-wise gains of the final activated layer. For each non-fixed-slope neuron
$j$,
\begin{equation*}
    g_j
\triangleq
\max\{|\alpha_{N-1,j}|,|\beta_{N-1,j}|\}
\bigl\|W_{N-1}(j,:)\bigr\|_2.
\end{equation*}

Let $\mathcal I_+=\{j:g_j>0\}$, and define the geometric-mean reference
gain
\begin{equation*}
    g_{\mathrm{ref}}
\triangleq
\exp\left(
\frac{1}{|\mathcal I_+|}
\sum_{j\in\mathcal I_+}\log g_j
\right).
\end{equation*}

The diagonal entries of $Q_{N-1}$ are then selected as
\begin{equation*}
    [Q_{N-1}]_{jj}
=
\begin{cases}
\left(g_{\mathrm{ref}}/g_j\right)^2,
    & j\in\mathcal I_+,\\[2mm]
1,  & g_j=0.
\end{cases}
\end{equation*}

If $\mathcal I_+=\varnothing$, we set $Q_{N-1}=I$. Thus,
$Q_{N-1}$ compensates for differences in neuron-wise gains while
normalizing them relative to their geometric mean. It is computed before
solving the terminal SDP and is not an optimization variable. Fixed-slope
neurons are eliminated from the terminal multiplier rather than
equilibrated.

\paragraph{Computational environment.}
All experiments were conducted on a workstation equipped with a 13th Gen
Intel Core i7-1360P processor and 16~GB of memory, running Windows 11.
The implementation used MATLAB R2023b and CVX 2.2, with SDPT3 4.0 for the
proposed methods, SeDuMi 1.3.4 for ECLipsE-Gen-Local, and MOSEK 9.1.9 for
LipSDP, together with YALMIP and MOSEK 10.1 for GLipSDP.
No GPU acceleration was used.

\subsection{LipLT Baseline and Sampled Lower Bound}
\label{sec:liplt-sampled-lb}

\paragraph{LipLT.}
LipLT \cite{fazlyab2023certified} bounds networks of the form
$x_{k+1}=H_kx_k+G_k\phi(W_kx_k)$ with output $y=W_Lx_L$. Since the
released LipLT code covers FNNs only, which corresponds to $H_k=0$, we
implement the residual form from their recursion. We use the augmented
state $x_k=[z^\top\ (u_k)^\top]^\top$ with $L=N-1$, and set
$H_0=[I\ 0]^\top$, $G_0=[0\ I]^\top$, and $W_0=W_1$, then
$H_k=\operatorname{blkdiag}(I,0)$, $G_k=[0\ I]^\top$, and
$W_k=[0\ W_{k+1}]$ for $k=1,\ldots,L-1$, and the output matrix
$W_L=[A\ BW_N]$. All spectral norms are computed exactly. We use the
global slope ranges $[0,1]$ for ELU and $[0.01,1]$ for LeakyReLU. To check
the implementation, we apply it to the feedforward branch with last weight
$BW_N$ and compare $\sigma_{\max}(A)$ plus this value with the authors'
code on the ELU networks, whose slope range $[0,1]$ matches the one fixed
in their code. The two agree to $1.6\times10^{-9}$.

\paragraph{Sampled lower bound.}
For each network and radius, we evaluate the exact Jacobian
$J_g(z)=A+BW_ND_{N-1}W_{N-1}\cdots D_1W_1$, where
$D_i=\operatorname{diag}(\phi'(v^{(i)}))$, at $z_c$, at $10^5$ points
sampled uniformly in $\mathcal B(z_c,\delta_z)$, and at $10^5$ points
sampled uniformly on its boundary, with the random seed reset for every
network and radius. The largest $\|J_g(z)\|_2$ is a lower bound on the
local Lipschitz constant over $\mathcal B(z_c,\delta_z)$, and it is at
least the center Jacobian norm.

\subsection{Trained ResNN on MNIST}
\label{sec:mnist-details}
The nonlinear branch is $784\to64\to64\to64\to64\to64\to10$ with
LeakyReLU activations of negative slope $0.01$, so $N=6$, and $A$ and $B$
are linear maps without bias. The inputs are the $28\times28$ images
scaled to $[0,1]$, without augmentation. We train with Adam, learning rate
$10^{-3}$, batch size $128$, and seed $0$ until the test accuracy reaches
$98\%$, which gives $98.03\%$. The center $z_c$ is the first image of the
MNIST test set, and all methods use the settings of the random-network
experiments.

\subsection{Isolating the Residual-Aware Terminal Certificate}
\label{sec:egl-match}
Our estimates combine the residual-aware terminal certificate with the
hidden-stage normalization and interior margins, which are not part of
EGL. To isolate the terminal certificate, we run EGL-match on the
large-scale full-skip ResNNs. EGL-match uses our hidden stages through layer
$N-2$, including the same multipliers, refined slope bounds, and numerical
safeguards, and then applies the branch-separable terminal estimate
(9) of the main paper. Hence, only the terminal stage differs from
\texttt{Ours}.

With the default margins of Appendix~\ref{app:numerical-implementation},
\texttt{Ours} is tighter than EGL-match in $115$ of the $120$
\texttt{Acc} and \texttt{Fast} cases and in all $60$ \texttt{CF} cases.
The median ratio of EGL-match to \texttt{Ours} is $1.39$ for \texttt{Acc}
and $2.42$ for \texttt{Fast} at $\delta_z=0.1$, between
$3.2\times10^3$ and $3.6\times10^5$ at $\delta_z\in\{1,10\}$, and
$1.03$ for \texttt{CF}. The other $5$ cases are within $1.35$ times. Three
are \texttt{Acc} cases caused by the terminal interior margin, and two are
\texttt{Fast} cases in which the terminal certificate narrowly fails the
PSD check and a fallback is used. With the terminal margin set to zero in both methods,
\texttt{Ours} is tighter than EGL-match in all $180$ cases. In all $10$
\texttt{Fast} cases and the one \texttt{Acc} case at $\delta_z=0.1$
where \texttt{Ours} is looser than EGL-sep, \texttt{Ours} is tighter
than EGL-match, so these gaps come from the hidden-stage margins rather
than the terminal certificate. EGL-match triggers no fallbacks, while EGL-sep
averages $11.8$ fallbacks per run.
The gain of the residual-aware certificate over the branch-separable estimate depends on how much the skip and nonlinear branches cancel each other. This can be measured at the center by $\kappa=\sigma_{\max}(A+BJ_f(z_c))/\big(\sigma_{\max}(A)+\sigma_{\max}(BJ_f(z_c))\big)\in[0,1]$, where $J_f(z_c)$ is the Jacobian of $f$ at $z_c$. When $\kappa$ is close to $1$, the two branches are aligned and the triangle inequality is nearly tight. A small $\kappa$ indicates strong cancellation, where the joint certificate is expected to gain the most.
Over the $20$ large-scale networks, $\kappa$ ranges from $0.38$ to $0.97$. For \texttt{Acc} and \texttt{Fast}, networks with smaller $\kappa$ tend to show larger gains of \texttt{Ours} over EGL-match, so these variants capture the cancellation well. For \texttt{CF}, \texttt{Ours} is about $3\%$ tighter than EGL-match regardless of $\kappa$, so \texttt{CF} captures it only weakly. This is expected, since the \texttt{CF} terminal estimate fixes $\eta=1$ and uses the closed-form multiplier, whereas \texttt{Acc} and \texttt{Fast} optimize both jointly with $F$.

The raw EGL-match estimates are reported
below, in the same layout as the complete data in
Section~\ref{sec:complete-experimental-data}.

\par
\noindent\begin{minipage}{\columnwidth}
\centering
{\footnotesize
\setlength{\tabcolsep}{0.5mm}
\begin{tabular}{|c|c|c|c|c|c|}
\hline
\rowcolor{gray!25}\multicolumn{6}{|c|}{EGL-match-Acc ($\delta_z=10$)} \\ \hline
\makebox[3.6em][c]{Neur.$\backslash$Lyr} & 20 & 30 & 40 & 50 & 60 \\ \hline
40 & $1.92\!\times\!10^{4}$ & $1.79\!\times\!10^{7}$ & $3.12\!\times\!10^{8}$ & $8.12\!\times\!10^{10}$ & $8.03\!\times\!10^{13}$ \\ \hline
60 & $3.68\!\times\!10^{4}$ & $3.60\!\times\!10^{6}$ & $3.44\!\times\!10^{9}$ & $1.92\!\times\!10^{11}$ & $3.06\!\times\!10^{13}$ \\ \hline
80 & $9.43\!\times\!10^{3}$ & $3.75\!\times\!10^{6}$ & $5.66\!\times\!10^{8}$ & $1.80\!\times\!10^{11}$ & $1.27\!\times\!10^{13}$ \\ \hline
100 & $9.19\!\times\!10^{4}$ & $8.54\!\times\!10^{6}$ & $5.03\!\times\!10^{8}$ & $1.14\!\times\!10^{11}$ & $1.62\!\times\!10^{13}$ \\ \hline

\rowcolor{gray!25}\multicolumn{6}{|c|}{EGL-match-Acc ($\delta_z=1$)} \\ \hline
\makebox[3.6em][c]{Neur.$\backslash$Lyr} & 20 & 30 & 40 & 50 & 60 \\ \hline
40 & $8.23$ & $2.33\!\times\!10^{4}$ & $2.24\!\times\!10^{6}$ & $0.245$ & $4.33\!\times\!10^{12}$ \\ \hline
60 & $3.02\!\times\!10^{3}$ & $5.21\!\times\!10^{4}$ & $3.11\!\times\!10^{7}$ & $2.06\!\times\!10^{9}$ & $1.52\!\times\!10^{12}$ \\ \hline
80 & $394$ & $5.81\!\times\!10^{4}$ & $1.97\!\times\!10^{7}$ & $4.55\!\times\!10^{7}$ & $6.13\!\times\!10^{11}$ \\ \hline
100 & $183$ & $3.11\!\times\!10^{5}$ & $1.29\!\times\!10^{7}$ & $7.00\!\times\!10^{9}$ & $1.27\!\times\!10^{11}$ \\ \hline
\end{tabular}
}
\captionof{table}{EGL-match estimates for large-scale full-skip ResNNs.}
\end{minipage}\par

\par
\noindent\begin{minipage}{\columnwidth}
\centering
{\footnotesize
\setlength{\tabcolsep}{0.5mm}
\begin{tabular}{|c|c|c|c|c|c|}
\hline
\rowcolor{gray!25}\multicolumn{6}{|c|}{EGL-match-Acc ($\delta_z=0.1$)} \\ \hline
\makebox[3.6em][c]{Neur.$\backslash$Lyr} & 20 & 30 & 40 & 50 & 60 \\ \hline
40 & $0.473$ & $0.331$ & $0.079$ & $0.037$ & $0.0667$ \\ \hline
60 & $1.4$ & $0.424$ & $0.301$ & $0.173$ & $0.0346$ \\ \hline
80 & $0.592$ & $0.264$ & $0.17$ & $0.0687$ & $0.0609$ \\ \hline
100 & $0.978$ & $0.386$ & $0.0848$ & $0.132$ & $0.0116$ \\ \hline

\rowcolor{gray!25}\multicolumn{6}{|c|}{EGL-match-Fast ($\delta_z=10$)} \\ \hline
\makebox[3.6em][c]{Neur.$\backslash$Lyr} & 20 & 30 & 40 & 50 & 60 \\ \hline
40 & $2.34\!\times\!10^{4}$ & $2.21\!\times\!10^{7}$ & $5.70\!\times\!10^{8}$ & $1.19\!\times\!10^{11}$ & $7.69\!\times\!10^{13}$ \\ \hline
60 & $5.24\!\times\!10^{4}$ & $4.34\!\times\!10^{6}$ & $6.04\!\times\!10^{9}$ & $2.29\!\times\!10^{11}$ & $5.23\!\times\!10^{13}$ \\ \hline
80 & $1.27\!\times\!10^{4}$ & $5.28\!\times\!10^{6}$ & $8.67\!\times\!10^{8}$ & $2.16\!\times\!10^{11}$ & $1.74\!\times\!10^{13}$ \\ \hline
100 & $1.23\!\times\!10^{5}$ & $1.05\!\times\!10^{7}$ & $7.14\!\times\!10^{8}$ & $1.75\!\times\!10^{11}$ & $1.92\!\times\!10^{13}$ \\ \hline
\end{tabular}
}
\addtocounter{table}{-1}
\captionof{table}{EGL-match estimates for large-scale full-skip ResNNs (continued).}
\end{minipage}\par

\par
\noindent\begin{minipage}{\columnwidth}
\centering
{\footnotesize
\setlength{\tabcolsep}{0.5mm}
\begin{tabular}{|c|c|c|c|c|c|}
\hline
\rowcolor{gray!25}\multicolumn{6}{|c|}{EGL-match-Fast ($\delta_z=1$)} \\ \hline
\makebox[3.6em][c]{Neur.$\backslash$Lyr} & 20 & 30 & 40 & 50 & 60 \\ \hline
40 & $8.62\!\times\!10^{3}$ & $8.91\!\times\!10^{6}$ & $1.91\!\times\!10^{8}$ & $3.84\!\times\!10^{10}$ & $5.13\!\times\!10^{13}$ \\ \hline
60 & $3.59\!\times\!10^{4}$ & $1.67\!\times\!10^{6}$ & $3.57\!\times\!10^{9}$ & $1.16\!\times\!10^{11}$ & $2.23\!\times\!10^{13}$ \\ \hline
80 & $8.10\!\times\!10^{3}$ & $2.64\!\times\!10^{6}$ & $4.18\!\times\!10^{8}$ & $9.94\!\times\!10^{10}$ & $8.92\!\times\!10^{12}$ \\ \hline
100 & $4.18\!\times\!10^{4}$ & $3.84\!\times\!10^{6}$ & $4.18\!\times\!10^{8}$ & $8.83\!\times\!10^{10}$ & $6.31\!\times\!10^{12}$ \\ \hline

\rowcolor{gray!25}\multicolumn{6}{|c|}{EGL-match-Fast ($\delta_z=0.1$)} \\ \hline
\makebox[3.6em][c]{Neur.$\backslash$Lyr} & 20 & 30 & 40 & 50 & 60 \\ \hline
40 & $4.88$ & $1.41\!\times\!10^{4}$ & $0.0819$ & $0.038$ & $6.49$ \\ \hline
60 & $88.6$ & $51.7$ & $1.82\!\times\!10^{6}$ & $5.57\!\times\!10^{9}$ & $0.166$ \\ \hline
80 & $4.22$ & $6.36\!\times\!10^{4}$ & $0.35$ & $0.691$ & $3.85\!\times\!10^{10}$ \\ \hline
100 & $161$ & $4.96\!\times\!10^{4}$ & $4.81\!\times\!10^{5}$ & $5.81\!\times\!10^{9}$ & $6.01\!\times\!10^{9}$ \\ \hline
\end{tabular}
}
\addtocounter{table}{-1}
\captionof{table}{EGL-match estimates for large-scale full-skip ResNNs (continued).}
\end{minipage}\par

\par
\noindent\begin{minipage}{\columnwidth}
\centering
{\footnotesize
\setlength{\tabcolsep}{0.5mm}
\begin{tabular}{|c|c|c|c|c|c|}
\hline
\rowcolor{gray!25}\multicolumn{6}{|c|}{EGL-match-CF ($\delta_z=10$)} \\ \hline
\makebox[3.6em][c]{Neur.$\backslash$Lyr} & 20 & 30 & 40 & 50 & 60 \\ \hline
40 & $1.27\!\times\!10^{5}$ & $2.10\!\times\!10^{8}$ & $9.65\!\times\!10^{9}$ & $5.87\!\times\!10^{12}$ & $9.37\!\times\!10^{15}$ \\ \hline
60 & $3.06\!\times\!10^{5}$ & $5.41\!\times\!10^{7}$ & $1.54\!\times\!10^{11}$ & $1.44\!\times\!10^{13}$ & $7.29\!\times\!10^{15}$ \\ \hline
80 & $6.78\!\times\!10^{4}$ & $6.61\!\times\!10^{7}$ & $2.18\!\times\!10^{10}$ & $1.90\!\times\!10^{13}$ & $2.54\!\times\!10^{15}$ \\ \hline
100 & $7.03\!\times\!10^{5}$ & $1.40\!\times\!10^{8}$ & $2.05\!\times\!10^{10}$ & $1.10\!\times\!10^{13}$ & $3.49\!\times\!10^{15}$ \\ \hline

\rowcolor{gray!25}\multicolumn{6}{|c|}{EGL-match-CF ($\delta_z=1$)} \\ \hline
\makebox[3.6em][c]{Neur.$\backslash$Lyr} & 20 & 30 & 40 & 50 & 60 \\ \hline
40 & $6.90\!\times\!10^{4}$ & $1.41\!\times\!10^{8}$ & $6.04\!\times\!10^{9}$ & $3.63\!\times\!10^{12}$ & $5.89\!\times\!10^{15}$ \\ \hline
60 & $2.22\!\times\!10^{5}$ & $2.80\!\times\!10^{7}$ & $1.11\!\times\!10^{11}$ & $8.51\!\times\!10^{12}$ & $4.72\!\times\!10^{15}$ \\ \hline
80 & $4.51\!\times\!10^{4}$ & $4.75\!\times\!10^{7}$ & $1.54\!\times\!10^{10}$ & $1.26\!\times\!10^{13}$ & $1.73\!\times\!10^{15}$ \\ \hline
100 & $4.59\!\times\!10^{5}$ & $9.06\!\times\!10^{7}$ & $1.57\!\times\!10^{10}$ & $7.14\!\times\!10^{12}$ & $2.34\!\times\!10^{15}$ \\ \hline

\rowcolor{gray!25}\multicolumn{6}{|c|}{EGL-match-CF ($\delta_z=0.1$)} \\ \hline
\makebox[3.6em][c]{Neur.$\backslash$Lyr} & 20 & 30 & 40 & 50 & 60 \\ \hline
40 & $7.89\!\times\!10^{3}$ & $3.28\!\times\!10^{7}$ & $1.09\!\times\!10^{7}$ & $4.53\!\times\!10^{7}$ & $1.49\!\times\!10^{15}$ \\ \hline
60 & $1.15\!\times\!10^{5}$ & $5.01\!\times\!10^{6}$ & $1.28\!\times\!10^{10}$ & $4.60\!\times\!10^{12}$ & $1.90\!\times\!10^{14}$ \\ \hline
80 & $1.34\!\times\!10^{4}$ & $1.43\!\times\!10^{7}$ & $1.16\!\times\!10^{9}$ & $2.79\!\times\!10^{10}$ & $6.46\!\times\!10^{13}$ \\ \hline
100 & $1.98\!\times\!10^{4}$ & $1.87\!\times\!10^{7}$ & $1.08\!\times\!10^{9}$ & $2.37\!\times\!10^{12}$ & $2.60\!\times\!10^{14}$ \\ \hline
\end{tabular}
}
\addtocounter{table}{-1}
\captionof{table}{EGL-match estimates for large-scale full-skip ResNNs (continued).}
\end{minipage}\par

\section{Complete Experimental Data}
\label{sec:complete-experimental-data}

This section reports the complete raw (unnormalized) Lipschitz estimates and
computation times underlying the experiments in the main paper. Each block
lists the uniform hidden-layer width by row and the network depth by column.
All displayed values are rounded to at most three significant digits,
computation times are reported in seconds, and \texttt{NaN} denotes an
unavailable numerical result.

\subsection{Moderately Sized Identity-Skip ResNNs}
\label{sec:complete-data-identity-skip}

The following tables report the results for the ELU ResNNs with $A=I$, depths in $\{2,5,10,20,30\}$, and hidden-layer widths in $\{20,30,40,50\}$.

\par
\noindent\begin{minipage}{\columnwidth}
\centering
{\small
\setlength{\tabcolsep}{1.2mm}
\begin{tabular}{|c|c|c|c|c|c|}
\hline
\rowcolor{gray!25}\multicolumn{6}{|c|}{Trivial Bounds} \\ \hline
\makebox[5em][c]{Neuron$\backslash$Layer} & 2 & 5 & 10 & 20 & 30 \\ \hline
20 & $1.79$ & $436$ & $5.15\!\times\!10^{3}$ & $1.36\!\times\!10^{7}$ & $4.82\!\times\!10^{11}$ \\ \hline
30 & $3.99$ & $501$ & $3.64\!\times\!10^{3}$ & $3.33\!\times\!10^{7}$ & $2.47\!\times\!10^{11}$ \\ \hline
40 & $10.1$ & $29.5$ & $7.84\!\times\!10^{3}$ & $4.34\!\times\!10^{7}$ & $1.45\!\times\!10^{12}$ \\ \hline
50 & $20.2$ & $76.8$ & $2.80\!\times\!10^{3}$ & $1.10\!\times\!10^{8}$ & $1.44\!\times\!10^{12}$ \\ \hline

\rowcolor{gray!25}\multicolumn{6}{|c|}{LipSDP-Layer-sep} \\ \hline
\makebox[5em][c]{Neuron$\backslash$Layer} & 2 & 5 & 10 & 20 & 30 \\ \hline
20 & $1.5$ & $138$ & $304$ & $2.57\!\times\!10^{4}$ & \texttt{NaN} \\ \hline
30 & $2.95$ & $113$ & $164$ & $6.08\!\times\!10^{4}$ & \texttt{NaN} \\ \hline
40 & $6.25$ & $6.6$ & $421$ & \texttt{NaN} & \texttt{NaN} \\ \hline
50 & $11.8$ & $16.8$ & $137$ & \texttt{NaN} & \texttt{NaN} \\ \hline

\rowcolor{gray!25}\multicolumn{6}{|c|}{LipSDP-Neuron-sep} \\ \hline
\makebox[5em][c]{Neuron$\backslash$Layer} & 2 & 5 & 10 & 20 & 30 \\ \hline
20 & $1.46$ & $86.1$ & $145$ & $6.73\!\times\!10^{3}$ & \texttt{NaN} \\ \hline
30 & $2.68$ & $77$ & $84.3$ & $1.39\!\times\!10^{4}$ & \texttt{NaN} \\ \hline
40 & $5.54$ & $5.07$ & $214$ & $2.08\!\times\!10^{4}$ & \texttt{NaN} \\ \hline
50 & $10.1$ & $12.7$ & $77.4$ & $5.78\!\times\!10^{4}$ & \texttt{NaN} \\ \hline

\rowcolor{gray!25}\multicolumn{6}{|c|}{GLipSDP} \\ \hline
\makebox[5em][c]{Neuron$\backslash$Layer} & 2 & 5 & 10 & 20 & 30 \\ \hline
20 & $1.24$ & $59$ & $108$ & $5.56\!\times\!10^{3}$ & \texttt{NaN} \\ \hline
30 & $2.07$ & $63.9$ & $54.8$ & $9.23\!\times\!10^{3}$ & \texttt{NaN} \\ \hline
40 & $3.91$ & $3.69$ & $131$ & $1.62\!\times\!10^{4}$ & \texttt{NaN} \\ \hline
50 & $7.07$ & $9.19$ & $59.4$ & \texttt{NaN} & \texttt{NaN} \\ \hline
\end{tabular}
}
\captionof{table}{Raw Lipschitz estimates for moderately sized identity-skip ResNNs. The sampled lower bound is a lower bound on the true local Lipschitz constant, and all other entries are certified upper bounds.}
\label{tbl:identity-raw-estimates}
\end{minipage}\par

\par
\noindent\begin{minipage}{\columnwidth}
\centering
{\small
\setlength{\tabcolsep}{1.2mm}
\begin{tabular}{|c|c|c|c|c|c|}
\hline
\rowcolor{gray!25}\multicolumn{6}{|c|}{LipLT} \\ \hline
\makebox[5em][c]{Neuron$\backslash$Layer} & 2 & 5 & 10 & 20 & 30 \\ \hline
20 & $1.41$ & $123$ & $583$ & $1.93\!\times\!10^{5}$ & $9.53\!\times\!10^{8}$ \\ \hline
30 & $2.69$ & $163$ & $345$ & $4.02\!\times\!10^{5}$ & $4.90\!\times\!10^{8}$ \\ \hline
40 & $5.57$ & $8.32$ & $761$ & $5.44\!\times\!10^{5}$ & $3.40\!\times\!10^{9}$ \\ \hline
50 & $9.99$ & $22.3$ & $321$ & $1.54\!\times\!10^{6}$ & $2.09\!\times\!10^{9}$ \\ \hline

\rowcolor{gray!25}\multicolumn{6}{|c|}{EGL-Acc-sep ($\delta_z=10$)} \\ \hline
\makebox[5em][c]{Neuron$\backslash$Layer} & 2 & 5 & 10 & 20 & 30 \\
\hline
\end{tabular}
}
\addtocounter{table}{-1}
\captionof{table}{Raw Lipschitz estimates for moderately sized identity-skip ResNNs (continued).}
\end{minipage}\par

\par
\noindent\begin{minipage}{\columnwidth}
\centering
{\small
\setlength{\tabcolsep}{1.2mm}
\begin{tabular}{|c|c|c|c|c|c|}
\hline
\rowcolor{gray!25}\multicolumn{6}{|c|}{{Ours-Fast} ($\delta_z=10$)} \\ \hline
\makebox[5em][c]{Neuron$\backslash$Layer} & 2 & 5 & 10 & 20 & 30 \\ \hline
20 & $1.19$ & $83.2$ & $276$ & $1.27\!\times\!10^{3}$ & $5.90\!\times\!10^{3}$ \\ \hline
30 & $2.13$ & $85.2$ & $109$ & $1.94\!\times\!10^{3}$ & $6.09\!\times\!10^{3}$ \\ \hline
40 & $3.47$ & $4.96$ & $341$ & $1.29\!\times\!10^{3}$ & $9.53\!\times\!10^{3}$ \\ \hline
50 & $6.15$ & $13.9$ & $106$ & $2.11\!\times\!10^{3}$ & $4.04\!\times\!10^{3}$ \\ \hline

\rowcolor{gray!25}\multicolumn{6}{|c|}{{Ours-CF} ($\delta_z=10$)} \\ \hline
\makebox[5em][c]{Neuron$\backslash$Layer} & 2 & 5 & 10 & 20 & 30 \\
\hline
\end{tabular}
}
\addtocounter{table}{-1}
\captionof{table}{Raw Lipschitz estimates for moderately sized identity-skip ResNNs (continued).}
\end{minipage}\par

\par
\noindent\begin{minipage}{\columnwidth}
\centering
{\small
\setlength{\tabcolsep}{1.2mm}
\begin{tabular}{|c|c|c|c|c|c|}
\hline
\rowcolor{gray!25}\multicolumn{6}{|c|}{{Ours-CF} ($\delta_z=1$)} \\ \hline
\makebox[5em][c]{Neuron$\backslash$Layer} & 2 & 5 & 10 & 20 & 30 \\ \hline
20 & $1.48$ & $68.2$ & $272$ & $7.03\!\times\!10^{4}$ & $1.43\!\times\!10^{8}$ \\ \hline
30 & $2.28$ & $66.6$ & $183$ & $1.27\!\times\!10^{5}$ & $8.97\!\times\!10^{7}$ \\ \hline
40 & $4.52$ & $4.87$ & $367$ & $1.56\!\times\!10^{5}$ & $7.92\!\times\!10^{8}$ \\ \hline
50 & $10$ & $10.9$ & $170$ & $5.05\!\times\!10^{5}$ & $5.10\!\times\!10^{8}$ \\ \hline

\rowcolor{gray!25}\multicolumn{6}{|c|}{EGL-Acc-sep ($\delta_z=0.1$)} \\ \hline
\makebox[5em][c]{Neuron$\backslash$Layer} & 2 & 5 & 10 & 20 & 30 \\
\hline
\end{tabular}
}
\addtocounter{table}{-1}
\captionof{table}{Raw Lipschitz estimates for moderately sized identity-skip ResNNs (continued).}
\end{minipage}\par

\par
\noindent\begin{minipage}{\columnwidth}
\centering
{\small
\setlength{\tabcolsep}{1.2mm}
\begin{tabular}{|c|c|c|c|c|c|}
\hline
\rowcolor{gray!25}\multicolumn{6}{|c|}{Sampled Lower Bound ($\delta_z=10$)} \\ \hline
\makebox[5em][c]{Neuron$\backslash$Layer} & 2 & 5 & 10 & 20 & 30 \\ \hline
20 & $1.11$ & $15.7$ & $3.36$ & $3.97$ & $2.1$ \\ \hline
30 & $1.86$ & $7.03$ & $3.13$ & $1.64$ & $2.84$ \\ \hline
40 & $2.18$ & $1.54$ & $4.15$ & $2.4$ & $7.88$ \\ \hline
50 & $3.65$ & $2.43$ & $1.85$ & $5.19$ & $10.7$ \\ \hline

\rowcolor{gray!25}\multicolumn{6}{|c|}{Sampled Lower Bound ($\delta_z=1$)} \\ \hline
\makebox[5em][c]{Neuron$\backslash$Layer} & 2 & 5 & 10 & 20 & 30 \\ \hline
20 & $1.1$ & $5.93$ & $1.4$ & $2.09$ & $1.17$ \\ \hline
30 & $1.82$ & $3.51$ & $1.9$ & $1.12$ & $1.43$ \\ \hline
40 & $1.79$ & $1.44$ & $1.89$ & $1.46$ & $1.6$ \\ \hline
50 & $3.21$ & $1.97$ & $1.52$ & $3.15$ & $4.32$ \\ \hline

\rowcolor{gray!25}\multicolumn{6}{|c|}{Sampled Lower Bound ($\delta_z=0.1$)} \\ \hline
\makebox[5em][c]{Neuron$\backslash$Layer} & 2 & 5 & 10 & 20 & 30 \\ \hline
20 & $1.09$ & $5.46$ & $1.37$ & $1.7$ & $1.15$ \\ \hline
30 & $1.82$ & $3.42$ & $1.82$ & $1.11$ & $1.4$ \\ \hline
40 & $1.78$ & $1.36$ & $1.79$ & $1.36$ & $1.56$ \\ \hline
50 & $3.19$ & $1.84$ & $1.43$ & $2.78$ & $3.88$ \\ \hline
\end{tabular}
}
\addtocounter{table}{-1}
\captionof{table}{Raw Lipschitz estimates for moderately sized identity-skip ResNNs (continued).}
\end{minipage}\par

\par
\noindent\begin{minipage}{\columnwidth}
\centering
{\small
\setlength{\tabcolsep}{1.2mm}
\begin{tabular}{|c|c|c|c|c|c|}
\hline
\rowcolor{gray!25}\multicolumn{6}{|c|}{LipSDP-Layer-sep} \\ \hline
\makebox[5em][c]{Neuron$\backslash$Layer} & 2 & 5 & 10 & 20 & 30 \\ \hline
20 & $1.15$ & $0.533$ & $0.908$ & $3.82$ & \texttt{NaN} \\ \hline
30 & $0.328$ & $0.525$ & $1.38$ & $13.7$ & \texttt{NaN} \\ \hline
40 & $0.297$ & $0.865$ & $2.84$ & \texttt{NaN} & \texttt{NaN} \\ \hline
50 & $0.311$ & $1.03$ & $4.73$ & \texttt{NaN} & \texttt{NaN} \\ \hline

\rowcolor{gray!25}\multicolumn{6}{|c|}{LipSDP-Neuron-sep} \\ \hline
\makebox[5em][c]{Neuron$\backslash$Layer} & 2 & 5 & 10 & 20 & 30 \\ \hline
20 & $0.447$ & $0.311$ & $1.32$ & $8.38$ & \texttt{NaN} \\ \hline
30 & $0.225$ & $0.655$ & $2.98$ & $26.3$ & \texttt{NaN} \\ \hline
40 & $0.226$ & $1.23$ & $6.01$ & $73.9$ & \texttt{NaN} \\ \hline
50 & $0.26$ & $1.73$ & $17.5$ & $105$ & \texttt{NaN} \\ \hline
\end{tabular}
}
\captionof{table}{Computation times for moderately sized identity-skip ResNNs.}
\end{minipage}\par

\par
\noindent\begin{minipage}{\columnwidth}
\centering
{\small
\setlength{\tabcolsep}{1.2mm}
\begin{tabular}{|c|c|c|c|c|c|}
\hline
\rowcolor{gray!25}\multicolumn{6}{|c|}{GLipSDP} \\ \hline
\makebox[5em][c]{Neuron$\backslash$Layer} & 2 & 5 & 10 & 20 & 30 \\ \hline
20 & $0.122$ & $0.303$ & $1.27$ & $8.38$ & \texttt{NaN} \\ \hline
30 & $0.0551$ & $0.584$ & $3.1$ & $27$ & \texttt{NaN} \\ \hline
40 & $0.076$ & $0.99$ & $6.52$ & $62.5$ & \texttt{NaN} \\ \hline
50 & $0.0907$ & $1.79$ & $9.03$ & \texttt{NaN} & \texttt{NaN} \\ \hline

\rowcolor{gray!25}\multicolumn{6}{|c|}{LipLT} \\ \hline
\makebox[5em][c]{Neuron$\backslash$Layer} & 2 & 5 & 10 & 20 & 30 \\ \hline
20 & $0.00201$ & $0.00411$ & $0.00252$ & $0.00952$ & $0.0193$ \\ \hline
30 & $0.00128$ & $0.0027$ & $0.00571$ & $0.0239$ & $0.0476$ \\ \hline
40 & $0.00327$ & $0.00113$ & $0.00478$ & $0.0203$ & $0.0441$ \\ \hline
50 & $0.000443$ & $0.00156$ & $0.00553$ & $0.0206$ & $0.0463$ \\ \hline

\rowcolor{gray!25}\multicolumn{6}{|c|}{EGL-Acc-sep ($\delta_z=10$)} \\ \hline
\makebox[5em][c]{Neuron$\backslash$Layer} & 2 & 5 & 10 & 20 & 30 \\ \hline
20 & $0.328$ & $1.82$ & $3.61$ & $7.74$ & $12.5$ \\ \hline
30 & $0.345$ & $2.49$ & $5.02$ & $9.85$ & $16.2$ \\ \hline
40 & $0.62$ & $3.87$ & $7.02$ & $15.7$ & $22.8$ \\ \hline
50 & $0.568$ & $4.45$ & $10.4$ & $22.2$ & $32.3$ \\ \hline
\end{tabular}
}
\addtocounter{table}{-1}
\captionof{table}{Computation times for moderately sized identity-skip ResNNs (continued).}
\end{minipage}\par

\par
\noindent\begin{minipage}{\columnwidth}
\centering
{\small
\setlength{\tabcolsep}{1.2mm}
\begin{tabular}{|c|c|c|c|c|c|}
\hline
\rowcolor{gray!25}\multicolumn{6}{|c|}{EGL-Fast-sep ($\delta_z=10$)} \\ \hline
\makebox[5em][c]{Neuron$\backslash$Layer} & 2 & 5 & 10 & 20 & 30 \\ \hline
20 & $0.318$ & $1.84$ & $3.37$ & $7.95$ & $10.2$ \\ \hline
30 & $0.307$ & $1.82$ & $4.43$ & $9.8$ & $13.6$ \\ \hline
40 & $0.452$ & $2.39$ & $7.04$ & $14.5$ & $19.9$ \\ \hline
50 & $0.434$ & $2.91$ & $8.54$ & $17.8$ & $31.8$ \\ \hline

\rowcolor{gray!25}\multicolumn{6}{|c|}{EGL-CF-sep ($\delta_z=10$)} \\ \hline
\makebox[5em][c]{Neuron$\backslash$Layer} & 2 & 5 & 10 & 20 & 30 \\ \hline
20 & $7.16\!\times\!10^{-3}$ & $0.0227$ & $0.0335$ & $0.0539$ & $0.0938$ \\ \hline
30 & $7.68\!\times\!10^{-3}$ & $0.0267$ & $0.0582$ & $0.0881$ & $0.145$ \\ \hline
40 & $9.73\!\times\!10^{-3}$ & $0.0328$ & $0.0798$ & $0.179$ & $0.2$ \\ \hline
50 & $8.04\!\times\!10^{-3}$ & $0.0399$ & $0.0828$ & $0.206$ & $0.2$ \\ \hline

\rowcolor{gray!25}\multicolumn{6}{|c|}{{Ours-Acc} ($\delta_z=10$)} \\ \hline
\makebox[5em][c]{Neuron$\backslash$Layer} & 2 & 5 & 10 & 20 & 30 \\ \hline
20 & $2.16$ & $3.57$ & $4.44$ & $11.5$ & $17.7$ \\ \hline
30 & $1.38$ & $5.06$ & $8.76$ & $12.7$ & $17$ \\ \hline
40 & $1.59$ & $3.45$ & $7.32$ & $14.8$ & $19.9$ \\ \hline
50 & $1.65$ & $4.01$ & $8.64$ & $18.7$ & $24.5$ \\ \hline
\end{tabular}
}
\addtocounter{table}{-1}
\captionof{table}{Computation times for moderately sized identity-skip ResNNs (continued).}
\end{minipage}\par

\par
\noindent\begin{minipage}{\columnwidth}
\centering
{\small
\setlength{\tabcolsep}{1.2mm}
\begin{tabular}{|c|c|c|c|c|c|}
\hline
\rowcolor{gray!25}\multicolumn{6}{|c|}{{Ours-Fast} ($\delta_z=10$)} \\ \hline
\makebox[5em][c]{Neuron$\backslash$Layer} & 2 & 5 & 10 & 20 & 30 \\ \hline
20 & $0.55$ & $1.83$ & $3.67$ & $8.47$ & $10.9$ \\ \hline
30 & $0.484$ & $2.14$ & $3.97$ & $8.43$ & $14.4$ \\ \hline
40 & $0.596$ & $2.56$ & $6.41$ & $10.4$ & $14.2$ \\ \hline
50 & $0.538$ & $2.22$ & $6.7$ & $9.79$ & $16.3$ \\ \hline

\rowcolor{gray!25}\multicolumn{6}{|c|}{{Ours-CF} ($\delta_z=10$)} \\ \hline
\makebox[5em][c]{Neuron$\backslash$Layer} & 2 & 5 & 10 & 20 & 30 \\ \hline
20 & $0.15$ & $0.147$ & $0.142$ & $0.169$ & $0.195$ \\ \hline
30 & $0.133$ & $0.14$ & $0.149$ & $0.197$ & $0.196$ \\ \hline
40 & $0.146$ & $0.145$ & $0.176$ & $0.219$ & $0.215$ \\ \hline
50 & $0.127$ & $0.143$ & $0.169$ & $0.202$ & $0.22$ \\ \hline
\end{tabular}
}
\addtocounter{table}{-1}
\captionof{table}{Computation times for moderately sized identity-skip ResNNs (continued).}
\end{minipage}\par

\par
\noindent\begin{minipage}{\columnwidth}
\centering
{\small
\setlength{\tabcolsep}{1.2mm}
\begin{tabular}{|c|c|c|c|c|c|}
\hline
\rowcolor{gray!25}\multicolumn{6}{|c|}{EGL-Acc-sep ($\delta_z=1$)} \\ \hline
\makebox[5em][c]{Neuron$\backslash$Layer} & 2 & 5 & 10 & 20 & 30 \\ \hline
20 & $0.398$ & $1.59$ & $3.48$ & $7$ & $11.2$ \\ \hline
30 & $0.456$ & $1.68$ & $4.23$ & $10.4$ & $13.1$ \\ \hline
40 & $0.545$ & $2.32$ & $5.48$ & $11.5$ & $20.8$ \\ \hline
50 & $0.527$ & $2.81$ & $6.91$ & $17$ & $27.3$ \\ \hline

\rowcolor{gray!25}\multicolumn{6}{|c|}{EGL-Fast-sep ($\delta_z=1$)} \\ \hline
\makebox[5em][c]{Neuron$\backslash$Layer} & 2 & 5 & 10 & 20 & 30 \\ \hline
20 & $0.304$ & $1.56$ & $2.89$ & $6.58$ & $10.3$ \\ \hline
30 & $0.293$ & $1.61$ & $3.84$ & $8.63$ & $12.7$ \\ \hline
40 & $0.402$ & $1.85$ & $4.71$ & $10.8$ & $15.8$ \\ \hline
50 & $0.397$ & $2.18$ & $5.44$ & $14.5$ & $21.3$ \\ \hline
\end{tabular}
}
\addtocounter{table}{-1}
\captionof{table}{Computation times for moderately sized identity-skip ResNNs (continued).}
\end{minipage}\par

\par
\noindent\begin{minipage}{\columnwidth}
\centering
{\small
\setlength{\tabcolsep}{1.2mm}
\begin{tabular}{|c|c|c|c|c|c|}
\hline
\rowcolor{gray!25}\multicolumn{6}{|c|}{EGL-CF-sep ($\delta_z=1$)} \\ \hline
\makebox[5em][c]{Neuron$\backslash$Layer} & 2 & 5 & 10 & 20 & 30 \\ \hline
20 & $4.93\!\times\!10^{-3}$ & $0.0125$ & $0.0272$ & $0.035$ & $0.0593$ \\ \hline
30 & $5.65\!\times\!10^{-3}$ & $0.0166$ & $0.0427$ & $0.0623$ & $0.0864$ \\ \hline
40 & $6.21\!\times\!10^{-3}$ & $0.0226$ & $0.0504$ & $0.117$ & $0.144$ \\ \hline
50 & $5.74\!\times\!10^{-3}$ & $0.0225$ & $0.0466$ & $0.14$ & $0.169$ \\ \hline

\rowcolor{gray!25}\multicolumn{6}{|c|}{{Ours-Acc} ($\delta_z=1$)} \\ \hline
\makebox[5em][c]{Neuron$\backslash$Layer} & 2 & 5 & 10 & 20 & 30 \\ \hline
20 & $0.581$ & $2.45$ & $3.98$ & $8.22$ & $16.5$ \\ \hline
30 & $0.589$ & $2.45$ & $4.79$ & $10.2$ & $21.4$ \\ \hline
40 & $1.02$ & $2.66$ & $6.19$ & $14.6$ & $21.1$ \\ \hline
50 & $1.14$ & $3.22$ & $8.33$ & $18$ & $27.6$ \\ \hline
\end{tabular}
}
\addtocounter{table}{-1}
\captionof{table}{Computation times for moderately sized identity-skip ResNNs (continued).}
\end{minipage}\par

\par
\noindent\begin{minipage}{\columnwidth}
\centering
{\small
\setlength{\tabcolsep}{1.2mm}
\begin{tabular}{|c|c|c|c|c|c|}
\hline
\rowcolor{gray!25}\multicolumn{6}{|c|}{{Ours-Fast} ($\delta_z=1$)} \\ \hline
\makebox[5em][c]{Neuron$\backslash$Layer} & 2 & 5 & 10 & 20 & 30 \\ \hline
20 & $0.75$ & $1.68$ & $4.25$ & $9.74$ & $11.7$ \\ \hline
30 & $0.608$ & $1.84$ & $4.12$ & $8.69$ & $19.1$ \\ \hline
40 & $0.621$ & $3.6$ & $4.48$ & $9.44$ & $15.3$ \\ \hline
50 & $0.512$ & $3.25$ & $5.33$ & $14.8$ & $30.4$ \\ \hline

\rowcolor{gray!25}\multicolumn{6}{|c|}{{Ours-CF} ($\delta_z=1$)} \\ \hline
\makebox[5em][c]{Neuron$\backslash$Layer} & 2 & 5 & 10 & 20 & 30 \\ \hline
20 & $0.288$ & $0.305$ & $0.332$ & $0.275$ & $0.39$ \\ \hline
30 & $0.265$ & $0.34$ & $0.269$ & $0.232$ & $0.47$ \\ \hline
40 & $0.284$ & $0.307$ & $0.291$ & $0.348$ & $0.498$ \\ \hline
50 & $0.273$ & $0.306$ & $0.255$ & $0.358$ & $0.511$ \\ \hline
\end{tabular}
}
\addtocounter{table}{-1}
\captionof{table}{Computation times for moderately sized identity-skip ResNNs (continued).}
\end{minipage}\par

\par
\noindent\begin{minipage}{\columnwidth}
\centering
{\small
\setlength{\tabcolsep}{1.2mm}
\begin{tabular}{|c|c|c|c|c|c|}
\hline
\rowcolor{gray!25}\multicolumn{6}{|c|}{EGL-Acc-sep ($\delta_z=0.1$)} \\ \hline
\makebox[5em][c]{Neuron$\backslash$Layer} & 2 & 5 & 10 & 20 & 30 \\ \hline
20 & $0.676$ & $2.02$ & $6.75$ & $6.83$ & $10.3$ \\ \hline
30 & $0.383$ & $1.75$ & $5.6$ & $9.27$ & $14.9$ \\ \hline
40 & $0.411$ & $2.25$ & $5.75$ & $10.5$ & $16.2$ \\ \hline
50 & $0.478$ & $2.7$ & $7.17$ & $12.6$ & $20.1$ \\ \hline

\rowcolor{gray!25}\multicolumn{6}{|c|}{EGL-Fast-sep ($\delta_z=0.1$)} \\ \hline
\makebox[5em][c]{Neuron$\backslash$Layer} & 2 & 5 & 10 & 20 & 30 \\ \hline
20 & $0.332$ & $2.04$ & $3$ & $7.38$ & $9.82$ \\ \hline
30 & $0.308$ & $2.04$ & $3.55$ & $9.99$ & $11.5$ \\ \hline
40 & $0.405$ & $2.16$ & $4.37$ & $9.27$ & $14.3$ \\ \hline
50 & $0.402$ & $2.03$ & $5.35$ & $10.1$ & $18$ \\ \hline

\rowcolor{gray!25}\multicolumn{6}{|c|}{EGL-CF-sep ($\delta_z=0.1$)} \\ \hline
\makebox[5em][c]{Neuron$\backslash$Layer} & 2 & 5 & 10 & 20 & 30 \\ \hline
20 & $5.81\!\times\!10^{-3}$ & $0.0125$ & $0.0259$ & $0.0357$ & $0.0606$ \\ \hline
30 & $5.52\!\times\!10^{-3}$ & $0.0175$ & $0.0506$ & $0.0631$ & $0.115$ \\ \hline
40 & $6.21\!\times\!10^{-3}$ & $0.0222$ & $0.0513$ & $0.0969$ & $0.201$ \\ \hline
50 & $5.96\!\times\!10^{-3}$ & $0.0251$ & $0.0463$ & $0.108$ & $0.247$ \\ \hline

\rowcolor{gray!25}\multicolumn{6}{|c|}{{Ours-Acc} ($\delta_z=0.1$)} \\ \hline
\makebox[5em][c]{Neuron$\backslash$Layer} & 2 & 5 & 10 & 20 & 30 \\ \hline
20 & $1.49$ & $1.37$ & $3.93$ & $8.66$ & $12$ \\ \hline
30 & $0.403$ & $2.46$ & $4.82$ & $10$ & $14.9$ \\ \hline
40 & $0.516$ & $2.95$ & $5.73$ & $11.9$ & $19.4$ \\ \hline
50 & $0.645$ & $3.36$ & $7.71$ & $17.9$ & $27.6$ \\ \hline
\end{tabular}
}
\addtocounter{table}{-1}
\captionof{table}{Computation times for moderately sized identity-skip ResNNs (continued).}
\end{minipage}\par

\par
\noindent\begin{minipage}{\columnwidth}
\centering
{\small
\setlength{\tabcolsep}{1.2mm}
\begin{tabular}{|c|c|c|c|c|c|}
\hline
\rowcolor{gray!25}\multicolumn{6}{|c|}{{Ours-Fast} ($\delta_z=0.1$)} \\ \hline
\makebox[5em][c]{Neuron$\backslash$Layer} & 2 & 5 & 10 & 20 & 30 \\ \hline
20 & $0.592$ & $1.7$ & $3.42$ & $7.31$ & $11.2$ \\ \hline
30 & $0.592$ & $1.73$ & $3.67$ & $8.1$ & $14.4$ \\ \hline
40 & $0.593$ & $2.01$ & $4.05$ & $8.32$ & $13.4$ \\ \hline
50 & $0.563$ & $2.65$ & $4.53$ & $9.43$ & $14.2$ \\ \hline

\rowcolor{gray!25}\multicolumn{6}{|c|}{{Ours-CF} ($\delta_z=0.1$)} \\ \hline
\makebox[5em][c]{Neuron$\backslash$Layer} & 2 & 5 & 10 & 20 & 30 \\ \hline
20 & $0.154$ & $0.156$ & $0.188$ & $0.186$ & $0.199$ \\ \hline
30 & $0.153$ & $0.142$ & $0.174$ & $0.184$ & $0.2$ \\ \hline
40 & $0.141$ & $0.149$ & $0.197$ & $0.201$ & $0.227$ \\ \hline
50 & $0.139$ & $0.171$ & $0.185$ & $0.198$ & $0.253$ \\ \hline
\end{tabular}
}
\addtocounter{table}{-1}
\captionof{table}{Computation times for moderately sized identity-skip ResNNs (continued).}
\end{minipage}\par

\subsection{Large-Scale Full-Skip ResNNs}
\label{sec:complete-data-full-skip}

The following tables report the results for the LeakyReLU ResNNs with a fully random skip matrix $A$, depths in $\{20,30,40,50,60\}$, and uniform hidden-layer widths in $\{40,60,80,100\}$.

\par
\noindent\begin{minipage}{\columnwidth}
\centering
{\small
\setlength{\tabcolsep}{0.1mm}
\begin{tabular}{|c|c|c|c|c|c|}
\hline
\rowcolor{gray!25}\multicolumn{6}{|c|}{Trivial Bounds} \\ \hline
\makebox[5em][c]{Neur.$\backslash$Lyr} & 20 & 30 & 40 & 50 & 60 \\ \hline
40 & $1.64\!\times\!10^{7}$ & $2.29\!\times\!10^{11}$ & $1.32\!\times\!10^{14}$ & $9.96\!\times\!10^{17}$ & $1.73\!\times\!10^{22}$ \\ \hline
60 & $4.53\!\times\!10^{7}$ & $6.23\!\times\!10^{10}$ & $2.76\!\times\!10^{15}$ & $2.60\!\times\!10^{18}$ & $1.78\!\times\!10^{22}$ \\ \hline
80 & $8.86\!\times\!10^{6}$ & $1.09\!\times\!10^{11}$ & $3.85\!\times\!10^{14}$ & $4.72\!\times\!10^{18}$ & $7.81\!\times\!10^{21}$ \\ \hline
100 & $8.79\!\times\!10^{7}$ & $2.17\!\times\!10^{11}$ & $3.69\!\times\!10^{14}$ & $2.86\!\times\!10^{18}$ & $8.80\!\times\!10^{21}$ \\ \hline

\rowcolor{gray!25}\multicolumn{6}{|c|}{LipLT} \\ \hline
\makebox[5em][c]{Neur.$\backslash$Lyr} & 20 & 30 & 40 & 50 & 60 \\ \hline
40 & $1.88\!\times\!10^{5}$ & $5.88\!\times\!10^{8}$ & $4.02\!\times\!10^{10}$ & $2.58\!\times\!10^{13}$ & $6.22\!\times\!10^{16}$ \\ \hline
60 & $5.89\!\times\!10^{5}$ & $1.32\!\times\!10^{8}$ & $5.36\!\times\!10^{11}$ & $8.62\!\times\!10^{13}$ & $5.60\!\times\!10^{16}$ \\ \hline
80 & $1.39\!\times\!10^{5}$ & $1.99\!\times\!10^{8}$ & $8.86\!\times\!10^{10}$ & $1.08\!\times\!10^{14}$ & $2.55\!\times\!10^{16}$ \\ \hline
100 & $1.38\!\times\!10^{6}$ & $3.89\!\times\!10^{8}$ & $8.73\!\times\!10^{10}$ & $7.19\!\times\!10^{13}$ & $3.22\!\times\!10^{16}$ \\ \hline
\end{tabular}
}
\captionof{table}{Raw Lipschitz estimates for large-scale full-skip ResNNs. The sampled lower bound is a lower bound on the true local Lipschitz constant, and all other entries are certified upper bounds.}
\end{minipage}\par

\par
\noindent\begin{minipage}{\columnwidth}
\centering
{\small
\setlength{\tabcolsep}{0.1mm}
\begin{tabular}{|c|c|c|c|c|c|}
\hline
\rowcolor{gray!25}\multicolumn{6}{|c|}{EGL-Acc-sep ($\delta_z=10$)} \\ \hline
\makebox[5em][c]{Neur.$\backslash$Lyr} & 20 & 30 & 40 & 50 & 60 \\ \hline
40 & $2.68\!\times\!10^{4}$ & $3.58\!\times\!10^{7}$ & $1.50\!\times\!10^{9}$ & $1.11\!\times\!10^{12}$ & $1.75\!\times\!10^{15}$ \\ \hline
60 & $4.31\!\times\!10^{4}$ & $3.35\!\times\!10^{6}$ & $1.92\!\times\!10^{10}$ & $1.87\!\times\!10^{12}$ & $9.02\!\times\!10^{14}$ \\ \hline
80 & $1.09\!\times\!10^{4}$ & $7.65\!\times\!10^{6}$ & $4.12\!\times\!10^{9}$ & $3.78\!\times\!10^{12}$ & $3.92\!\times\!10^{14}$ \\ \hline
100 & $1.08\!\times\!10^{5}$ & $1.80\!\times\!10^{7}$ & $2.62\!\times\!10^{9}$ & $2.32\!\times\!10^{12}$ & $3.72\!\times\!10^{14}$ \\ \hline

\rowcolor{gray!25}\multicolumn{6}{|c|}{EGL-Fast-sep ($\delta_z=10$)} \\ \hline
\makebox[5em][c]{Neur.$\backslash$Lyr} & 20 & 30 & 40 & 50 & 60 \\ \hline
40 & $2.40\!\times\!10^{4}$ & $1.11\!\times\!10^{7}$ & $2.72\!\times\!10^{9}$ & $1.84\!\times\!10^{12}$ & $1.80\!\times\!10^{15}$ \\ \hline
60 & $6.58\!\times\!10^{4}$ & $9.46\!\times\!10^{6}$ & $3.76\!\times\!10^{10}$ & $2.73\!\times\!10^{12}$ & $1.51\!\times\!10^{15}$ \\ \hline
80 & $1.37\!\times\!10^{4}$ & $1.30\!\times\!10^{7}$ & $4.06\!\times\!10^{9}$ & $2.80\!\times\!10^{12}$ & $5.01\!\times\!10^{14}$ \\ \hline
100 & $1.41\!\times\!10^{5}$ & $2.99\!\times\!10^{6}$ & $3.84\!\times\!10^{9}$ & $2.31\!\times\!10^{12}$ & $5.83\!\times\!10^{14}$ \\ \hline
\end{tabular}
}
\addtocounter{table}{-1}
\captionof{table}{Raw Lipschitz estimates for large-scale full-skip ResNNs (continued).}
\end{minipage}\par

\par
\noindent\begin{minipage}{\columnwidth}
\centering
{\small
\setlength{\tabcolsep}{0.1mm}
\begin{tabular}{|c|c|c|c|c|c|}
\hline
\rowcolor{gray!25}\multicolumn{6}{|c|}{EGL-CF-sep ($\delta_z=10$)} \\ \hline
\makebox[5em][c]{Neur.$\backslash$Lyr} & 20 & 30 & 40 & 50 & 60 \\ \hline
40 & $1.27\!\times\!10^{5}$ & $2.10\!\times\!10^{8}$ & $9.65\!\times\!10^{9}$ & $5.87\!\times\!10^{12}$ & $9.37\!\times\!10^{15}$ \\ \hline
60 & $3.06\!\times\!10^{5}$ & $5.41\!\times\!10^{7}$ & $1.54\!\times\!10^{11}$ & $1.44\!\times\!10^{13}$ & $7.29\!\times\!10^{15}$ \\ \hline
80 & $6.78\!\times\!10^{4}$ & $6.61\!\times\!10^{7}$ & $2.18\!\times\!10^{10}$ & $1.90\!\times\!10^{13}$ & $2.54\!\times\!10^{15}$ \\ \hline
100 & $7.03\!\times\!10^{5}$ & $1.40\!\times\!10^{8}$ & $2.05\!\times\!10^{10}$ & $1.10\!\times\!10^{13}$ & $3.49\!\times\!10^{15}$ \\ \hline

\rowcolor{gray!25}\multicolumn{6}{|c|}{{Ours-Acc} ($\delta_z=10$)} \\ \hline
\makebox[5em][c]{Neur.$\backslash$Lyr} & 20 & 30 & 40 & 50 & 60 \\
\hline
\end{tabular}
}
\addtocounter{table}{-1}
\captionof{table}{Raw Lipschitz estimates for large-scale full-skip ResNNs (continued).}
\end{minipage}\par

\par
\noindent\begin{minipage}{\columnwidth}
\centering
{\small
\setlength{\tabcolsep}{0.1mm}
\begin{tabular}{|c|c|c|c|c|c|}
\hline
\rowcolor{gray!25}\multicolumn{6}{|c|}{EGL-Acc-sep ($\delta_z=1$)} \\ \hline
\makebox[5em][c]{Neur.$\backslash$Lyr} & 20 & 30 & 40 & 50 & 60 \\ \hline
40 & $670$ & $7.90\!\times\!10^{4}$ & $5.42\!\times\!10^{6}$ & $5.08\!\times\!10^{8}$ & $1.17\!\times\!10^{14}$ \\ \hline
60 & $8.48\!\times\!10^{3}$ & $1.61\!\times\!10^{6}$ & $4.81\!\times\!10^{7}$ & $8.35\!\times\!10^{10}$ & $4.62\!\times\!10^{13}$ \\ \hline
80 & $1.63\!\times\!10^{3}$ & $3.50\!\times\!10^{5}$ & $1.59\!\times\!10^{8}$ & $5.48\!\times\!10^{10}$ & $4.59\!\times\!10^{13}$ \\ \hline
100 & $3.73\!\times\!10^{3}$ & $2.47\!\times\!10^{6}$ & $1.52\!\times\!10^{9}$ & $1.23\!\times\!10^{11}$ & $3.81\!\times\!10^{12}$ \\ \hline

\rowcolor{gray!25}\multicolumn{6}{|c|}{EGL-Fast-sep ($\delta_z=1$)} \\ \hline
\makebox[5em][c]{Neur.$\backslash$Lyr} & 20 & 30 & 40 & 50 & 60 \\ \hline
40 & $8.15\!\times\!10^{3}$ & $2.49\!\times\!10^{7}$ & $7.90\!\times\!10^{8}$ & $2.73\!\times\!10^{11}$ & $1.10\!\times\!10^{15}$ \\ \hline
60 & $4.52\!\times\!10^{4}$ & $2.66\!\times\!10^{6}$ & $5.98\!\times\!10^{10}$ & $1.36\!\times\!10^{12}$ & $6.33\!\times\!10^{14}$ \\ \hline
80 & $8.20\!\times\!10^{3}$ & $6.48\!\times\!10^{6}$ & $1.69\!\times\!10^{9}$ & $1.04\!\times\!10^{12}$ & $2.25\!\times\!10^{14}$ \\ \hline
100 & $3.44\!\times\!10^{4}$ & $1.49\!\times\!10^{7}$ & $1.91\!\times\!10^{9}$ & $1.51\!\times\!10^{12}$ & $1.36\!\times\!10^{14}$ \\ \hline
\end{tabular}
}
\addtocounter{table}{-1}
\captionof{table}{Raw Lipschitz estimates for large-scale full-skip ResNNs (continued).}
\end{minipage}\par

\par
\noindent\begin{minipage}{\columnwidth}
\centering
{\small
\setlength{\tabcolsep}{0.1mm}
\begin{tabular}{|c|c|c|c|c|c|}
\hline
\rowcolor{gray!25}\multicolumn{6}{|c|}{EGL-CF-sep ($\delta_z=1$)} \\ \hline
\makebox[5em][c]{Neur.$\backslash$Lyr} & 20 & 30 & 40 & 50 & 60 \\ \hline
40 & $6.90\!\times\!10^{4}$ & $1.41\!\times\!10^{8}$ & $6.04\!\times\!10^{9}$ & $3.63\!\times\!10^{12}$ & $5.89\!\times\!10^{15}$ \\ \hline
60 & $2.22\!\times\!10^{5}$ & $2.80\!\times\!10^{7}$ & $1.11\!\times\!10^{11}$ & $8.51\!\times\!10^{12}$ & $4.72\!\times\!10^{15}$ \\ \hline
80 & $4.51\!\times\!10^{4}$ & $4.75\!\times\!10^{7}$ & $1.54\!\times\!10^{10}$ & $1.26\!\times\!10^{13}$ & $1.73\!\times\!10^{15}$ \\ \hline
100 & $4.59\!\times\!10^{5}$ & $9.06\!\times\!10^{7}$ & $1.57\!\times\!10^{10}$ & $7.14\!\times\!10^{12}$ & $2.34\!\times\!10^{15}$ \\ \hline

\rowcolor{gray!25}\multicolumn{6}{|c|}{{Ours-Acc} ($\delta_z=1$)} \\ \hline
\makebox[5em][c]{Neur.$\backslash$Lyr} & 20 & 30 & 40 & 50 & 60 \\ \hline
40 & $4.32$ & $3.26\!\times\!10^{3}$ & $2.39\!\times\!10^{3}$ & $0.249$ & $2.02\!\times\!10^{4}$ \\ \hline
60 & $1.35\!\times\!10^{3}$ & $1.20\!\times\!10^{3}$ & $5.66\!\times\!10^{3}$ & $5.18\!\times\!10^{3}$ & $7.27\!\times\!10^{3}$ \\ \hline
80 & $427$ & $1.23\!\times\!10^{3}$ & $1.98\!\times\!10^{3}$ & $3.99\!\times\!10^{3}$ & $4.76\!\times\!10^{3}$ \\ \hline
100 & $149$ & $2.39\!\times\!10^{3}$ & $1.83\!\times\!10^{3}$ & $5.37\!\times\!10^{3}$ & $4.67\!\times\!10^{3}$ \\ \hline
\end{tabular}
}
\addtocounter{table}{-1}
\captionof{table}{Raw Lipschitz estimates for large-scale full-skip ResNNs (continued).}
\end{minipage}\par

\par
\noindent\begin{minipage}{\columnwidth}
\centering
{\small
\setlength{\tabcolsep}{0.1mm}
\begin{tabular}{|c|c|c|c|c|c|}
\hline
\rowcolor{gray!25}\multicolumn{6}{|c|}{{Ours-Fast} ($\delta_z=1$)} \\ \hline
\makebox[5em][c]{Neur.$\backslash$Lyr} & 20 & 30 & 40 & 50 & 60 \\ \hline
40 & $726$ & $2.58\!\times\!10^{3}$ & $2.16\!\times\!10^{8}$ & $4.60\!\times\!10^{3}$ & $1.43\!\times\!10^{4}$ \\ \hline
60 & $2.37\!\times\!10^{3}$ & $1.36\!\times\!10^{3}$ & $5.96\!\times\!10^{3}$ & $7.66\!\times\!10^{3}$ & $1.19\!\times\!10^{4}$ \\ \hline
80 & $896$ & $1.93\!\times\!10^{3}$ & $1.59\!\times\!10^{3}$ & $5.06\!\times\!10^{3}$ & $5.55\!\times\!10^{3}$ \\ \hline
100 & $1.80\!\times\!10^{3}$ & $4.21\!\times\!10^{3}$ & $2.30\!\times\!10^{3}$ & $4.94\!\times\!10^{3}$ & $7.91\!\times\!10^{3}$ \\ \hline

\rowcolor{gray!25}\multicolumn{6}{|c|}{{Ours-CF} ($\delta_z=1$)} \\ \hline
\makebox[5em][c]{Neur.$\backslash$Lyr} & 20 & 30 & 40 & 50 & 60 \\
\hline
\end{tabular}
}
\addtocounter{table}{-1}
\captionof{table}{Raw Lipschitz estimates for large-scale full-skip ResNNs (continued).}
\end{minipage}\par

\par
\noindent\begin{minipage}{\columnwidth}
\centering
{\small
\setlength{\tabcolsep}{0.1mm}
\begin{tabular}{|c|c|c|c|c|c|}
\hline
\rowcolor{gray!25}\multicolumn{6}{|c|}{EGL-CF-sep ($\delta_z=0.1$)} \\ \hline
\makebox[5em][c]{Neur.$\backslash$Lyr} & 20 & 30 & 40 & 50 & 60 \\ \hline
40 & $3.07\!\times\!10^{4}$ & $7.52\!\times\!10^{7}$ & $3.55\!\times\!10^{9}$ & $1.47\!\times\!10^{12}$ & $3.16\!\times\!10^{15}$ \\ \hline
60 & $1.15\!\times\!10^{5}$ & $1.39\!\times\!10^{7}$ & $5.30\!\times\!10^{10}$ & $4.60\!\times\!10^{12}$ & $2.56\!\times\!10^{15}$ \\ \hline
80 & $2.12\!\times\!10^{4}$ & $2.46\!\times\!10^{7}$ & $7.58\!\times\!10^{9}$ & $6.00\!\times\!10^{12}$ & $8.31\!\times\!10^{14}$ \\ \hline
100 & $2.16\!\times\!10^{5}$ & $4.74\!\times\!10^{7}$ & $8.24\!\times\!10^{9}$ & $3.58\!\times\!10^{12}$ & $1.11\!\times\!10^{15}$ \\ \hline

\rowcolor{gray!25}\multicolumn{6}{|c|}{{Ours-Acc} ($\delta_z=0.1$)} \\ \hline
\makebox[5em][c]{Neur.$\backslash$Lyr} & 20 & 30 & 40 & 50 & 60 \\ \hline
40 & $0.284$ & $0.183$ & $0.0446$ & $0.0273$ & $0.0612$ \\ \hline
60 & $0.639$ & $0.311$ & $0.0614$ & $0.122$ & $0.0227$ \\ \hline
80 & $0.518$ & $0.152$ & $0.154$ & $0.0368$ & $0.0819$ \\ \hline
100 & $0.767$ & $0.157$ & $0.066$ & $0.1$ & $0.0101$ \\ \hline
\end{tabular}
}
\addtocounter{table}{-1}
\captionof{table}{Raw Lipschitz estimates for large-scale full-skip ResNNs (continued).}
\end{minipage}\par

\par
\noindent\begin{minipage}{\columnwidth}
\centering
{\small
\setlength{\tabcolsep}{0.1mm}
\begin{tabular}{|c|c|c|c|c|c|}
\hline
\rowcolor{gray!25}\multicolumn{6}{|c|}{{Ours-Fast} ($\delta_z=0.1$)} \\ \hline
\makebox[5em][c]{Neur.$\backslash$Lyr} & 20 & 30 & 40 & 50 & 60 \\ \hline
40 & $1.95$ & $2.58\!\times\!10^{3}$ & $0.0459$ & $0.0274$ & $4.19$ \\ \hline
60 & $41.1$ & $25$ & $6.28\!\times\!10^{3}$ & $5.34\!\times\!10^{3}$ & $0.0944$ \\ \hline
80 & $1.8$ & $968$ & $0.271$ & $0.326$ & $4.48\!\times\!10^{3}$ \\ \hline
100 & $88.2$ & $1.86\!\times\!10^{3}$ & $2.71\!\times\!10^{3}$ & $3.87\!\times\!10^{3}$ & $8.92\!\times\!10^{3}$ \\ \hline

\rowcolor{gray!25}\multicolumn{6}{|c|}{{Ours-CF} ($\delta_z=0.1$)} \\ \hline
\makebox[5em][c]{Neur.$\backslash$Lyr} & 20 & 30 & 40 & 50 & 60 \\ \hline
40 & $6.35\!\times\!10^{3}$ & $3.26\!\times\!10^{7}$ & $1.09\!\times\!10^{7}$ & $3.66\!\times\!10^{7}$ & $1.13\!\times\!10^{15}$ \\ \hline
60 & $1.09\!\times\!10^{5}$ & $5.01\!\times\!10^{6}$ & $1.23\!\times\!10^{10}$ & $4.58\!\times\!10^{12}$ & $1.82\!\times\!10^{14}$ \\ \hline
80 & $1.30\!\times\!10^{4}$ & $1.42\!\times\!10^{7}$ & $1.10\!\times\!10^{9}$ & $2.42\!\times\!10^{10}$ & $6.33\!\times\!10^{13}$ \\ \hline
100 & $1.97\!\times\!10^{4}$ & $1.81\!\times\!10^{7}$ & $1.04\!\times\!10^{9}$ & $2.16\!\times\!10^{12}$ & $2.60\!\times\!10^{14}$ \\ \hline
\end{tabular}
}
\addtocounter{table}{-1}
\captionof{table}{Raw Lipschitz estimates for large-scale full-skip ResNNs (continued).}
\end{minipage}\par

\par
\noindent\begin{minipage}{\columnwidth}
\centering
{\small
\setlength{\tabcolsep}{0.1mm}
\begin{tabular}{|c|c|c|c|c|c|}
\hline
\rowcolor{gray!25}\multicolumn{6}{|c|}{Center Jacobian Norm} \\ \hline
\makebox[5em][c]{Neur.$\backslash$Lyr} & 20 & 30 & 40 & 50 & 60 \\ \hline
40 & $0.258$ & $0.14$ & $0.0444$ & $0.0272$ & $5.19\!\times\!10^{-3}$ \\ \hline
60 & $0.449$ & $0.307$ & $0.0498$ & $0.0265$ & $0.0153$ \\ \hline
80 & $0.492$ & $0.112$ & $0.13$ & $0.0343$ & $0.0186$ \\ \hline
100 & $0.717$ & $0.112$ & $0.0481$ & $0.0221$ & $7.84\!\times\!10^{-3}$ \\ \hline

\rowcolor{gray!25}\multicolumn{6}{|c|}{Sampled Lower Bound ($\delta_z=10$)} \\ \hline
\makebox[5em][c]{Neur.$\backslash$Lyr} & 20 & 30 & 40 & 50 & 60 \\ \hline
40 & $0.516$ & $0.712$ & $0.212$ & $0.0419$ & $0.167$ \\ \hline
60 & $1.48$ & $0.87$ & $0.45$ & $0.116$ & $0.0706$ \\ \hline
80 & $0.567$ & $0.231$ & $0.268$ & $0.118$ & $0.0535$ \\ \hline
100 & $2.41$ & $0.544$ & $0.121$ & $0.257$ & $0.0136$ \\ \hline
\end{tabular}
}
\addtocounter{table}{-1}
\captionof{table}{Raw Lipschitz estimates for large-scale full-skip ResNNs (continued).}
\end{minipage}\par

\par
\noindent\begin{minipage}{\columnwidth}
\centering
{\small
\setlength{\tabcolsep}{0.1mm}
\begin{tabular}{|c|c|c|c|c|c|}
\hline
\rowcolor{gray!25}\multicolumn{6}{|c|}{Sampled Lower Bound ($\delta_z=1$)} \\ \hline
\makebox[5em][c]{Neur.$\backslash$Lyr} & 20 & 30 & 40 & 50 & 60 \\ \hline
40 & $0.289$ & $0.223$ & $0.0616$ & $0.0291$ & $0.0156$ \\ \hline
60 & $0.875$ & $0.409$ & $0.117$ & $0.0778$ & $0.0217$ \\ \hline
80 & $0.519$ & $0.12$ & $0.169$ & $0.0447$ & $0.0324$ \\ \hline
100 & $1.09$ & $0.22$ & $0.0574$ & $0.0398$ & $0.00794$ \\ \hline

\rowcolor{gray!25}\multicolumn{6}{|c|}{Sampled Lower Bound ($\delta_z=0.1$)} \\ \hline
\makebox[5em][c]{Neur.$\backslash$Lyr} & 20 & 30 & 40 & 50 & 60 \\ \hline
40 & $0.28$ & $0.147$ & $0.0445$ & $0.0272$ & $0.00882$ \\ \hline
60 & $0.542$ & $0.309$ & $0.057$ & $0.0338$ & $0.0161$ \\ \hline
80 & $0.504$ & $0.117$ & $0.13$ & $0.0343$ & $0.0209$ \\ \hline
100 & $0.764$ & $0.116$ & $0.0515$ & $0.0226$ & $0.00785$ \\ \hline
\end{tabular}
}
\addtocounter{table}{-1}
\captionof{table}{Raw Lipschitz estimates for large-scale full-skip ResNNs (continued).}
\end{minipage}\par

\par
\noindent\begin{minipage}{\columnwidth}
\centering
{\small
\setlength{\tabcolsep}{1.2mm}
\begin{tabular}{|c|c|c|c|c|c|}
\hline
\rowcolor{gray!25}\multicolumn{6}{|c|}{LipLT} \\ \hline
\makebox[5em][c]{Neuron$\backslash$Layer} & 20 & 30 & 40 & 50 & 60 \\ \hline
40 & $0.0214$ & $0.049$ & $0.0789$ & $0.141$ & $0.223$ \\ \hline
60 & $0.0315$ & $0.0792$ & $0.138$ & $0.209$ & $0.31$ \\ \hline
80 & $0.0597$ & $0.126$ & $0.231$ & $0.356$ & $0.555$ \\ \hline
100 & $0.0661$ & $0.159$ & $0.276$ & $0.436$ & $0.743$ \\ \hline

\rowcolor{gray!25}\multicolumn{6}{|c|}{EGL-Acc-sep ($\delta_z=10$)} \\ \hline
\makebox[5em][c]{Neuron$\backslash$Layer} & 20 & 30 & 40 & 50 & 60 \\ \hline
40 & $16.8$ & $28.4$ & $39.2$ & $52.5$ & $68$ \\ \hline
60 & $34.6$ & $52.6$ & $78.2$ & $101$ & $127$ \\ \hline
80 & $68.9$ & $110$ & $154$ & $193$ & $247$ \\ \hline
100 & $131$ & $200$ & $286$ & $366$ & $456$ \\ \hline
\end{tabular}
}
\captionof{table}{Computation times for large-scale full-skip ResNNs.}
\end{minipage}\par

\par
\noindent\begin{minipage}{\columnwidth}
\centering
{\small
\setlength{\tabcolsep}{1.2mm}
\begin{tabular}{|c|c|c|c|c|c|}
\hline
\rowcolor{gray!25}\multicolumn{6}{|c|}{EGL-Fast-sep ($\delta_z=10$)} \\ \hline
\makebox[5em][c]{Neuron$\backslash$Layer} & 20 & 30 & 40 & 50 & 60 \\ \hline
40 & $11.8$ & $16.7$ & $24.5$ & $29.5$ & $35.4$ \\ \hline
60 & $18$ & $28.8$ & $36.4$ & $47.2$ & $52.2$ \\ \hline
80 & $31.9$ & $39.1$ & $50.8$ & $62.6$ & $70.8$ \\ \hline
100 & $44.6$ & $57.6$ & $71.6$ & $88$ & $99.1$ \\ \hline

\rowcolor{gray!25}\multicolumn{6}{|c|}{EGL-CF-sep ($\delta_z=10$)} \\ \hline
\makebox[5em][c]{Neuron$\backslash$Layer} & 20 & 30 & 40 & 50 & 60 \\ \hline
40 & $0.0925$ & $0.133$ & $0.23$ & $0.286$ & $0.35$ \\ \hline
60 & $0.102$ & $0.22$ & $0.294$ & $0.411$ & $0.437$ \\ \hline
80 & $0.164$ & $0.31$ & $0.469$ & $0.523$ & $0.593$ \\ \hline
100 & $0.263$ & $0.464$ & $0.631$ & $0.892$ & $0.762$ \\ \hline
\end{tabular}
}
\addtocounter{table}{-1}
\captionof{table}{Computation times for large-scale full-skip ResNNs (continued).}
\end{minipage}\par

\par
\noindent\begin{minipage}{\columnwidth}
\centering
{\small
\setlength{\tabcolsep}{1.2mm}
\begin{tabular}{|c|c|c|c|c|c|}
\hline
\rowcolor{gray!25}\multicolumn{6}{|c|}{{Ours-Acc} ($\delta_z=10$)} \\ \hline
\makebox[5em][c]{Neuron$\backslash$Layer} & 20 & 30 & 40 & 50 & 60 \\ \hline
40 & $14.4$ & $18.3$ & $24.1$ & $33.6$ & $36.2$ \\ \hline
60 & $24.8$ & $34.7$ & $50.2$ & $57.4$ & $76.3$ \\ \hline
80 & $50.1$ & $73$ & $97.1$ & $119$ & $143$ \\ \hline
100 & $98.8$ & $145$ & $201$ & $247$ & $302$ \\ \hline

\rowcolor{gray!25}\multicolumn{6}{|c|}{{Ours-Fast} ($\delta_z=10$)} \\ \hline
\makebox[5em][c]{Neuron$\backslash$Layer} & 20 & 30 & 40 & 50 & 60 \\ \hline
40 & $9.31$ & $16.5$ & $19$ & $22.9$ & $27.8$ \\ \hline
60 & $11.4$ & $16.1$ & $21.4$ & $29$ & $33.1$ \\ \hline
80 & $14.3$ & $20.6$ & $29.1$ & $40.3$ & $41.9$ \\ \hline
100 & $19.8$ & $27.4$ & $40.2$ & $44.9$ & $53.7$ \\ \hline

\rowcolor{gray!25}\multicolumn{6}{|c|}{{Ours-CF} ($\delta_z=10$)} \\ \hline
\makebox[5em][c]{Neuron$\backslash$Layer} & 20 & 30 & 40 & 50 & 60 \\ \hline
40 & $0.213$ & $0.232$ & $0.39$ & $0.352$ & $0.387$ \\ \hline
60 & $0.212$ & $0.335$ & $0.392$ & $0.44$ & $0.474$ \\ \hline
80 & $0.243$ & $0.404$ & $0.533$ & $0.604$ & $0.787$ \\ \hline
100 & $0.293$ & $0.514$ & $0.551$ & $0.803$ & $1.21$ \\ \hline

\rowcolor{gray!25}\multicolumn{6}{|c|}{EGL-Acc-sep ($\delta_z=1$)} \\ \hline
\makebox[5em][c]{Neuron$\backslash$Layer} & 20 & 30 & 40 & 50 & 60 \\ \hline
40 & $19.6$ & $18.6$ & $41.6$ & $39.7$ & $64.5$ \\ \hline
60 & $37.6$ & $42.1$ & $68.2$ & $92.4$ & $111$ \\ \hline
80 & $64.4$ & $82.1$ & $142$ & $167$ & $224$ \\ \hline
100 & $83.2$ & $175$ & $272$ & $322$ & $382$ \\ \hline
\end{tabular}
}
\addtocounter{table}{-1}
\captionof{table}{Computation times for large-scale full-skip ResNNs (continued).}
\end{minipage}\par

\par
\noindent\begin{minipage}{\columnwidth}
\centering
{\small
\setlength{\tabcolsep}{1.2mm}
\begin{tabular}{|c|c|c|c|c|c|}
\hline
\rowcolor{gray!25}\multicolumn{6}{|c|}{EGL-Fast-sep ($\delta_z=1$)} \\ \hline
\makebox[5em][c]{Neuron$\backslash$Layer} & 20 & 30 & 40 & 50 & 60 \\ \hline
40 & $11.8$ & $15.4$ & $21.9$ & $29.7$ & $35$ \\ \hline
60 & $18.6$ & $27.1$ & $36.3$ & $42$ & $51.7$ \\ \hline
80 & $29.4$ & $36.8$ & $46.8$ & $55.2$ & $67.5$ \\ \hline
100 & $38.4$ & $52.1$ & $67.6$ & $84.1$ & $93.4$ \\ \hline

\rowcolor{gray!25}\multicolumn{6}{|c|}{EGL-CF-sep ($\delta_z=1$)} \\ \hline
\makebox[5em][c]{Neuron$\backslash$Layer} & 20 & 30 & 40 & 50 & 60 \\
\hline
\end{tabular}
}
\addtocounter{table}{-1}
\captionof{table}{Computation times for large-scale full-skip ResNNs (continued).}
\end{minipage}\par

\par
\noindent\begin{minipage}{\columnwidth}
\centering
{\small
\setlength{\tabcolsep}{1.2mm}
\begin{tabular}{|c|c|c|c|c|c|}
\hline
\rowcolor{gray!25}\multicolumn{6}{|c|}{{Ours-Acc} ($\delta_z=0.1$)} \\ \hline
\makebox[5em][c]{Neuron$\backslash$Layer} & 20 & 30 & 40 & 50 & 60 \\ \hline
40  & $3.72$ & $4.31$ & $1.05$ & $1.1$ & $3.04$ \\ \hline
60  & $7.9$ & $3.8$ & $2.59$ & $7.67$ & $5.1$ \\ \hline
80  & $16$ & $16$ & $9.58$ & $4.56$ & $21.4$ \\ \hline
100 & $14$ & $24.5$ & $13.2$ & $57.6$ & $28.8$ \\ \hline

\rowcolor{gray!25}\multicolumn{6}{|c|}{{Ours-Fast} ($\delta_z=0.1$)} \\ \hline
\makebox[5em][c]{Neuron$\backslash$Layer} & 20 & 30 & 40 & 50 & 60 \\ \hline
40  & $3.85$ & $11.5$ & $0.969$ & $1.01$ & $6.31$ \\ \hline
60  & $9.72$ & $11$ & $19.4$ & $26.6$ & $3.99$ \\ \hline
80  & $7.41$ & $22.8$ & $3.46$ & $3.56$ & $39.7$ \\ \hline
100 & $16.1$ & $26.4$ & $33.4$ & $49.1$ & $55.6$ \\ \hline

\rowcolor{gray!25}\multicolumn{6}{|c|}{{Ours-CF} ($\delta_z=0.1$)} \\ \hline
\makebox[5em][c]{Neuron$\backslash$Layer} & 20 & 30 & 40 & 50 & 60 \\ \hline
40  & $0.246$ & $0.221$ & $0.249$ & $0.286$ & $0.422$ \\ \hline
60  & $0.229$ & $0.385$ & $0.348$ & $0.416$ & $0.443$ \\ \hline
80  & $0.254$ & $0.343$ & $0.398$ & $0.47$ & $0.494$ \\ \hline
100 & $0.262$ & $0.368$ & $0.496$ & $0.625$ & $0.623$ \\ \hline
\end{tabular}
}
\addtocounter{table}{-1}
\captionof{table}{Computation times for large-scale full-skip ResNNs (continued).}
\end{minipage}\par

\subsection{Trained ResNN on MNIST}
\label{sec:complete-data-mnist}
The following tables report the results for the MNIST ResNN in
Section~\ref{sec:mnist-details}. \texttt{Ours} triggers one fallback in
\texttt{Ours-Acc} at $\delta_z\in\{0.5,1\}$ and in \texttt{Ours-Fast} at
$\delta_z\in\{0.1,1\}$, and EGL-sep triggers none.

\par
{\centering
{\small
\setlength{\tabcolsep}{1.2mm}
\begin{tabular}{|l|c|c|c|}
\hline
\rowcolor{gray!25}\multicolumn{4}{|c|}{Lipschitz Estimates} \\ \hline
Method & $\delta_z=0.1$ & $\delta_z=0.5$ & $\delta_z=1$ \\ \hline
\texttt{Ours-Acc} & $1220$ & $2657$ & $6948$ \\ \hline
\texttt{Ours-Fast} & $2603$ & $2142$ & $7445$ \\ \hline
\texttt{Ours-CF} & $3614$ & $6596$ & $7900$ \\ \hline
EGL-Acc-sep & $1228$ & $5626$ & $7087$ \\ \hline
EGL-Fast-sep & $2752$ & $6562$ & $7782$ \\ \hline
EGL-CF-sep & $3821$ & $6916$ & $8302$ \\ \hline
LipLT & $9156$ & $9156$ & $9156$ \\ \hline
LipSDP-Layer-sep & \texttt{NaN} & \texttt{NaN} & \texttt{NaN} \\ \hline
LipSDP-Neuron-sep & \texttt{NaN} & \texttt{NaN} & \texttt{NaN} \\ \hline
Trivial bound & $14797$ & $14797$ & $14797$ \\ \hline
Center Jacobian norm & $79.3$ & $79.3$ & $79.3$ \\ \hline
Sampled lower bound & $85.5$ & $93.4$ & $98.1$ \\ \hline
\end{tabular}
}
\captionof{table}{Lipschitz estimates for the MNIST ResNN. LipLT, LipSDP, and the trivial bound are global and do not depend on $\delta_z$.}
\par}

\par
{\centering
{\small
\setlength{\tabcolsep}{1.2mm}
\begin{tabular}{|l|c|c|c|}
\hline
\rowcolor{gray!25}\multicolumn{4}{|c|}{Computation Times (s)} \\ \hline
Method & $\delta_z=0.1$ & $\delta_z=0.5$ & $\delta_z=1$ \\ \hline
\texttt{Ours-Acc} & $204$ & $195$ & $257$ \\ \hline
\texttt{Ours-Fast} & $40.7$ & $39.9$ & $42.2$ \\ \hline
\texttt{Ours-CF} & $0.306$ & $0.272$ & $0.375$ \\ \hline
EGL-Acc-sep & $118$ & $722$ & $766$ \\ \hline
EGL-Fast-sep & $69.3$ & $87.1$ & $116$ \\ \hline
EGL-CF-sep & $0.269$ & $0.223$ & $0.220$ \\ \hline
LipLT & $0.183$ & $0.183$ & $0.183$ \\ \hline
LipSDP-Layer-sep & $189$ & $189$ & $189$ \\ \hline
LipSDP-Neuron-sep & $1633$ & $1633$ & $1633$ \\ \hline
\end{tabular}
}
\captionof{table}{Computation times for the MNIST ResNN. LipSDP-sep returns \texttt{NaN} at this size.}
\par}

\end{document}